\documentclass[11pt]{article}
\PassOptionsToPackage{table,dvipsnames}{xcolor}
\usepackage{v2style}
\usepackage{xspace}
\usepackage{tikz}
\usepackage[shortlabels,inline]{enumitem}
\usepackage[font=footnotesize,skip=3pt,subrefformat=parens]{subcaption}
\usepackage{currfile}
\usepackage{booktabs}
\usepackage{colortbl}
\definecolor{ours}{HTML}{2A78D6}
\definecolor{oursdark}{HTML}{1B4F99}
\definecolor{ourrow}{HTML}{E5EEFA}
\definecolor{drive}{HTML}{EB6834}
\definecolor{basedark}{HTML}{4D4B46}
\definecolor{baselight}{HTML}{A9A7A0}
\definecolor{neutral}{HTML}{77756E}
\definecolor{heldout}{HTML}{4A4A4A}

\makeatletter
\DeclareRobustCommand\onedot{\futurelet\@let@token\@onedot}
\def\@onedot{\ifx\@let@token.\else.\null\fi\xspace}
\makeatother

\DeclareMathOperator{\clip}{clip}
\DeclareMathOperator{\CRPS}{CRPS}

\newcommand{\bench}{Radio2Map-Bench\xspace}
\newcommand{\best}[1]{\textbf{#1}}
\newcommand{\method}{Radio2Map\xspace}
\newcommand{\notranked}{\color{neutral}}
\newcommand{\ourrow}{\rowcolor{ourrow}}
\newcommand{\second}[1]{\underline{#1}}

\usepackage[pagebackref,breaklinks,colorlinks]{hyperref}
\usepackage[capitalize]{cleveref}

\newcommand{\RSCovHi}{2.15}
\newcommand{\RSCovHiShare}{33.2}
\newcommand{\RSCovLo}{1.95}
\newcommand{\RSCovLoShare}{33.2}
\newcommand{\RSCovMed}{2.1}
\newcommand{\RSCovMidShare}{33.6}
\newcommand{\RSFewPct}{6}
\newcommand{\RSLenMed}{1.5}
\newcommand{\RSShortPct}{17}

\newcommand{\DCAllCities}{50}
\newcommand{\DCAllContinents}{five}
\newcommand{\DCAllTilesK}{19.3}
\newcommand{\DCCities}{14}
\newcommand{\DCHeldCities}{three}
\newcommand{\DCHeldTiles}{2{,}606}
\newcommand{\DCNewCandidates}{22{,}840}
\newcommand{\DCNewCities}{36}
\newcommand{\DCNewContinents}{five}
\newcommand{\DCNewEstPct}{60}
\newcommand{\DCNewEstTiles}{1{,}543}
\newcommand{\DCNewFewPct}{10}
\newcommand{\DCNewGHSLGateCities}{17}
\newcommand{\DCNewOBCities}{16}
\newcommand{\DCNewPerCity}{72}
\newcommand{\DCNewPriorPct}{63}
\newcommand{\DCNewRegions}{eight}
\newcommand{\DCNewSeed}{20261015}
\newcommand{\DCNewShortPct}{31}
\newcommand{\DCNewTiles}{2{,}592}
\newcommand{\DCPriorPct}{14.6}
\newcommand{\DCPriorTiles}{2{,}436}
\newcommand{\DCTestOnlyCities}{39}
\newcommand{\DCTestTiles}{1{,}520}
\newcommand{\DCTiles}{16{,}724}
\newcommand{\DCTrainCities}{eleven}
\newcommand{\DCTrainTiles}{11{,}137}
\newcommand{\DCValTiles}{1{,}461}

\newcommand{\GenNewAllFcOurs}{13.19}
\newcommand{\GenPhysIdDiff}{3.04}
\newcommand{\GenPhysIdFc}{8.64}
\newcommand{\GenPhysIdFcN}{183}
\newcommand{\GenPhysIdOurs}{2.45}
\newcommand{\GenPhysIdTask}{2.89}
\newcommand{\GenPhysOodDiff}{5.41}
\newcommand{\GenPhysOodFc}{11.37}
\newcommand{\GenPhysOodFcN}{184}
\newcommand{\GenPhysOodOurs}{4.89}
\newcommand{\GenPhysOodTask}{5.31}
\newcommand{\GenRegAfricaDiff}{2.39}
\newcommand{\GenRegAfricaFc}{14.39}
\newcommand{\GenRegAfricaFcN}{179}
\newcommand{\GenRegAfricaOurs}{2.03}
\newcommand{\GenRegAfricaTask}{2.31}
\newcommand{\GenRegEastAsiaDiff}{6.43}
\newcommand{\GenRegEastAsiaFc}{14.74}
\newcommand{\GenRegEastAsiaFcN}{201}
\newcommand{\GenRegEastAsiaOurs}{5.76}
\newcommand{\GenRegEastAsiaTask}{6.37}
\newcommand{\GenRegEuropeDiff}{3.14}
\newcommand{\GenRegEuropeFc}{12.59}
\newcommand{\GenRegEuropeFcN}{787}
\newcommand{\GenRegEuropeOurs}{2.66}
\newcommand{\GenRegEuropeTask}{2.96}
\newcommand{\GenRegLatinAmericaDiff}{2.77}
\newcommand{\GenRegLatinAmericaFc}{11.86}
\newcommand{\GenRegLatinAmericaFcN}{267}
\newcommand{\GenRegLatinAmericaOurs}{2.39}
\newcommand{\GenRegLatinAmericaTask}{2.66}
\newcommand{\GenRegMiddleEastDiff}{3.06}
\newcommand{\GenRegMiddleEastFc}{12.88}
\newcommand{\GenRegMiddleEastFcN}{181}
\newcommand{\GenRegMiddleEastOurs}{2.58}
\newcommand{\GenRegMiddleEastTask}{2.97}
\newcommand{\GenRegNorthAmericaDiff}{2.79}
\newcommand{\GenRegNorthAmericaFc}{10.37}
\newcommand{\GenRegNorthAmericaFcN}{139}
\newcommand{\GenRegNorthAmericaOurs}{2.28}
\newcommand{\GenRegNorthAmericaTask}{2.61}
\newcommand{\GenRegOursMax}{5.76}
\newcommand{\GenRegOursMin}{2.03}
\newcommand{\GenRegSouthAsiaDiff}{2.61}
\newcommand{\GenRegSouthAsiaFc}{15.27}
\newcommand{\GenRegSouthAsiaFcN}{151}
\newcommand{\GenRegSouthAsiaOurs}{2.19}
\newcommand{\GenRegSouthAsiaTask}{2.48}
\newcommand{\GenRegSoutheastAsiaDiff}{3.10}
\newcommand{\GenRegSoutheastAsiaFc}{14.93}
\newcommand{\GenRegSoutheastAsiaFcN}{251}
\newcommand{\GenRegSoutheastAsiaOurs}{2.69}
\newcommand{\GenRegSoutheastAsiaTask}{3.00}

\newcommand{\LbEightKFcOod}{16.87}
\newcommand{\LbEightKGpuh}{56}
\newcommand{\LbEightKOod}{5.15}
\newcommand{\LbEightKRefFcOod}{18.07}
\newcommand{\LbFigSixEightDriveOod}{4.59}
\newcommand{\LbFigSixGainShareId}{90}
\newcommand{\LbFigSixGainShareOod}{89}
\newcommand{\LbFigSixOneDriveOod}{5.57}
\newcommand{\LbFigSixOneKOod}{7.52}
\newcommand{\LbFigSixSixteenKOod}{4.84}
\newcommand{\LbInvBFcOod}{14.71}
\newcommand{\LbLadderGpuhHuge}{1{,}723}
\newcommand{\LbLadderGpuhLarge}{289}
\newcommand{\LbLadderGpuhSmall}{58}
\newcommand{\LbLadderOodHuge}{5.21}
\newcommand{\LbLadderOodLarge}{5.24}
\newcommand{\LbLadderOodSmall}{5.23}
\newcommand{\LbLadderParamsHuge}{1.0B}
\newcommand{\LbLadderParamsLarge}{402}
\newcommand{\LbLadderParamsSmall}{145}
\newcommand{\LbPtwoFcOod}{16.30}

\newcommand{\LbStdFarOod}{9.14}
\newcommand{\LbStdNearOod}{5.39}

\newcommand{\StrataOursEmptyPctNewEst}{52}
\newcommand{\StrataOursEmptyPctNewMapped}{57}
\newcommand{\StrataOursHighrise}{6.69}
\newcommand{\StrataOursSuburbs}{1.10}

\newcommand{\RefitChgHi}{0.03}
\newcommand{\RefitChgLo}{0.02}
\newcommand{\RefitLead}{0.45}
\newcommand{\RefitN}{701}
\newcommand{\RefitOccB}{3.27}
\newcommand{\RefitOursB}{2.82}

\newcommand{\MeasBlkGapHiId}{0.47}
\newcommand{\MeasBlkGapHiOod}{0.53}
\newcommand{\MeasBlkGapId}{0.33}
\newcommand{\MeasBlkGapLoId}{0.22}
\newcommand{\MeasBlkGapLoOod}{0.24}
\newcommand{\MeasBlkGapOod}{0.42}
\newcommand{\MeasBlkOccId}{2.76}
\newcommand{\MeasBlkOccOod}{5.67}
\newcommand{\MeasBlkOursId}{2.43}
\newcommand{\MeasBlkOursOod}{5.26}
\newcommand{\MeasTileGapHiId}{0.47}
\newcommand{\MeasTileGapHiOod}{0.68}
\newcommand{\MeasTileGapId}{0.34}
\newcommand{\MeasTileGapLoId}{0.22}
\newcommand{\MeasTileGapLoOod}{0.12}
\newcommand{\MeasTileGapOod}{0.19}

\newcommand{\CfrHAoneDnN}{74}
\newcommand{\CfrHAoneDnR}{0.66}
\newcommand{\CfrHAoneUpN}{61}
\newcommand{\CfrHAoneUpR}{0.42}
\newcommand{\CfrHBlocks}{86}
\newcommand{\CfrHDnBlocks}{58}
\newcommand{\CfrHDnD}{1.99}
\newcommand{\CfrHDnDHi}{2.40}
\newcommand{\CfrHDnDLo}{1.60}
\newcommand{\CfrHDnDh}{1.70}
\newcommand{\CfrHDnN}{166}
\newcommand{\CfrHDnPct}{57}
\newcommand{\CfrHDnR}{0.57}
\newcommand{\CfrHDnRHi}{0.75}
\newcommand{\CfrHDnRLo}{0.41}
\newcommand{\CfrHDnTiles}{141}
\newcommand{\CfrHFloor}{100}
\newcommand{\CfrHTiles}{383}
\newcommand{\CfrHTwDnR}{0.57}
\newcommand{\CfrHTwUpR}{0.44}
\newcommand{\CfrHUnits}{853}
\newcommand{\CfrHUpBlocks}{64}
\newcommand{\CfrHUpD}{1.70}
\newcommand{\CfrHUpDHi}{2.09}
\newcommand{\CfrHUpDLo}{1.36}
\newcommand{\CfrHUpDh}{1.31}
\newcommand{\CfrHUpN}{152}
\newcommand{\CfrHUpPct}{44}
\newcommand{\CfrHUpR}{0.44}
\newcommand{\CfrHUpRHi}{0.56}
\newcommand{\CfrHUpRLo}{0.33}
\newcommand{\CfrHUpTiles}{152}
\newcommand{\CfrbBlocks}{108}
\newcommand{\CfrbComp}{0.67}
\newcommand{\CfrbCompBlkHi}{0.87}
\newcommand{\CfrbCompBlkLo}{0.48}
\newcommand{\CfrbCompHi}{0.88}
\newcommand{\CfrbCompLo}{0.46}
\newcommand{\CfrbE}{1.46}
\newcommand{\CfrbEHi}{1.54}
\newcommand{\CfrbELo}{1.39}
\newcommand{\CfrbInsertOcc}{0.78}
\newcommand{\CfrbInsertOurs}{1.29}
\newcommand{\CfrbN}{746}
\newcommand{\CfrbPlaceboN}{546}
\newcommand{\CfrbRaiseOcc}{0.56}
\newcommand{\CfrbRaiseOurs}{1.44}
\newcommand{\CfrbRatio}{2.0}
\newcommand{\CfrbRho}{0.32}

\newcommand{\LbAblReadCrpsId}{2.37}
\newcommand{\LbAblReadCrpsOod}{4.89}
\newcommand{\LbAblReadFcOod}{14.71}
\newcommand{\LbAblRefCrpsId}{2.37}
\newcommand{\LbAblRefCrpsOod}{4.87}
\newcommand{\LbAblRefFcOod}{14.71}
\newcommand{\LbAblSideCrpsId}{2.51}
\newcommand{\LbAblSideCrpsOod}{5.06}
\newcommand{\LbAblSideDiffCrpsOod}{0.14}
\newcommand{\LbAblSideDiffFcOod}{1.09}
\newcommand{\LbAblSideFcOod}{16.01}
\newcommand{\LbAtbPosGainC}{3.99}
\newcommand{\LbAtbPosGainCHi}{4.44}
\newcommand{\LbAtbPosGainCLo}{3.55}
\newcommand{\LbAtbPosGainOne}{3.96}
\newcommand{\LbCityEqIdBest}{2.77}
\newcommand{\LbCityEqIdOurs}{2.31}
\newcommand{\LbCityEqNewBest}{3.08}
\newcommand{\LbCityEqNewOurs}{2.75}
\newcommand{\LbCityEqOodBest}{4.68}
\newcommand{\LbCityEqOodOurs}{4.29}
\newcommand{\LbCityNId}{11}
\newcommand{\LbCityNNew}{36}
\newcommand{\LbCityNOod}{3}
\newcommand{\LbCityWinId}{11}
\newcommand{\LbCityWinNew}{35}
\newcommand{\LbCityWinOod}{3}
\newcommand{\LbCityWorstIdBest}{4.47}
\newcommand{\LbCityWorstIdName}{Singapore}
\newcommand{\LbCityWorstIdOurs}{3.73}
\newcommand{\LbCityWorstNewBest}{8.48}
\newcommand{\LbCityWorstNewName}{Hong Kong}
\newcommand{\LbCityWorstNewOurs}{7.71}
\newcommand{\LbCityWorstOodBest}{5.78}
\newcommand{\LbCityWorstOodName}{Tokyo}
\newcommand{\LbCityWorstOodOurs}{5.33}
\newcommand{\LbComputeOccGpuH}{22.3}
\newcommand{\LbComputeOccTrained}{129M}
\newcommand{\LbComputeOursBackbone}{7.1B}
\newcommand{\LbComputeOursGpuH}{1,725}
\newcommand{\LbComputeOursSScene}{24}
\newcommand{\LbComputeOursTrained}{168M}
\newcommand{\LbFcShiftOurs}{3.31}
\newcommand{\LbFcSkillOursId}{41}
\newcommand{\LbFcSkillOursOod}{46}
\newcommand{\LbFillFcKrigAllId}{6.99}
\newcommand{\LbFillFcKrigAllOod}{5.91}
\newcommand{\LbFillFcOursAllId}{3.79}
\newcommand{\LbFillFcOursAllOod}{3.27}
\newcommand{\LbFsDfFullOod}{5.38}
\newcommand{\LbFsDfOneOod}{5.76}
\newcommand{\LbFsDfTenOod}{5.54}
\newcommand{\LbFsRfFullOod}{5.39}
\newcommand{\LbFsRfOneOod}{5.79}
\newcommand{\LbFsRfTenOod}{5.63}
\newcommand{\LbFsRmFullOod}{4.87}
\newcommand{\LbFsRmOneFcOod}{17.98}
\newcommand{\LbFsRmOneId}{3.04}
\newcommand{\LbFsRmOneOod}{5.55}
\newcommand{\LbFsRmTenFcOod}{16.03}
\newcommand{\LbFsRmTenId}{2.55}
\newcommand{\LbFsRmTenOod}{5.08}
\newcommand{\LbInvFcOursId}{11.17}
\newcommand{\LbInvFcOursOod}{14.49}
\newcommand{\LbInvIdBest}{2.77}
\newcommand{\LbInvIdDiff}{2.95}
\newcommand{\LbInvIdDps}{2.86}
\newcommand{\LbInvIdEmptyMae}{4.30}
\newcommand{\LbInvIdOurs}{2.34}
\newcommand{\LbInvIdOursIoU}{0.34}
\newcommand{\LbInvIdOursMaeMed}{3.74}
\newcommand{\LbInvNewBest}{3.08}
\newcommand{\LbInvNewDiff}{3.21}
\newcommand{\LbInvNewOurs}{2.75}
\newcommand{\LbInvOodBest}{5.27}
\newcommand{\LbInvOodDiff}{5.38}
\newcommand{\LbInvOodDps}{5.25}
\newcommand{\LbInvOodOurs}{4.86}
\newcommand{\LbLightGptZsCrpsOod}{13.08}
\newcommand{\LbLightOursCrpsOod}{5.11}
\newcommand{\LbLocCrpsId}{2.86}
\newcommand{\LbLocCrpsOod}{5.64}
\newcommand{\LbLocFcOod}{20.92}
\newcommand{\LbNoFtCrpsId}{78.21}
\newcommand{\LbNoFtCrpsOod}{76.25}
\newcommand{\LbNoFtFcOod}{24.96}
\newcommand{\LbPhysBGainFcId}{5.1}
\newcommand{\LbPhysBGainFcOod}{4.3}
\newcommand{\LbPowGainCrpsId}{0.50}
\newcommand{\LbPowGainCrpsOod}{0.76}
\newcommand{\LbPowGainFcId}{7.4}
\newcommand{\LbPowGainFcOod}{6.2}
\newcommand{\LbRefFcEmptyId}{18.69}
\newcommand{\LbRefFcEmptyOod}{26.87}
\newcommand{\LbRefFcTruthId}{0.23}
\newcommand{\LbRefFcTruthOod}{0.22}
\newcommand{\LbRulerAddDownDiffId}{1.53}
\newcommand{\LbRulerAddUpDiffOod}{1.86}
\newcommand{\LbRulerBMedDiffId}{0.21}
\newcommand{\LbRulerBMedDiffOod}{0.42}
\newcommand{\LbRulerNListedId}{178}
\newcommand{\LbRulerNListedOod}{175}
\newcommand{\LbRulerRhoId}{0.23}
\newcommand{\LbRulerRhoOod}{0.23}
\newcommand{\LbRulerScaleDownDiffId}{2.02}
\newcommand{\LbRulerScaleDownDiffOod}{3.57}
\newcommand{\LbRulerShufDiffId}{3.14}
\newcommand{\LbRulerShufDiffOod}{5.46}
\newcommand{\LbSkillBestId}{11}
\newcommand{\LbSkillBestNew}{14}
\newcommand{\LbSkillBestOod}{33}
\newcommand{\LbSkillOursId}{41}
\newcommand{\LbSkillOursNew}{35}
\newcommand{\LbSkillOursOod}{46}
\newcommand{\LbSwapCrpsEmpty}{8.13}
\newcommand{\LbSwapCrpsPos}{5.58}
\newcommand{\LbSwapCrpsSwap}{6.07}
\newcommand{\LbSwapCrpsTest}{4.80}
\newcommand{\LbSwapCrpsTxb}{4.80}
\newcommand{\LbSwapFcEmpty}{27.05}
\newcommand{\LbSwapFcPos}{21.26}
\newcommand{\LbSwapFcSwap}{23.41}
\newcommand{\LbSwapFcTest}{17.27}
\newcommand{\LbSwapFcTxb}{14.20}
\newcommand{\LbTauCrpsFcId}{0.87}
\newcommand{\LbTauCrpsFcNew}{0.96}
\newcommand{\LbTauCrpsFcOod}{1.00}
\newcommand{\LbVoteOursFcId}{8.42}
\newcommand{\LbVoteOursFcNew}{10.16}
\newcommand{\LbVoteOursFcOod}{11.93}
\newcommand{\LbXtxN}{925}
\newcommand{\LbXtxOursAll}{4.51}
\newcommand{\LbXtxRidgeAll}{10.77}
\newcommand{\LbXtxRidgeFloorShare}{11}
\newcommand{\LbXtxTrueFloorShare}{57}
\newcommand{\LbXtxVoteAll}{4.28}
\newcommand{\LbXtxVoteFloorShare}{59}
\newcommand{\LbXtxVoteGainRidgeAll}{6.48}
\newcommand{\LbXtxVoteGainRidgeAllHi}{7.14}
\newcommand{\LbXtxVoteGainRidgeAllLo}{5.85}
\newcommand{\LbXtxVoteGainXTwoAll}{6.29}
\newcommand{\LbXtxVoteGainXTwoAllHi}{7.06}
\newcommand{\LbXtxVoteGainXTwoAllLo}{5.57}
\newcommand{\LbXtxXTwoAll}{10.58}
\newcommand{\LbXtxXTwoFloorShare}{27}

\newcommand{\PriorBjShDhHi}{2.5}
\newcommand{\PriorBjShDhLo}{2.1}
\newcommand{\PriorCtrlDhHi}{2.8}
\newcommand{\PriorCtrlDhLo}{1.8}
\newcommand{\PriorDhHi}{1.6}
\newcommand{\PriorDhLo}{0.9}
\newcommand{\PriorFracBjSh}{94}

\newcommand{\JiaCities}{11}
\newcommand{\JiaLeadC}{0.30}
\newcommand{\JiaLeadN}{0.06}
\newcommand{\JiaTiles}{512}

\newcommand{\InvBIdCrps}{2.36}
\newcommand{\InvBLr}{$1\times10^{-4}$}
\newcommand{\InvBOodCrps}{4.89}
\newcommand{\PtwoCityMaxDedup}{0.38}
\newcommand{\PtwoCityMinDedup}{0.09}
\newcommand{\PtwoCityParis}{0.38}
\newcommand{\PtwoCityPhiladelphia}{0.20}
\newcommand{\PtwoCityTokyo}{0.29}
\newcommand{\PtwoDelta}{0.10}
\newcommand{\PtwoEditorWidth}{4{,}096}
\newcommand{\PtwoFairGapDedup}{0.19}
\newcommand{\PtwoFairGapOod}{0.30}
\newcommand{\PtwoGapId}{0.19}
\newcommand{\PtwoGapIdHi}{0.26}
\newcommand{\PtwoGapIdLo}{0.14}
\newcommand{\PtwoGapOod}{0.30}
\newcommand{\PtwoGapOodHi}{0.38}
\newcommand{\PtwoGapOodLo}{0.21}
\newcommand{\PtwoHeads}{12}
\newcommand{\PtwoIdCrps}{2.56}
\newcommand{\PtwoLayers}{32}
\newcommand{\PtwoLr}{$4\times10^{-4}$}
\newcommand{\PtwoLrPilotN}{four}
\newcommand{\PtwoNCitiesDedup}{11}
\newcommand{\PtwoNDedup}{1{,}477}
\newcommand{\PtwoNDropped}{43}
\newcommand{\PtwoOodCrps}{5.19}
\newcommand{\PtwoPairMaxDedup}{0.20}
\newcommand{\PtwoPairMaxOod}{0.31}
\newcommand{\PtwoPairMinDedup}{0.18}
\newcommand{\PtwoPairMinOod}{0.27}
\newcommand{\PtwoParams}{1.0B}
\newcommand{\PtwoSelEvery}{8{,}000}
\newcommand{\PtwoStepSFortyTwo}{152{,}000}
\newcommand{\PtwoVerdictGapDedup}{0.19}
\newcommand{\PtwoVerdictGapDedupLo}{0.14}
\newcommand{\PtwoVerdictGapOod}{0.30}
\newcommand{\PtwoVerdictGapOodLo}{0.21}
\newcommand{\PtwoWarmup}{2{,}000}
\newcommand{\PtwoWidth}{1{,}536}

\newcommand{\RetrainIdNew}{2.80}
\newcommand{\RetrainIdOld}{2.81}
\newcommand{\RetrainOod}{5.29}

\newcommand{\SwapTileCrpsHi}{1.3}
\newcommand{\SwapTileCrpsLo}{1.1}
\newcommand{\SwapTileIouDrop}{0.11}
\newcommand{\SwapTxIouDrop}{0.003}

\newcommand{\PairThreeDedupOcc}{-0.43}
\newcommand{\PairThreeDedupOccHi}{-0.38}
\newcommand{\PairThreeDedupOccLo}{-0.49}
\newcommand{\PairThreeDedupOccWin}{89.4}
\newcommand{\PairThreeExclOcc}{-0.43}
\newcommand{\PairThreeExclOccHi}{-0.37}
\newcommand{\PairThreeExclOccLo}{-0.49}
\newcommand{\PairThreeExclOccWin}{89.2}
\newcommand{\PairThreeIdOcc}{-0.43}
\newcommand{\PairThreeIdOccHi}{-0.37}
\newcommand{\PairThreeIdOccLo}{-0.49}
\newcommand{\PairThreeIdOccWin}{89.1}
\newcommand{\PairThreeOodOcc}{-0.42}
\newcommand{\PairThreeOodOccHi}{-0.32}
\newcommand{\PairThreeOodOccLo}{-0.51}
\newcommand{\PairThreeOodOccWin}{77.1}
\newcommand{\RobThreeDedupOcc}{2.77}
\newcommand{\RobThreeDedupOurs}{2.34}
\newcommand{\RobThreeExclOcc}{2.77}
\newcommand{\RobThreeExclOurs}{2.34}

\newcommand{\BdLeadIdHi}{0.70}
\newcommand{\BdLeadIdLo}{0.51}
\newcommand{\BdLeadOodHi}{0.65}
\newcommand{\BdLeadOodLo}{0.41}

\newcommand{\VieCrpsEmpty}{6.04}
\newcommand{\VieCrpsGapHiShuf}{0.78}
\newcommand{\VieCrpsGapLoShuf}{0.19}
\newcommand{\VieCrpsGapShuf}{0.49}
\newcommand{\VieCrpsOurs}{3.94}
\newcommand{\VieCrpsShuf}{4.43}
\newcommand{\VieNScenes}{87}
\newcommand{\VieNSites}{55}

\newcommand{\CrossFcGapHi}{3.1}
\newcommand{\CrossFcGapLo}{2.5}
\newcommand{\CrossFcNA}{910}
\newcommand{\CrossFcNBHi}{856}
\newcommand{\CrossFcNBLo}{852}
\newcommand{\CrossFcOtherA}{17.06}
\newcommand{\CrossFcOwnA}{14.60}

\newcommand{\StepsTwentyTimePct}{43}
\newcommand{\StepsTwentyWithin}{0.05}

\title{Radio2Map: Reading 3D Cities from Sparse\\ Radio Measurements with an Image Editor}
\runningtitle{Radio2Map: Reading 3D Cities from Sparse Radio Measurements with an Image Editor}
\author{Xin Li, Yiyang Zhu and Chau Yuen}
\affiliations{Nanyang Technological University\ \textperiodcentered\ OpenMaxwell}
\projectpage{https://lixin.ai/Radio2Map}
\titlelogos{\vtwologo{32pt}{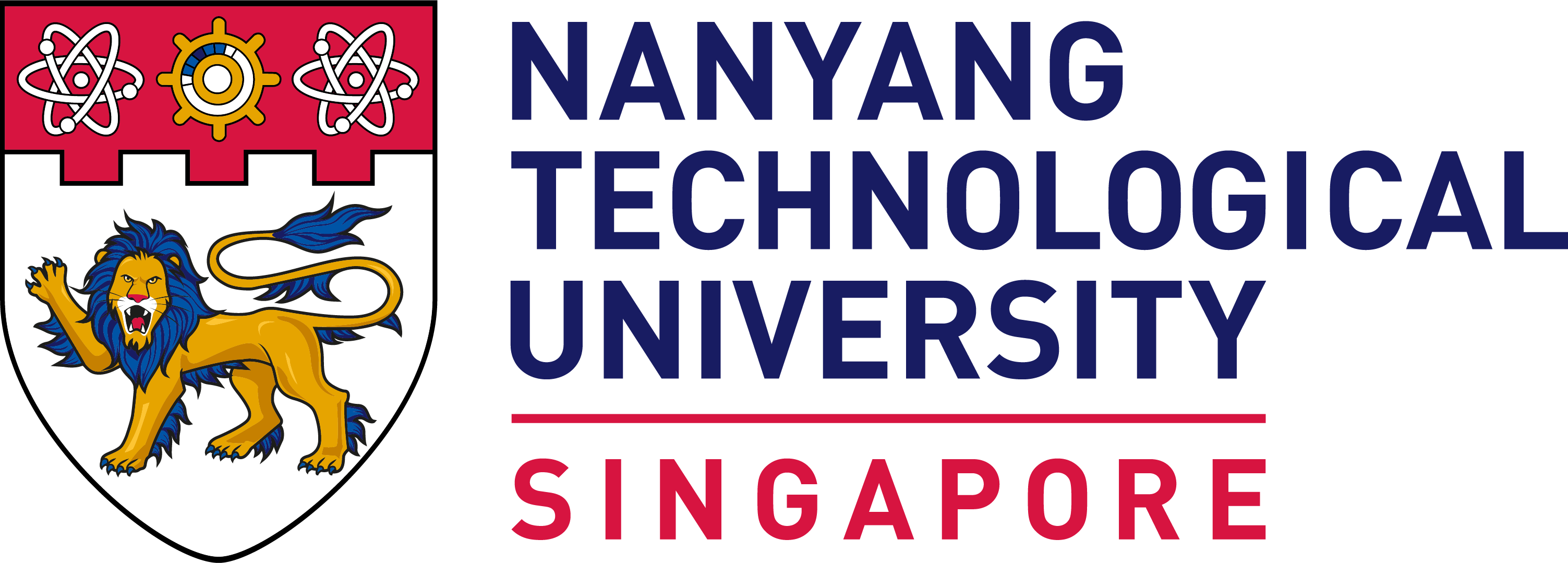}\vtwologosep\vtwologo{24pt}{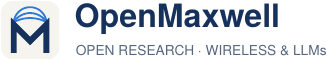}}
\date{December 2026}

\hypersetup{
  pdftitle={Radio2Map: Reading 3D Cities from Sparse Radio Measurements with an Image Editor},
  pdfauthor={Xin Li, Yiyang Zhu, Chau Yuen}
}

\begin{document}
\maketitle
\begin{abstract}
Mapping the buildings of a city from radio measurements is a long-standing goal in wireless sensing.
A receiver driven along a few streets records the power of a transmitter, but recovering 3D geometry from such sparse readings is ill-posed, since many different cities fit the same measurements.
Most existing methods reduce this ambiguity by relying on known building footprints, small areas or binary layouts.
This leads us to ask whether image editors can use their prior on urban scenes to narrow down the cities that fit the measurements.
We introduce \method{}, which fine-tunes an image editor with open weights through low-rank adapters. \method{} turns the power along a few drives into samples of the 3D city at the scale of 16\,m blocks.
To test it, we build \bench{}, which spans \DCAllCities{} cities on \DCAllContinents{} continents, \DCTestOnlyCities{} of them test-only. We re-simulate each predicted city with a ray tracer to compare its power with ray-traced power on unseen streets.
In distribution, in held-out cities and in new cities, \method{} closes \LbSkillOursId\%, \LbSkillOursOod\% and \LbSkillOursNew\% of the power gap between an empty tile and the true city, against \LbSkillBestId\%, \LbSkillBestOod\% and \LbSkillBestNew\% for the strongest task-specific network.
Its building heights are also more accurate: the continuous ranked probability score (CRPS) on 16\,m blocks is \LbInvIdOurs, \LbInvOodOurs\ and \LbInvNewOurs\,m, against \LbInvIdBest, \LbInvOodBest\ and \LbInvNewBest\,m.
At the same training budget, it matches the power on unseen streets \LbPowGainFcId\,dB more closely than the same model given only the measurement locations (\LbPowGainFcOod\,dB in held-out cities).
The gain persists under a simulator with diffraction.
We will release the model, the benchmark, the simulator settings and the evaluation code.
\end{abstract}

\begin{center}
\vspace{2pt}
\includegraphics[width=\linewidth]{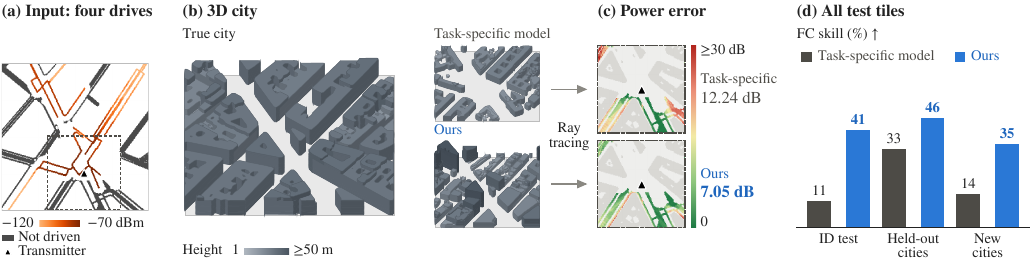}
\captionsetup{hypcap=false}
\captionof{figure}{From four drives in a held-out city (a), \method{} and the best task-specific model each sample 16 possible 3D cities; (b) shows one of each next to the true city at twice their scale. After ray tracing, each street near the transmitter (dashed box, half the tile width) is colored by its mean error to ray-traced power over the 16 samples (c), and (d) gives the forward-consistency (FC) skill per test set (empty tile 0\%, true city 100\%; ID: in-distribution).}
\captionsetup{hypcap=true}
\label{fig:teaser}
\vspace{4pt}
\end{center}

\section{Introduction}
\label{sec:intro}
Mapping buildings from radio is a long-standing goal in wireless sensing.
A receiver driven along a few streets records the power of a transmitter (TX), and because buildings block and reflect the signal, these readings depend on the 3D shape of the city.
Recovering that shape is ill-posed, since the power is known only along the driven streets and many cities fit the same readings.
Prior work recovers occupancy grids~\cite{irish2014belief}, building heights from global navigation satellite system (GNSS) or cellular data~\cite{lines2021crowdsourced} or building outlines~\cite{wang2025radiodiffinverse}, and reduces the ambiguity with known footprints, small areas or binary layouts.

Image editors~\cite{brooks2023instructpix2pix,wu2025qwenimage} offer another route, because they have learned how urban scenes look.
We ask whether that prior can narrow down the cities that fit a few readings.
Radio makes the answer testable: a ray tracer computes the power that a transmitter produces in any 3D city~\cite{hoydis2023sionna}.
We re-simulate each predicted city and compare its power with ray-traced power on unseen streets.
This check matters for any inversion with a generative prior, since a city that only looks plausible can score well on geometry and still fail it.
In distribution, the task-specific networks close at most \LbSkillBestId\% of the power gap between an empty tile and the true city, and several re-simulate worse than an empty tile.

We introduce \method{}, which fine-tunes Qwen-Image-2.1~\cite{qwen2026qwenimage21,zhao2026qwenimage2}, an open-weight image editor, with low-rank adapters (LoRA)~\cite{hu2022lora} through its native editing interface.
We encode the measured power as a reference image and state the task in the instruction, so the editor returns samples of the 3D city at the scale of 16\,m blocks.
Three checks show that \method{} uses the measurements themselves.
In re-simulation, \method{} closes \LbSkillOursId\% of this power gap.
At the same training budget, the same model given only the locations of the measurements matches this power less closely.
Both results hold in unseen cities and under a simulator that adds diffraction, which was absent from training.

To check such models, we build \bench{} (\cref{fig:overview}). It has \DCCities{} cities, \DCHeldCities{} of them held out, plus \DCNewCities{} test-only cities on \DCNewContinents{} continents; every $256\times256$\,m tile has building heights, 100 ray-traced radio maps and 16 measurement drives along its streets.
Because the inverse answer is not unique, we score samples as forecasts with proper scoring rules and run the three checks for every method with the same protocol.
Our main score is FC skill, the share of the power gap (\cref{sec:protocol-fc}); for geometry we use the continuous ranked probability score (CRPS) on 16\,m blocks.
On \bench{}, \method{} leads task-specific networks and diffusion from scratch in both, also in held-out cities and in new cities, where it closes \LbSkillOursNew\% of the power gap against \LbSkillBestNew\% for the strongest network.

In summary, we contribute:
\begin{itemize}
\item \textbf{\method{}: fine-tuning teaches an image editor to read cities from radio measurements.} Low-rank adapters alone make an open-weight editor read 3D cities at the scale of 16\,m blocks from a few drives.
\item \textbf{\bench{}, a benchmark with a ray tracer as referee.} \DCAllCities{} cities, \DCTestOnlyCities{} of them never used for training or model selection. The protocol scores the many valid cities with proper scoring rules, re-simulates them against unseen streets and adds a locations-only control.
\item \textbf{Received power carries recoverable 3D structure, and reading it takes little compute or data.} At equal budget, the measured powers bring re-simulated cities \LbPowGainFcId\,dB closer to the true power on unseen streets than the same model trained on the measurement locations alone (\LbPowGainFcOod\,dB in held-out cities). After \LbEightKGpuh\ GPU-hours of fine-tuning, \method{} already leads the strongest task-specific network on block CRPS and FC in held-out cities (\LbEightKOod\,m, \LbEightKFcOod\,dB); with 10\% of the training tiles it beats diffusion trained from scratch. Trained from scratch with the same interface, data and updates, a \PtwoParams{} transformer is \PtwoGapOod\,m behind a read-only adapter on the frozen, pretrained \LbComputeOursBackbone{} editor in held-out cities. On synthetic tiles, \method{} leads diffusion from scratch by \JiaLeadC\,m with urban building layouts and by \JiaLeadN\,m with non-urban ones.
\end{itemize}

\section{Related work}
\label{sec:related}

\paragraph{Evaluating physics in generative models.}
Benchmarks for generative models score prompt alignment, visual quality and, increasingly, physical plausibility, using learned metrics, vision--language judges, human ratings, filmed outcomes or simulated interventions~\cite{huang2024vbench,bansal2024videophy,meng2024phygenbench,motamed2025physicsiq,begiristain2026cronos}.
InverseBench~\cite{zheng2025inversebench} scores diffusion priors that use the known forward operator against a reference solution.
In \bench{} the input is a measurement and the answer is a distribution scored with proper scoring rules~\cite{gneiting2007strictly}. The simulator checks all samples, operator-aware or not.

\paragraph{Geometry from radio signals.}
Ray tracers compute the received power of a known city~\cite{hoydis2023sionna}. Learned radio-map methods solve this forward problem or complete sparse samples into dense maps, with CNNs~\cite{levie2021radiounet,lee2023pmnet}, completion networks~\cite{teganya2020datadriven,shrestha2022deep,zhao2023nerf2}, diffusion and flow models~\cite{wang2024radiodiff,wang2025radiodiff3d,jia2025radioflow,liu2025wifidiffusion} or visual foundation models adapted with control branches~\cite{liu2026controlradio,yang2026rfwm,zhang2023controlnet}.
\begin{table}[t]
\caption{\textbf{Radio-map datasets.} Inv.: geometry from radio (WAIR-D: 2-D layouts); held out: test-only cities; --: not reported.}
\label{tab:datasets}
\centering
\footnotesize
\setlength{\tabcolsep}{6pt}
\renewcommand{\arraystretch}{1.10}
\begin{tabular}{@{}lccccccc@{}}
\toprule
Dataset & Cities & Tiles & TX & Heights & Routes & Inv. & Held out \\
\midrule
RadioMapSeer~\cite{levie2021radiounet} & 6 & 701 & 80 & fixed & $\times$ & $\times$ & $\times$ \\
RM3DSeer~\cite{yapar2022dataset} & 6 & 701 & 80 & random & $\times$ & $\times$ & $\times$ \\
UrbanRadio3D~\cite{wang2025radiodiff3d} & 6 & 701 & 200 & varying & $\times$ & $\times$ & $\times$ \\
WAIR-D~\cite{huangfu2022waird} & $>$40 & 10\,k & 5 & -- & $\times$ & \checkmark & $\times$ \\
SpectrumNet~\cite{zhang2025spectrumnet} & -- & 15.3\,k & -- & mapped & $\times$ & $\times$ & $\times$ \\
RMDirBerlin~\cite{jaensch2024directive} & 1 & 424 & -- & mapped & $\times$ & $\times$ & $\times$ \\
\ourrow \bench{} & \DCCities\,+\,\DCNewCities & \DCAllTilesK\,k & 100 & mapped & \checkmark & \checkmark & \checkmark \\
\bottomrule
\end{tabular}
\end{table}

Their datasets provide geometry as input and simulated maps as targets~\cite{yapar2022dataset,yapar2023firstchallenge,yapar2025samplingassisted}. The widely used ones share 701 tiles of six cities with fixed or narrow-range heights, newer ones use mapped heights~\cite{zhang2025spectrumnet,jaensch2024directive}, and all place receivers on grids or at random points (\cref{tab:datasets}; road-constrained sampling:~\cite{qiu2026trajectory}). Real measurements with a city model cover single areas~\cite{li2024geo2sigmap,eller2022planner,wiedner2026vienna}.
In the inverse direction, signal blockage has been turned into occupancy grids~\cite{irish2014belief}, building heights from GNSS or cellular data~\cite{lines2021crowdsourced,wang2025bittobrick} and building maps from drone measurements~\cite{esrafilian2017citymap}. Radio tomography linearly inverts link attenuation~\cite{wilson2010rti,mostofi2013cooperative,depatla2015xray}.
Learning-based work reconstructs an environment together with the radio map or channel~\cite{chen2024diffraction,hehn2025wigatr,zhao2026emwm,moon2026channel2world} or a 2-D layout from link channels~\cite{huangfu2022waird}, or recovers building outlines with a diffusion prior~\cite{wang2025radiodiffinverse}.
These rely on known footprints, small areas or binary outlines and their own data. Heights otherwise come from images or satellites~\cite{mou2018im2height,chen2025sarheight}, and city generators~\cite{xie2024citydreamer} use no measurements.

\paragraph{Image editing and generative priors.}
Diffusion models~\cite{ho2020denoising,song2021scorebased,song2021denoising} solve inverse problems by guidance with a known operator~\cite{chung2023dps,kawar2022ddrm,song2023pseudoinverse,daps2025,huang2024diffusionpde} or as conditional models~\cite{lo2024roofdiffusion}.
Instruction-based editors map an image and an instruction to a new image~\cite{brooks2023instructpix2pix,wu2025qwenimage,gan2024instructcv,geng2024instructdiffusion}. Large image generators and editors fine-tuned for dense prediction transfer their priors to geometry~\cite{ke2024marigold,wang2025fe2e,he2025lotus}. LoRA~\cite{hu2022lora} reduces trainable parameters.
Unlike these and ControlRadio~\cite{liu2026controlradio}, which generates radio maps from layouts, \method{} fine-tunes an editor to recover geometry from physical measurements, not photographs. \bench{} gives editors, task-specific networks and generators trained from scratch the same data and checks.

\newpage
\section{\method{}: reading a city as an image edit}
\label{sec:model}
\begin{figure*}[t]
\centering
\includegraphics[width=\linewidth]{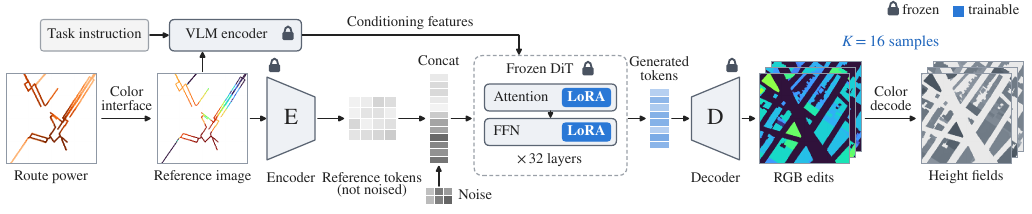}
\caption{\textbf{\method{} reads a city as an image edit.} A color interface draws the powers measured along the routes as an image for a frozen editor; only its LoRA adapters are trained, and its $K$ outputs decode to building heights.}
\label{fig:method}
\end{figure*}

\method{} turns the inverse radio problem into an edit for a pretrained image editor.
We draw the measurements as an image for the editor and decode its edited image into building heights (\cref{fig:method}).
We keep the editor's architecture, autoencoder, vision-language encoder, training objective and sampler, and train only low-rank adapters.
The mapping from measurements to geometry is thus learned through the editor's own interface, on top of its prior on how cities look.

\subsection{Reading a city}
\label{sec:bench-tasks}
A tile is a height field $H$ in meters on a $256\times256$ grid at 1\,m per pixel.
A transmitter has a position, antenna height, type (macro or micro cell) and rooftop flag.
A ray tracer maps tile and transmitter to a received-power map $P$ in dBm.

Reading a city means recovering $H$ from measurements.
In a scene, a receiver driven through the tile records one transmitter's power.
We rasterize its drives into a mask $M\in\{0,1\}^{256\times256}$ and encode the observed power $R$ as
\begin{equation}
Y_i=M_i\,\frac{\clip(R_i,-120,-70)+120}{50}.
\label{eq:encoding}
\end{equation}
The mask comes from the route coordinates, never from the powers, so a missing reading differs from a reading at the receiver floor (no detectable signal).
Many cities fit the same measurements, so the target is the posterior $p(H\mid Y,M)$, and a method submits $K=16$ height fields per scene.
The transmitter's position is not given.

\subsection{Physics as color images}
\label{sec:bench-interface}
A fixed color interface draws every physical array as an image.
Heights use the turbo colormap over 0--255\,m on a square-root scale.
Powers use the same colormap over $[-120,-70]$\,dBm.
Measurement routes are three-pixel lines colored by their power on a white background.
\method{}'s output is decoded by matching the mean color of each 1\,m cell to the nearest colormap entry.
The interface's maximum decoding error is 0.63\,m (appendix).

\subsection{Editing with a reference image}
\label{sec:model-arch}
We build \method{} on Qwen-Image-2.1, an open-weight model of the Qwen-Image family~\cite{zhao2026qwenimage2,qwen2026qwenimage21}: a 7.1B-parameter diffusion transformer that generates images and edits them given reference images and an instruction.
We use its editing path unchanged.
The input image enters twice: with the instruction through the frozen vision-language encoder, whose features condition the transformer, and through the autoencoder as reference tokens that precede the generated tokens.
The base model stays frozen, and low-rank adapters~\cite{hu2022lora} of rank 64 act on the attention and feed-forward projections of the transformer.
The instruction adds nothing beyond the reference image.

\subsection{Training}
\label{sec:model-train}
We keep the base model's flow-matching objective~\cite{lipman2023flow} and its noise schedule.
The loss is computed on the generated tokens only, and the reference tokens are not noised.
For a reading scene of a training tile, we draw one to eight of its 16 drives at random, so the model sees measurements from a single drive up to twice the test density.
The task-specific models use the same draws.
Each training pair is rotated or reflected by one of the eight symmetries of the square ($D_4$), jointly for input and target.
On the training split, 160k updates match the task-specific models' sample budget for reading; 80k more follow at a lower learning rate.
We also train the adapters on an auxiliary write edit (city and transmitter to radio map) in equal shares with reading.
We select the checkpoint by the sum of the two edits' validation scores (block CRPS and write RMSE), a rule fixed in advance.

\subsection{Sampling and decoding}
\label{sec:model-sample}
At test time we draw $K$ edits per input from different seeds with the base model's sampler (50 Euler steps without classifier-free guidance) and decode each.
The spread of the $K$ decoded cities is the model's uncertainty, scored without recalibration.
We will release the model, the benchmark, the simulator settings and the evaluation code, with the code under the Apache-2.0 license and the adapters under the base model's license.

\section{\bench{}}
\label{sec:benchmark}
\begin{figure*}[t]
\centering
\includegraphics[width=\linewidth]{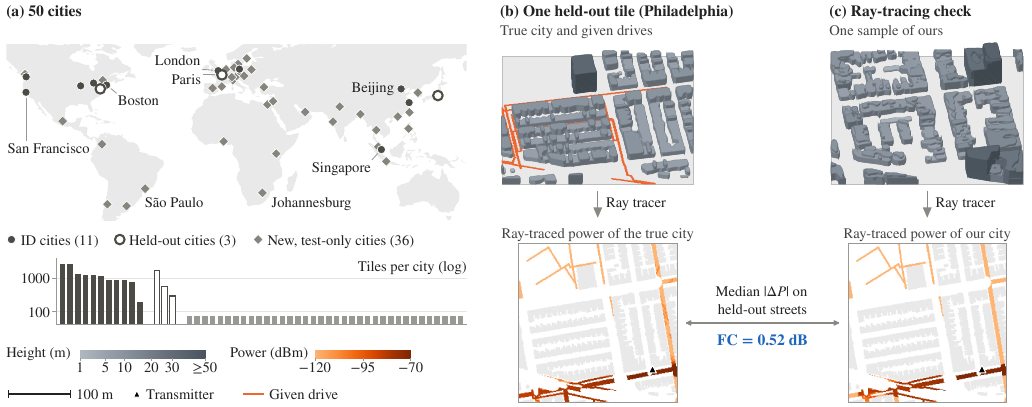}
\caption{\textbf{\bench{}.} (a) ID, held-out and new cities; (b) a held-out tile where \method{} gains most, with four given drives; (c) our sample. Bottom row: both cities ray-traced to check that ours reproduces the true power; FC is the median $|\Delta P|$ on held-out streets.}
\label{fig:overview}
\end{figure*}
\bench{} pairs every city tile with ray-traced radio maps and measurement routes, so every city that a method reads is scored against the true heights and can be re-simulated (\cref{fig:overview}).

\subsection{Cities, radio maps and routes}
\label{sec:bench-data}
\paragraph{Cities.}
\bench{} contains \DCTiles{} tiles of $256\times256$\,m from \DCCities{} cities in North America, Europe and Asia, with the cores of New York, Toronto and Boston kept apart from their suburbs. A test-only set comes from \DCNewCities{} further cities.
Building footprints come from a fixed OpenStreetMap snapshot.
A building takes its mapped height or storey count, or a measured height from airborne LiDAR in the U.S.\ or the official databases of Tokyo, Paris and Toronto. Buildings with neither take a height from a prior fitted on all labeled buildings of the same city, including test tiles (other cities for the Toronto suburbs). Rescored against the six main priors refit on training tiles, their test tiles differ by about \RefitChgHi\,m in block CRPS (appendix). No method is trained or selected on a held-out or new city.

\paragraph{Radio maps and routes.}
Every tile has 100 transmitters (macro cells at 25\,m, micro at 10\,m). Each transmitter has a power map traced by Sionna RT~\cite{hoydis2023sionna} with up to five reflections at 2.4\,GHz and 0\,dBm equivalent isotropically radiated power (EIRP).
We re-trace the in-distribution test tiles and held-out cities with the same ray tracer, adding diffraction and wall transmission, as a \emph{physics-shift} set.
Every tile has 16 drives, continuous routes of mostly 300--500\,m on its OpenStreetMap roads, shared by all its transmitters.
A validation or test scene gives drives 0--3 (median \RSLenMed\,km in total, visiting \RSCovMed\% of pixels); training tiles give all 16.
Streets untouched by the four given drives are held out for the checks of \cref{sec:protocol-fc}.
Tiles with too few roads are dropped (2.3\%); those with short or sparse drives are flagged (appendix).

\paragraph{Splits.}
Paris, Tokyo and Philadelphia (\DCHeldTiles{} tiles) are held out entirely. In the other \DCTrainCities{} cities, 2\,km squares go to training, validation and in-distribution (ID) test at about 80/10/10\% (\DCTrainTiles{}, \DCValTiles{} and \DCTestTiles{} tiles).
To test generalization across continents, \DCNewCities{} \emph{new cities} in \DCNewRegions{} regions (\cref{fig:overview}a) contribute \DCNewPerCity{} tiles each, drawn with a fixed seed (\DCNewTiles{} tiles), built in the same way and used only for testing.

\subsection{Scores}
\label{sec:protocol}
Submissions are arrays, so the same code scores all methods. Image models use the color interface (\cref{sec:bench-interface}).

\paragraph{Block CRPS.}
\label{sec:protocol-scores}
We compare the $K$ sampled means $x_{1:K}$ of each $16\times16$-pixel block with its true mean $y$ using the continuous ranked probability score
\begin{equation}
\CRPS_K(x_{1:K},y)=\frac1K\sum_{k}|x_k-y|-\frac{1}{2K^2}\sum_{k,\ell}|x_k-x_\ell| ,
\label{eq:crps}
\end{equation}
a proper scoring rule that penalizes bias and wrong spread~\cite{gneiting2007strictly} (other block sizes in the appendix).
Block CRPS is primary for geometry; secondary are the energy score (ES), the mean absolute error (MAE) of the per-pixel sample median ($L_1$-optimal), building intersection over union (IoU) and 90\% interval coverage (Cov$_{90}$). A fair CRPS is in the appendix.

Models without fine-tuning use 200 scenes per test set. Test tiles may overlap (never with training tiles), so we resample 2\,km squares for 95\% confidence intervals (CIs); differences between models in the text exclude zero unless noted.

\subsection{Checking the physics}
\label{sec:protocol-fc}
Three checks complement geometric scores with tests of physical consistency, signal use and transfer.

\paragraph{Forward consistency (FC).}
We place each sampled city in the benchmark's ray tracer, the forward model of the problem, and simulate the scene's transmitter at its true position.
We then compare simulated and true power on the held-out streets by their median absolute difference in dB (\cref{fig:overview}c).
A city fails if it fits the given drives but not the unseen streets.
Our main score is FC skill, $100(e-f)/(e-t)$, where $f$, $e$ and $t$ are the mean FC of a method, an empty tile and the true city (ray-tracing noise).
Height edits alone change FC. When the true city's heights are scaled by 0.75 or 1.25 or shifted by $\pm2$\,m, its FC rises by at least \LbRulerAddDownDiffId\,dB in distribution and \LbRulerAddUpDiffOod\,dB in held-out cities. Both are well above the \LbRulerRhoId\,dB of the unedited city on those scenes (appendix).
Across the methods of \cref{sec:exp}, CRPS and FC have Kendall $\tau_b$ of \LbTauCrpsFcId, \LbTauCrpsFcOod\ and \LbTauCrpsFcNew\ on the ID, held-out and new test sets.

\paragraph{Locations only.}
\label{sec:protocol-info}
Routes reveal geometry by themselves, since drives follow streets.
Retrained on the locations alone, with architecture, data and budget fixed, the same model gives the \emph{power gain}: the CRPS reduction from adding the powers. A clear gain shows that the model reads the signal.

\paragraph{Held-out cities and added physics.}
The held-out, new-city and physics-shift sets measure transfer to unseen cities, other continents and added diffraction and transmission.

\section{Experiments}
\label{sec:exp}
\subsection{Setup}
\label{sec:exp-setup}
\begin{table*}[t]
\caption{\textbf{Inverse leaderboard.} CRPS, ES and MAE in m, FC in dB, Skill in \% (empty tile 0, true city 100); best in bold, second underlined; grey rows and Cov$_{90}$ are not ranked; known TX: true transmitter given; n/a: not applicable.}
\label{tab:lb-inverse}
\centering
\footnotesize   %
\setlength{\tabcolsep}{3pt}   %
\renewcommand{\arraystretch}{0.95}   %
\resizebox{\linewidth}{!}{%
\resizebox{\linewidth}{!}{\begin{tabular}{@{}ll ccccccc ccc ccc@{}}
\toprule
 & & \multicolumn{7}{c}{In-distribution test} & \multicolumn{3}{c}{Held-out cities} & \multicolumn{3}{c}{New cities} \\
\cmidrule(lr){3-9}\cmidrule(lr){10-12}\cmidrule(l){13-15}
Track & Method & CRPS$\downarrow$ & ES$\downarrow$ & MAE$\downarrow$ & IoU$\uparrow$ & Cov$_{90}$ & FC$\downarrow$ & Skill$\uparrow$ & CRPS$\downarrow$ & FC$\downarrow$ & Skill$\uparrow$ & CRPS$\downarrow$ & FC$\downarrow$ & Skill$\uparrow$ \\
\midrule
No fine-tuning & {\notranked GPT Image 2} & {\notranked 11.33} & {\notranked 20.59} & {\notranked 12.51} & {\notranked 0.08} & {\notranked 0.39} & {\notranked 23.28} & {\notranked n/a} & {\notranked 13.08} & {\notranked 24.61} & {\notranked n/a} & {\notranked 11.26} & {\notranked 24.02} & {\notranked n/a} \\
 & {\notranked GPT Image 2, 3-shot} & {\notranked 7.16} & {\notranked 14.44} & {\notranked 7.41} & {\notranked 0.13} & {\notranked 0.74} & {\notranked 26.84} & {\notranked n/a} & {\notranked 8.45} & {\notranked 24.03} & {\notranked n/a} & {\notranked 7.21} & {\notranked 25.83} & {\notranked n/a} \\
 & {\notranked Qwen-Image-2.1} & {\notranked 78.21} & {\notranked 78.43} & {\notranked 93.01} & {\notranked 0.26} & {\notranked 0.13} & {\notranked 18.95} & {\notranked n/a} & {\notranked 76.25} & {\notranked 24.96} & {\notranked n/a} & {\notranked 77.81} & {\notranked 21.33} & {\notranked n/a} \\
\midrule
Task-specific & Heteroscedastic regression & 5.63 & 6.99 & 6.21 & 0.24 & 0.07 & 33.82 & $-$82 & 7.12 & 30.64 & $-$14 & 5.28 & 33.02 & $-$64 \\
 & Deep ensemble & 5.26 & 6.54 & 6.10 & 0.24 & 0.16 & 33.80 & $-$82 & 6.78 & 30.64 & $-$14 & 4.93 & 33.01 & $-$64 \\
 & Correlated residual & 3.66 & 5.19 & 5.99 & \second{0.27} & 0.61 & 30.60 & $-$64 & 5.60 & 27.58 & $-$3 & 3.65 & 29.97 & $-$48 \\
 & Rectified flow & 2.89 & 4.70 & 4.40 & 0.26 & 0.79 & 18.18 & 3 & 5.35 & 19.79 & 27 & 3.18 & 18.90 & 7 \\
 & Occupancy, then height & \second{2.77} & \second{4.62} & \second{4.20} & 0.25 & 0.78 & \second{16.58} & \second{11} & \second{5.27} & \second{18.07} & \second{33} & \second{3.08} & \second{17.44} & \second{14} \\
\midrule
From scratch & Diffusion from scratch & 2.95 & 4.78 & 4.45 & 0.24 & 0.81 & 19.05 & $-$2 & 5.38 & 20.46 & 24 & 3.21 & 19.47 & 4 \\
 & Diffusion + PMNet guidance & 2.92 & 4.73 & 4.44 & 0.25 & 0.80 & 18.05 & 3 & 5.34 & 19.68 & 27 & 3.17 & 18.63 & 8 \\
 & {\notranked \quad with known TX} & {\notranked 2.86} & {\notranked 4.66} & {\notranked 4.41} & {\notranked 0.26} & {\notranked 0.80} & {\notranked 16.37} & {\notranked 13} & {\notranked 5.25} & {\notranked 18.54} & {\notranked 31} & {\notranked 3.10} & {\notranked 17.28} & {\notranked 15} \\
 & RadioDiff-Inverse sampler~\cite{wang2025radiodiffinverse} & 2.92 & 4.74 & 4.49 & 0.26 & 0.79 & 17.54 & 6 & 5.33 & 19.30 & 28 & 3.17 & 18.37 & 9 \\
\midrule
Fine-tuned & {\notranked Qwen-Image 20B (T2I) + LoRA} & {\notranked 2.68} & {\notranked 4.50} & {\notranked 4.10} & {\notranked 0.27} & {\notranked 0.80} & {\notranked 15.15} & {\notranked 19} & {\notranked 5.23} & {\notranked 17.51} & {\notranked 35} & {\notranked 3.03} & {\notranked 16.36} & {\notranked 19} \\
\ourrow  & \method{} (ours) & \best{2.34} & \best{4.09} & \best{3.74} & \best{0.34} & 0.81 & \best{11.17} & \best{41} & \best{4.86} & \best{14.49} & \best{46} & \best{2.75} & \best{13.19} & \best{35} \\
\midrule
Reference & True city & 0.00 & 0.00 & 0.00 & 1.00 & n/a & 0.23 & 100 & 0.00 & 0.22 & 100 & 0.00 & 0.22 & 100 \\
 & Empty tile & 4.30 & 7.33 & 4.30 & 0.00 & n/a & 18.69 & 0 & 8.28 & 26.87 & 0 & 5.03 & 20.26 & 0 \\
 & Another tile & 6.32 & 9.73 & 7.14 & 0.14 & n/a & 24.35 & $-$31 & 11.29 & 25.67 & 4 & 6.86 & 25.44 & $-$26 \\
\bottomrule
\end{tabular}}
}
\end{table*}
\begin{figure*}[t]
\centering
\includegraphics[width=0.96\linewidth]{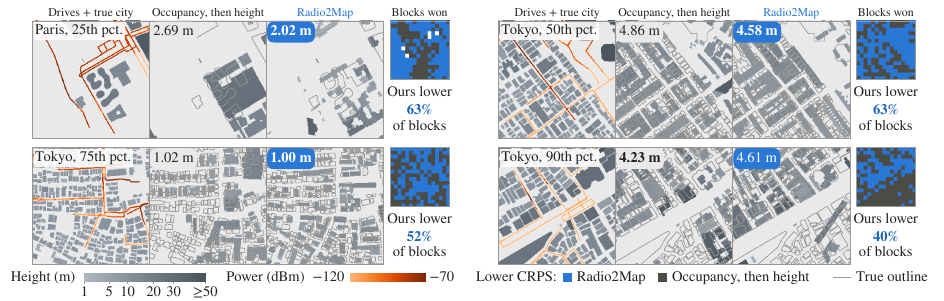}
\caption{\textbf{Held-out tiles at fixed ranks.} Tiles at the 25th, 50th, 75th and 90th percentile of the CRPS gap per tile between \method{} and ``Occupancy, then height''; grey lines: true buildings; numbers: block CRPS (lower in bold). Right: the better model per 16\,m block (blue: \method{}; grey: ``Occupancy, then height''; white: tie).}
\label{fig:qual-pct}
\end{figure*}
\paragraph{Image models without fine-tuning.}
They test the need for adaptation: GPT Image 2 and Qwen-Image-2.1 receive the input, a color legend and an encoding note, and GPT Image 2 also three solved examples. They run on the light subset with $K=8$.

\paragraph{Task-specific models and diffusion from scratch.}
We train heteroscedastic regression~\cite{kendall2017uncertainties}, deep ensembles~\cite{lakshminarayanan2017deepensemble}, correlated residuals, rectified flow~\cite{liu2023rectified,lipman2023flow}, occupancy--height generators and a diffusion model from scratch. We also guide it with a trained PMNet~\cite{lee2023pmnet} that receives an estimated or the true transmitter (appendix).

\paragraph{Fine-tuned image models.}
Qwen-Image's 20B text-to-image checkpoint~\cite{wu2025qwenimage} is a reference with a larger generator (one seed, 80k steps). We fine-tune it through a side encoder with the same LoRA protocol and the first stage's sample budget for reading. The ablations compare interfaces on our base model.
\cref{fig:qual-pct,fig:tilescatter} show \method{} at its final checkpoint with seed 42. For the other tables and figures, seeds and checkpoints are stated where they are cited or in the appendix.

\subsection{Does the editor read cities?}
\label{sec:exp-read}
\begin{figure}[!t]
\centering
\includegraphics[width=0.76\linewidth]{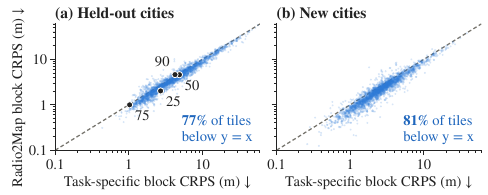}
\caption{\textbf{\method{} is more accurate on most tiles.} Block CRPS per tile of the strongest task-specific model (x) and \method{} (y) on all 2,606 held-out-city (a) and 2,592 new-city tiles (b); dots below the diagonal favor \method{}.}
\label{fig:tilescatter}
\end{figure}

\method{} reads cities more accurately than every task-specific model and diffusion from scratch, in distribution and in held-out cities (\cref{tab:lb-inverse}). Its block CRPS is \LbInvIdOurs\ and \LbInvOodOurs\,m (three-seed mean), against \LbInvIdBest\ and \LbInvOodBest\,m for the strongest task-specific model (appendix; \cref{fig:tilescatter,fig:qual-pct}).
On the same tiles, diffusion from scratch reaches \LbInvIdDiff\ and \LbInvOodDiff\,m, above the block CRPS of the adapted editor.
PMNet guidance at the true transmitter yields \LbInvIdDps\ and \LbInvOodDps\,m, an operator-aware reference.

Re-simulated at the true transmitter, the read cities match held-out streets to within \LbInvFcOursId\,dB in distribution and \LbInvFcOursOod\,dB in held-out cities (final checkpoint, three-seed mean). True-city FC is \LbRefFcTruthId\,/\,\LbRefFcTruthOod\,dB and empty-tile FC \LbRefFcEmptyId\,/\,\LbRefFcEmptyOod\,dB, and the read cities close \LbFcSkillOursId\% and \LbFcSkillOursOod\% of the gap between the two (\cref{tab:powers}b).
Geometry scores rank the methods almost as FC does but compress the gaps. The strongest task-specific network trails slightly (\LbInvIdBest\ against \LbInvIdOurs\,m CRPS), yet its cities re-simulate barely better than an empty tile (\cref{tab:lb-inverse}). This is why \bench{} ray-traces every scored city.

Without fine-tuning, the base editor does not read cities (most pixels fall off the color scale). On the held-out light subset it reaches \LbNoFtCrpsOod\,m, against \LbLightGptZsCrpsOod\,m for GPT Image 2 and \LbLightOursCrpsOod\,m for \method{}.
\begin{table*}[t]
\caption{\textbf{What the measured powers carry.} (a) Other powers, FC at a second transmitter; (b) training input, FC skill as in Tab.~2, subscript all: every held-out pixel. Unranked grey rows: 16 samples voted into one city (n/a: CRPS needs samples).}
\label{tab:powers}
\centering
\begin{minipage}[c]{0.37\linewidth}\centering
{\footnotesize\textbf{(a)} Same routes, other powers (held-out cities)}\par\vspace{2pt}
\resizebox{\linewidth}{!}{%
\footnotesize
\setlength{\tabcolsep}{3pt}
\resizebox{\linewidth}{!}{\begin{tabular}{@{}>{\raggedright\arraybackslash\hangindent=1em\hangafter=1}p{3.55cm} cc@{}}   %
\toprule
Input to \method{} (same routes) & CRPS (m)$\downarrow$ & FC (dB)$\downarrow$ \\   %
\midrule
\ourrow Powers of the test scene & \LbSwapCrpsTest & \LbSwapFcTest \\
Powers of another transmitter of the tile & \LbSwapCrpsTxb & \LbSwapFcTxb \\
Powers from another tile & \LbSwapCrpsSwap & \LbSwapFcSwap \\
Locations only (retrained) & \LbSwapCrpsPos & \LbSwapFcPos \\
\midrule
Empty tile & \LbSwapCrpsEmpty & \LbSwapFcEmpty \\
\bottomrule
\end{tabular}}
}
\end{minipage}\hfill
\begin{minipage}[c]{0.61\linewidth}\centering
{\footnotesize\textbf{(b)} Training input: locations only or with powers}\par\vspace{2pt}
\resizebox{\linewidth}{!}{%
\footnotesize
\setlength{\tabcolsep}{3pt}
\renewcommand{\arraystretch}{0.92}   %
\resizebox{\linewidth}{!}{\begin{tabular}{@{}l cc cc cc cc cc@{}}
\toprule
 & \multicolumn{2}{c}{CRPS (m)$\downarrow$} & \multicolumn{2}{c}{FC (dB)$\downarrow$} & \multicolumn{2}{c}{Skill (\%)$\uparrow$} & \multicolumn{2}{c}{FC$_\text{all}$ (dB)$\downarrow$} & \multicolumn{2}{c}{Skill$_\text{all}$ (\%)$\uparrow$} \\
\cmidrule(lr){2-3}\cmidrule(lr){4-5}\cmidrule(lr){6-7}\cmidrule(lr){8-9}\cmidrule(l){10-11}
Training & ID & H.o. & ID & H.o. & ID & H.o. & ID & H.o. & ID & H.o. \\
\midrule
Locations only, 160k & 2.86 & 5.64 & 18.79 & 20.92 & $-$1 & 22 & 9.41 & 8.16 & 50 & 70 \\
\method{}, 160k & \second{2.37} & \second{4.88} & \second{11.40} & \second{14.72} & \second{39} & \best{46} & \second{3.92} & \second{3.38} & \second{79} & \best{88} \\
\ourrow \method{} (ours) & \best{2.34} & \best{4.86} & \best{11.17} & \best{14.49} & \best{41} & \best{46} & \best{3.79} & \best{3.27} & \best{80} & \best{88} \\
\midrule
{\notranked Diffusion, vote} & {\notranked n/a} & {\notranked n/a} & {\notranked 13.89} & {\notranked 16.94} & {\notranked 26} & {\notranked 37} & {\notranked 6.09} & {\notranked 5.61} & {\notranked 68} & {\notranked 79} \\
{\notranked \method{}, vote} & {\notranked n/a} & {\notranked n/a} & {\notranked 8.42} & {\notranked 11.93} & {\notranked 56} & {\notranked 56} & {\notranked 2.88} & {\notranked 3.15} & {\notranked 85} & {\notranked 88} \\
\midrule
True city & 0.00 & 0.00 & 0.23 & 0.22 & 100 & 100 & 0.09 & 0.04 & 100 & 100 \\
Empty tile & 4.30 & 8.28 & 18.69 & 26.87 & 0 & 0 & 18.69 & 26.87 & 0 & 0 \\
\bottomrule
\end{tabular}}
}
\end{minipage}
\end{table*}
\subsection{Does it carry over?}
\label{sec:exp-carry}
Reading transfers to unseen cities and to added physics (\cref{tab:generalize}).
\begin{table}[t]
\caption{\textbf{Generalization.} Block CRPS on unseen cities and under a simulator with diffraction and transmission; subscripts: scenes with FC.}
\label{tab:generalize}
\centering
\footnotesize
\setlength{\tabcolsep}{7.5pt}
\renewcommand{\arraystretch}{1.08}
\begin{tabular}{@{}l cc >{\columncolor{ourrow}}c >{\columncolor{ourrow}[\tabcolsep][0pt]}c@{}}   %
\toprule
 & \multicolumn{3}{c}{Block CRPS (m)$\downarrow$} & FC (dB)$\downarrow$ \\
\cmidrule(lr){2-4}
Test set & Task-sp. & Diffusion & Ours & Ours \\
\midrule
ID test & \second{\LbInvIdBest} & \LbInvIdDiff & \best{\LbInvIdOurs} & \LbInvFcOursId \\
Held-out cities & \second{\LbInvOodBest} & \LbInvOodDiff & \best{\LbInvOodOurs} & \LbInvFcOursOod \\
\midrule
New cities, all (36) & \second{\LbInvNewBest} & \LbInvNewDiff & \best{\LbInvNewOurs} & \GenNewAllFcOurs \\
\quad Europe (12) & \second{\GenRegEuropeTask} & \GenRegEuropeDiff & \best{\GenRegEuropeOurs} & \GenRegEuropeFc$_{\scriptscriptstyle\GenRegEuropeFcN}$ \\
\quad Latin America (5) & \second{\GenRegLatinAmericaTask} & \GenRegLatinAmericaDiff & \best{\GenRegLatinAmericaOurs} & \GenRegLatinAmericaFc$_{\scriptscriptstyle\GenRegLatinAmericaFcN}$ \\
\quad Africa (4) & \second{\GenRegAfricaTask} & \GenRegAfricaDiff & \best{\GenRegAfricaOurs} & \GenRegAfricaFc$_{\scriptscriptstyle\GenRegAfricaFcN}$ \\
\quad Southeast Asia (4) & \second{\GenRegSoutheastAsiaTask} & \GenRegSoutheastAsiaDiff & \best{\GenRegSoutheastAsiaOurs} & \GenRegSoutheastAsiaFc$_{\scriptscriptstyle\GenRegSoutheastAsiaFcN}$ \\
\quad East Asia (3) & \second{\GenRegEastAsiaTask} & \GenRegEastAsiaDiff & \best{\GenRegEastAsiaOurs} & \GenRegEastAsiaFc$_{\scriptscriptstyle\GenRegEastAsiaFcN}$ \\
\quad Middle East (3) & \second{\GenRegMiddleEastTask} & \GenRegMiddleEastDiff & \best{\GenRegMiddleEastOurs} & \GenRegMiddleEastFc$_{\scriptscriptstyle\GenRegMiddleEastFcN}$ \\
\quad South Asia (3) & \second{\GenRegSouthAsiaTask} & \GenRegSouthAsiaDiff & \best{\GenRegSouthAsiaOurs} & \GenRegSouthAsiaFc$_{\scriptscriptstyle\GenRegSouthAsiaFcN}$ \\
\quad North America (2) & \second{\GenRegNorthAmericaTask} & \GenRegNorthAmericaDiff & \best{\GenRegNorthAmericaOurs} & \GenRegNorthAmericaFc$_{\scriptscriptstyle\GenRegNorthAmericaFcN}$ \\
\midrule
Physics shift, ID & \second{\GenPhysIdTask} & \GenPhysIdDiff & \best{\GenPhysIdOurs} & \GenPhysIdFc$_{\scriptscriptstyle\GenPhysIdFcN}$ \\
Physics shift, held-out & \second{\GenPhysOodTask} & \GenPhysOodDiff & \best{\GenPhysOodOurs} & \GenPhysOodFc$_{\scriptscriptstyle\GenPhysOodFcN}$ \\
\bottomrule
\end{tabular}

\end{table}
On the 36 new cities on \DCNewContinents{} continents our block CRPS is \LbInvNewOurs\,m (three seeds), against \LbInvNewBest\,m for the strongest task-specific model, and it ranges from \GenRegOursMin\ to \GenRegOursMax\,m across the eight regions (appendix).
FC rises by \LbFcShiftOurs\,dB from ID to held-out cities and is \GenPhysIdFc\ and \GenPhysOodFc\,dB under added diffraction and transmission (\cref{tab:generalize}).
With these effects, unseen in training, the measured powers still bring re-simulated power \LbPhysBGainFcId\ and \LbPhysBGainFcOod\,dB closer to the truth than locations alone at the same 160k-update budget.

\label{sec:exp-failures}%
By tile type (appendix), \method{} has the lowest block CRPS and FC of the compared models in every row, from \StrataOursSuburbs\,m on suburban tiles to \StrataOursHighrise\,m on high-rise tiles.
On new cities its CRPS is \StrataOursEmptyPctNewEst\% of an empty tile's on tiles with mostly estimated heights and \StrataOursEmptyPctNewMapped\% on mostly mapped ones, so estimated heights do not hold it back.
On blocks with measured heights (LiDAR or official city models), available in six ID cities and the three held-out cities, it leads the strongest task-specific network by \MeasBlkGapId\ and \MeasBlkGapOod\,m.
\begin{table*}[t]
\caption{\textbf{Ablations and cost.} (a) One change per row from \method{} at 160k; block CRPS in m and FC in dB (H.o.: held-out cities); (b) backbone and trained parameters, training GPU-hours and seconds per scene for $K=16$ samples on one GPU. Seed 42 unless marked.}
\label{tab:ablation}
\centering
\begin{minipage}[c]{0.485\linewidth}\centering
{\footnotesize\textbf{(a)} Ablations}\par\vspace{1pt}
\resizebox{\linewidth}{!}{%
\footnotesize
\setlength{\tabcolsep}{3pt}
\resizebox{\linewidth}{!}{\begin{tabular}{@{}l ccc@{}}
\toprule
Variant & CRPS ID$\downarrow$ & CRPS H.o.$\downarrow$ & FC H.o.$\downarrow$ \\
\midrule
\ourrow \method{}, 160k & \best{\LbAblRefCrpsId} & \best{\LbAblRefCrpsOod} & \best{\LbAblRefFcOod} \\  %
\midrule
No fine-tuning, light subset & \LbNoFtCrpsId & \LbNoFtCrpsOod & \LbNoFtFcOod \\  %
Locations only, 160k, 3 seeds & \LbLocCrpsId & \LbLocCrpsOod & \LbLocFcOod \\  %
Side encoder, read only, 80k, 3 seeds & \LbAblSideCrpsId & \LbAblSideCrpsOod & \LbAblSideFcOod \\  %
Read only (no write edit) & \best{\LbAblReadCrpsId} & \second{\LbAblReadCrpsOod} & \best{\LbAblReadFcOod} \\
10\% of training tiles, 3 seeds & \LbFsRmTenId & \LbFsRmTenOod & \LbFsRmTenFcOod \\
1\% of training tiles, 3 seeds & \LbFsRmOneId & \LbFsRmOneOod & \LbFsRmOneFcOod \\
\bottomrule
\end{tabular}}
}
\end{minipage}\hfill
\begin{minipage}[c]{0.485\linewidth}\centering
{\footnotesize\textbf{(b)} Cost}\par\vspace{1pt}
\resizebox{\linewidth}{!}{%
\centering
\footnotesize
\setlength{\tabcolsep}{3pt}
\resizebox{\linewidth}{!}{\begin{tabular}{@{}l cccc@{}}
\toprule
Method & Backbone & Trained & GPU-h & s / scene \\
\midrule
Occupancy, then height & 129M & 129M & 22.3 & 3.6 \\
Rectified flow & 64M & 64M & 11.1 & 1.6 \\
Diffusion from scratch & 64M & 64M & 7.4 & 1.8 \\
Qwen-Image 20B (T2I) + LoRA & 20.4B & 311M & 280 & 27 \\
\method{}, 8k, 3 seeds & 7.1B & 168M & \LbEightKGpuh & 24 \\
\ourrow \method{} (ours) & 7.1B & 168M & 1,725 & 24 \\
\bottomrule
\end{tabular}}

}
\end{minipage}
\end{table*}

\subsection{Does it read the measurements?}
\label{sec:exp-signal}
\begin{figure*}[t]
\centering
\includegraphics[width=0.78\linewidth]{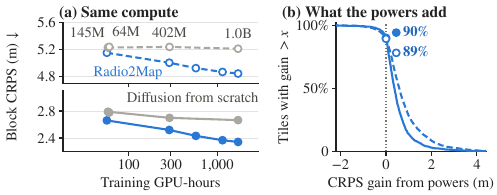}
\caption{\textbf{What helps reading.} (a) Block CRPS against training GPU-hours of \method{} (blue) and of diffusion from scratch (grey; rightmost: a \LbLadderParamsHuge{} U-Net at \LbLadderGpuhHuge\ GPU-hours); (b) share of tiles whose CRPS gain from the powers exceeds $x$. Solid: in distribution; dashed: held-out cities.}
\label{fig:findings}
\end{figure*}

\method{} uses power values, not only street locations.
With routes fixed, cross-tile powers raise CRPS from \LbSwapCrpsTest\ to \LbSwapCrpsSwap\,m (three-seed mean) on 1{,}000 held-out-city tiles; the within-tile transmitter control has little effect (\cref{tab:powers}a).
At the same 160k-update budget, adding powers to locations-only training improves CRPS by \LbPowGainCrpsId\,m in distribution and \LbPowGainCrpsOod\,m in held-out cities. Re-simulated power on unseen streets comes \LbPowGainFcId\ and \LbPowGainFcOod\,dB closer (\cref{tab:powers}b, \cref{fig:findings}b).
Paired seeds confirm that the values matter, not only where they were taken (80k updates, two paired seeds). With only an on/off flag at each measured pixel, a model reads cities 0.28\,m worse in held-out CRPS. Its cities re-simulate 3.0\,dB worse on unseen streets at the measured transmitter and 1.8\,dB worse at another.
In controlled edits, \method{} adds \CfrbRatio\ times as much height as ``Occupancy, then height'' where a building blocks the signal, and it reads \CfrHUpPct\% and \CfrHDnPct\% of a 3\,m raise or drop (appendix).

Voting the 16 samples into one city reduces FC to \LbVoteOursFcId, \LbVoteOursFcOod\ and \LbVoteOursFcNew\,dB (ID, held-out, new cities) with no transmitter needed, ahead of diffusion from scratch under the same vote (\cref{tab:powers}b).
At another transmitter in the tile, re-simulated power in held-out cities is \LbAtbPosGainC\,dB closer to the truth than for the locations-only model (\LbAtbPosGainOne\,dB at the same 160k budget).
Completers interpolate the measured powers into a power field rather than a city and also apply at the new transmitter. Over all held-out pixels the voted city is closer than a path-loss and a ridge completer (\LbXtxVoteAll\ against \LbXtxXTwoAll\ and \LbXtxRidgeAll\,dB). FC scores pixels with signal in either map; FC$_\text{all}$ adds the shadows that buildings cast (\cref{tab:powers}b, appendix). The appendix adds real drive tests.

\subsection{What does each part contribute, and at what cost?}
\label{sec:exp-ablation}
Fine-tuning and the measured powers are central (\cref{tab:ablation}a), and \method{} is already ahead early in training (\cref{fig:findings}a). Without fine-tuning, the editor reaches \LbNoFtCrpsOod\,m CRPS and without the powers \LbLocCrpsOod\,m. Replacing the reference path with a side encoder costs \LbAblSideDiffCrpsOod\,m and \LbAblSideDiffFcOod\,dB FC against an 80k read-only adapter.
\begin{figure}[t]
\centering
\includegraphics[width=0.76\linewidth]{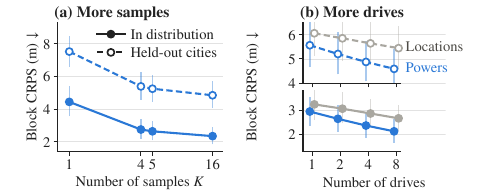}
\caption{\textbf{Samples and drives.} Block CRPS of \method{} (blue) against (a) the number of samples $K$ and (b) the number of given drives, where grey is the locations-only model. Filled: in distribution; open: held-out cities.}
\label{fig:density-k}
\end{figure}
After \LbEightKGpuh\ GPU-hours \method{} reaches \LbEightKOod\,m in held-out cities, below the \LbInvOodBest\,m of the strongest task-specific network after \LbComputeOccGpuH\ GPU-hours; \method{}'s FC is \LbEightKFcOod\ against \LbEightKRefFcOod\,dB (appendix). Diffusion from scratch reaches \LbLadderOodSmall\ and \LbLadderOodLarge\,m after \LbLadderGpuhSmall\ and \LbLadderGpuhLarge\ GPU-hours (\LbLadderParamsSmall M and \LbLadderParamsLarge M parameters, three seeds and one).
A \LbLadderParamsHuge{} U-Net trained for \LbLadderGpuhHuge\ GPU-hours, the compute of \method{}, reaches \LbLadderOodHuge\,m (one seed), 0.36\,m behind \method{} on the same scenes.
Training tunes \LbComputeOursTrained{} adapter parameters of the frozen \LbComputeOursBackbone{} editor, comparable to the \LbComputeOccTrained{} parameters of the strongest task-specific network. It takes \LbComputeOursGpuH\ GPU-hours, and reading a scene takes \LbComputeOursSScene\,s (\cref{tab:ablation}b).

Two models share the interface, data and number of updates: a read-only adapter on the frozen, pretrained \LbComputeOursBackbone{} editor and a \PtwoParams{} transformer of the same class trained from scratch. The second reaches \PtwoIdCrps\ and \PtwoOodCrps\,m in distribution and in held-out cities, against \InvBIdCrps\ and \InvBOodCrps\,m, and is \PtwoGapOod\,m behind in held-out cities (three seeds; appendix). Its held-out FC is \LbPtwoFcOod\ against \LbInvBFcOod\,dB (the adapter with one seed). All three gaps exclude zero at the 95\% level.
On synthetic tiles, \method{} leads diffusion trained from scratch by \JiaLeadC\,m with urban building layouts and by \JiaLeadN\,m with non-urban ones (two seeds; appendix).
With 1\% of the training tiles, \method{} reaches \LbFsRmOneOod\,m in held-out cities, against \LbFsDfOneOod\,m for diffusion trained from scratch on the same tiles (three seeds each). With 10\% it reaches \LbFsRmTenOod\,m, already below both from-scratch models with all tiles (\LbFsDfFullOod\,m, one seed).

\subsection{What do the samples show?}
\label{sec:exp-samples}
The uncertainty of \method{} lies away from the measured streets, and the model reads more accurately with more given drives.
For two held-out tiles, the appendix shows two of the 16 samples and their per-pixel standard deviation.
Over the held-out tiles, it is \LbStdNearOod\,m within 20\,m of a given drive and \LbStdFarOod\,m elsewhere.

With one to eight given drives, the CRPS gain from the powers grows with drive count (\cref{fig:density-k}b).
In held-out cities, one and eight drives yield a block CRPS of \LbFigSixOneDriveOod\ and \LbFigSixEightDriveOod\,m (\cref{fig:density-k}b), and with seed 42, $K=1$ and $K=16$ samples yield \LbFigSixOneKOod\ and \LbFigSixSixteenKOod\,m (\cref{fig:density-k}a).

\section{Conclusion and limitations}
\label{sec:conclusion}
\method{} adapts an image editor's prior on urban scenes via LoRA alone to read 3D cities from radio at the scale of 16\,m blocks.
Ray tracing confirms that the model reads the signal: re-simulated power is \LbPowGainFcId\,dB closer to truth on unseen streets than with locations alone at equal budget.
On the three test sets it closes \LbSkillOursId\%, \LbSkillOursOod\% and \LbSkillOursNew\% of the power gap between an empty tile and the true city, against \LbSkillBestId\%, \LbSkillBestOod\% and \LbSkillBestNew\% for the strongest task-specific network.
\bench{} ray-traces every city that a model reads, on one leaderboard for editors and task-specific networks.
An image editor's urban prior narrows down the city.

\paragraph{Limitations.}
FC assesses consistency within the benchmark simulator.
FC resolves heights building by building, not the shape of a single roof.
\method{} is trained on continuous simulated drives, and sparse real measurements such as LoRaWAN~\cite{aernouts2018sigfoxlora} lie outside this training regime.
\method{} reads blocks rather than single buildings.
Reading a scene takes \LbComputeOursSScene\,s for 16 samples on one GPU.
Heights come from sources of mixed quality, and drives are short where roads are sparsely mapped (Beijing, Shanghai).
Inferring geometry raises privacy concerns.

\section*{LLM Usage Statement}
We used LLM coding agents (Claude Code from Anthropic and OpenAI Codex) under the authors' direction for ideation, literature search, coding, running experiments, and drafting, translating and revising the paper; they wrote code and drafted text for author revision.
Claude, GPT and Gemini (Google) models also gave reviewer-style feedback and wording suggestions on our drafts.
The authors reviewed and verified the resulting content and take full responsibility for the final manuscript.
{
    \small
    \bibliographystyle{ieeenat_fullname}
    \bibliography{references}
}
\clearpage
\appendix
\raggedbottom
\setcounter{figure}{0}\setcounter{table}{0}
\renewcommand{\thefigure}{S\arabic{figure}}\renewcommand{\theHfigure}{S\arabic{figure}}
\renewcommand{\thetable}{S\arabic{table}}\renewcommand{\theHtable}{S\arabic{table}}
\section*{Appendix}

\begin{figure*}[t]
\centering
\includegraphics[width=\linewidth]{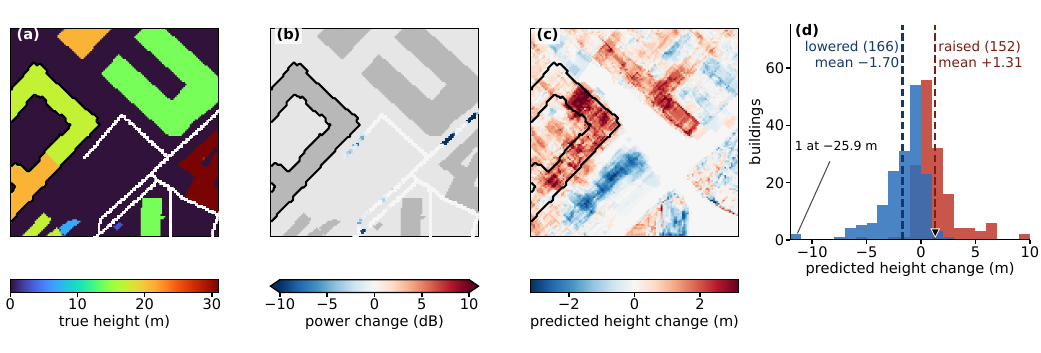}
\caption{\textbf{Raising or lowering one building by 3\,m.} (a)--(c) An example building (outlined), raised: true heights and given drives (white), change of the drive powers, and change of the height that \method{} reads. (d) Response of all \CfrHUpN\ raised and \CfrHDnN\ lowered buildings.}
\label{fig:cfr-example}
\end{figure*}

\paragraph{Guide.}
\Cref{tab:guide} maps each pointer of the main text to the place in this appendix that answers it.
\Cref{fig:cfr-example} shows a direct test of whether \method{} reads heights from the powers: when one building is raised or lowered by 3\,m, the height that \method{} reads on its footprint follows the edit (\cref{supp:cfr}).
\begin{table}[h]
\caption{\textbf{Where the main text's pointers lead.}}
\label{tab:guide}
\centering
\footnotesize
\setlength{\tabcolsep}{3pt}
\begin{tabular}{@{}l@{\hspace{4pt}}l@{\hspace{4pt}}l@{}}
\toprule
Main & Topic & Here \\
\midrule
Sec.~3.2 & Decoding error of the color interface & \cref{tab:adapter} \\
Sec.~4.1 & Height priors refit on training tiles & \cref{supp:bench} \\
Sec.~4.1 & Dropped and flagged drives & \cref{supp:routes} \\
Sec.~4.2 & Other block sizes, fair CRPS & \cref{fig:blockscale}, \cref{tab:rescore} \\
Sec.~4.3 & FC under edits of the true city & \cref{tab:ruler} \\
Sec.~5.1 & PMNet guidance, seeds and checkpoints & \cref{supp:impl} \\
Sec.~5.2 & Paired comparisons, strongest baseline & \cref{supp:pairs} \\
Sec.~5.3 & New cities by region, tile types & \cref{tab:lb-newcities}, \cref{tab:strata} \\
Sec.~5.4 & Swapped powers, 3\,m height edits & \cref{supp:swap}, \cref{supp:cfr} \\
Sec.~5.4 & FC on all held-out pixels & \cref{tab:fcall} \\
Sec.~5.4 & Real drive tests & \cref{supp:vienna} \\
Sec.~5.5 & FC against training compute & \cref{tab:fccompute} \\
Sec.~5.5 & Transformer from scratch, synthetic layouts & \cref{tab:p2m}, \cref{supp:layouts} \\
Sec.~5.6 & Samples of two held-out tiles, drive count & \cref{fig:qual-samples}, \cref{tab:density} \\
\bottomrule
\end{tabular}
\end{table}

\section{Benchmark and protocol details}
\label{supp:bench}
\paragraph{Tiles.}
Tiles are $256\times256$\,m at 1\,m per pixel in the local UTM zone.
We discard tiles with less than 5\% built area or more than 10\% water. We also discard tiles of Chicago, Philadelphia, San Francisco and Seattle whose OpenStreetMap buildings cover less than half of the GHSL built-up area~\cite{pesaresi2023ghsbuilts}. Last, we discard tiles whose mapped roads are too sparse to drive (394 tiles, 2.3\%, 339 of them in Beijing, Shanghai and Singapore).
Building footprints, roads and water come from one fixed OpenStreetMap extract per city (Geofabrik snapshots of 8 and 9 October 2026, listed per city in the release). In the tilings of the new cities and of four U.S. cities, sea water comes from the OpenStreetMap water polygons of 10 October 2026.
We tile the cores of New York (Manhattan), Toronto and Boston (with Cambridge) densely and keep them apart from the suburbs of the same cities.

\paragraph{Heights.}
Each building takes the first available of four sources: its OpenStreetMap height tag, its storey count times 3.5\,m, a measured height, or a learned prior.
Measured heights come from the airborne LiDAR of USGS 3DEP in the six U.S.\ cities, as the 90th-percentile height above the ground of the first returns inside the footprint. They also come from the official 3D city models of Tokyo (PLATEAU), Paris (BD TOPO) and central Toronto (3D Massing).
The prior is a gradient-boosted regressor of log height, trained on the labeled buildings of the same city. Its features are the footprint's area, compactness and number of vertices, the heights of labeled neighbors within 100 and 250\,m, and the local building density. In Beijing and Shanghai it also uses the height map CNBH-10m (10\,m resolution); in Chicago, Philadelphia, San Francisco and Seattle it also uses the GHSL built-up height. The suburbs of Toronto have few labels and use a prior trained on the other cities from shape and density alone. Each prior is fitted on all labeled buildings of its city in every split, test tiles included. It uses only footprints and public height tags, never radio maps, and it only fills the heights of unlabeled buildings. As a check, we refit the priors of the six cities where they supply the most pixels, using the labels of training tiles only. The refit changes the heights of their test tiles by a median of \PriorDhLo--\PriorDhHi\,m per building pixel. We also score the same predictions against the refit heights of these \RefitN\ test tiles. For every method scored on all of them, the block CRPS changes by \RefitChgLo--\RefitChgHi\,m. The order of the methods stays the same, and \method{} still leads the strongest task-specific network by \RefitLead\,m (\RefitOursB\ against \RefitOccB\,m). We also retrain the height model of ``Occupancy, then height'' on the refit heights and the same measurements, with one seed and 80{,}000 updates. Scored on the refit heights, it reaches a block CRPS of \RetrainIdNew\,m on the ID test set against \RetrainIdOld\,m for the model trained on the original heights. On the held-out cities, whose heights do not change, both reach \RetrainOod\,m. In Beijing and Shanghai, the prior supplies at least \PriorFracBjSh\% of the test tiles' building pixels from fewer than 500 labeled buildings each. There, the change (\PriorBjShDhLo--\PriorBjShDhHi\,m) matches that of removing as many randomly chosen non-test labels (\PriorCtrlDhLo--\PriorCtrlDhHi\,m), and \cref{supp:pairs} also reports the ID results without these two cities. For the Toronto suburbs (129 tiles), the prior supplies 96.4\% of the building pixels and is trained on 83{,}292 buildings of nine other cities, 38.7\% of them in the held-out Paris and Tokyo. It uses their footprint shapes and OpenStreetMap height tags or storey counts, never their measured heights or radio maps. Without these two cities its heights change by a median of 0.59\,m per building pixel, and 22.9\% of the pixels move by one 3.5\,m step (0.67\% by two or more).
Mapped building parts override their outline, a pixel takes the height of its tallest building, and heights are rounded to multiples of 3.5\,m between 3.5 and 252\,m and stored in whole meters, rounded down.
\Cref{tab:data} gives the share of building pixels per source; we flag the \DCPriorTiles{} tiles (\DCPriorPct\%) where the prior supplies more than 60\% of the building pixels and report them separately.

\paragraph{Radio maps.}
Radio maps are simulated with Sionna RT 1.2.1 with up to five specular reflections and no diffraction, diffuse scattering or transmission. We trace $5\times10^7$ rays per transmitter at 2.4\,GHz with an EIRP of 0\,dBm. Buildings are extruded from the height map with 0.3\,m concrete walls over medium-dry ground (fixed ITU materials).
Receivers lie 1.5\,m above the ground on the 1\,m grid, and powers are clipped to $[-120,-70]$\,dBm and stored in steps of 1\,dB, with $-120$\,dBm marking the receiver floor.
Transmitters and receivers use one isotropic antenna (0\,dBi) with vertical polarization; the ground is a flat plane without terrain, and nothing outside the tile is modeled.
Receivers inside buildings receive no path, and their power is at the floor. The held-out streets and the outdoor pixels are defined on the true heights, so a pixel where a sample places a building is still scored.
In free space at 2.4\,GHz the loss reaches 70\,dB at 31\,m, so powers saturate within about 30\,m of a transmitter in line of sight. The loss reaches 120\,dB only at 9.9\,km, so inside a tile the floor marks blocked paths, not distance.
Every tile has 100 transmitters, each a macro cell at 25\,m or a micro cell at 10\,m with equal probability.
Of these, 4.5\% stand on building pixels (rooftops), at the larger of the cell height and 3\,m above the roof; the others stand on building-free pixels.
Training scenes use transmitters 1--20 of each tile.
A validation scene uses transmitter 1, and a test scene one transmitter drawn once with a fixed seed and published with the test manifest; both give drives 0--3, one scene per tile.
For the physics shift, the test tiles and the held-out cities are simulated a second time with at most four interactions (specular reflections or transmissions through walls) and first-order wedge diffraction. The rerun uses the same transmitters, antennas, rays and seed. The new cities (\cref{supp:newcities}) have no physics-shift maps.

\paragraph{Splits.}
The tiles of a training city are split into training, validation and test tiles by squares of 2\,km (spatial blocking~\cite{roberts2017crossvalidation}). The squares are shuffled with a fixed seed, and each goes to the split furthest below its share of 80/10/10. Cores and suburbs are split separately, and training tiles that overlap a tile of another split are removed. This removal works within a city key, so 10 suburban training tiles of Boston overlap 10 validation tiles of its core (by at most 25.6\% of a tile). It also does not separate validation from test: 43 test tiles overlap 42 validation tiles in 99 pairs (by at most 39.5\%). Without these 43 tiles, we repeat the paired comparisons (\cref{supp:pairs}) and the test of \cref{tab:p2m}.
Tiles of one split overlap one another as well, and validation and test tiles can overlap at square borders (99 pairs), while no test tile overlaps a training tile. For confidence intervals, we therefore resample squares of 2\,km and cities rather than single scenes.
No model is trained, tuned or selected on a tile of the held-out cities or of the new cities of \cref{supp:newcities}. These cities enter only the test sets and the construction of ground truth (the height priors above use their labeled buildings, test tiles included).
Validation tiles serve model selection, and every transmitter and route of a tile belongs to the tile's split; \cref{tab:data} gives the counts.

\paragraph{Licenses.}
Footprints, roads, tags and water polygons \copyright{} OpenStreetMap contributors, available under the ODbL~1.0.
USGS 3DEP is in the public domain.
IGN BD TOPO (edition of 15 September 2026) is published under the Licence Ouverte~2.0.
MLIT publishes the PLATEAU 3D city models under the Public Data License~1.0\footnote{\url{https://www.digital.go.jp/resources/open_data/public_data_license_v1.0}}, and the local governments hold their copyright.
We processed both sources (rasterized onto OpenStreetMap footprints and rounded to 3.5\,m).
We use CNBH-10m~\cite{wu2023cnbh}, the GHSL building height~\cite{pesaresi2023ghsbuilth,pesaresi2024ghsl} and the Open Buildings 2.5D heights of Google~\cite{sirko2023sentinel} only as features of the prior; they are under CC~BY~4.0.
We do not release their values. We read them at each building and use them only as features to predict missing heights.
Open Buildings 2.5D carries Google's notice: ``We have leveraged Copernicus Sentinel data (2016--2023) processed by the European Space Agency.''
To check tiles, we use the GHSL built-up surface~\cite{pesaresi2023ghsbuilts} and Google Open Buildings v3~\cite{sirko2021continental}, both under CC~BY~4.0, and Microsoft's Global ML Building Footprints~\cite{msglobalml}, under the CDLA Permissive~2.0. We do not redistribute any of them.
The Toronto heights contain information licensed under the Open Government Licence -- Toronto.
The reference heights of Vienna come from the Baukörpermodell (LOD1.4) of Stadtvermessung Wien (Open Government Data Wien), available under CC~BY~4.0.
In the video, we draw the world maps from Natural Earth, which is in the public domain.
We do not redistribute Sionna RT~\cite{hoydis2023sionna} (Apache~2.0), Mitsuba~3 or Dr.Jit (both BSD).
The bottom row of \cref{fig:qual-samples} shows outputs of GPT Image 2 (model \texttt{gpt-image-2}) and of Qwen-Image-2.1 without fine-tuning (revision d26bb61); we decoded both to heights. OpenAI's terms assign the outputs of GPT Image 2 to the user, and Qwen-Image-2.1 is under the Qwen research license.
We will release the evaluation code under Apache~2.0 and the model weights (the low-rank adapters) under the Qwen research license of their base model. The ODbL~1.0 covers the data that we derive from OpenStreetMap (height maps, radio maps, drives, transmitter positions and the tile index), and CC~BY~4.0 covers the rest of the data that we generate. We credit every source in the release, and the terms of each source apply to its contribution.

\begin{table*}[t]
\caption{\textbf{Cities and splits.} Tiles per split, the share of built pixels, and the share of building pixels by height source. Each tile has 100 ray-traced transmitters and 16 drives; held-out cities are used only for testing.}
\label{tab:data}
\centering
\small
\setlength{\tabcolsep}{5pt}
\resizebox{\linewidth}{!}{%
\resizebox{\linewidth}{!}{\begin{tabular}{@{}l rrrr r rrrr@{}}
\toprule
 & \multicolumn{4}{c}{Tiles} & & \multicolumn{4}{c}{Building pixels by height source (\%)} \\
\cmidrule(lr){2-5}\cmidrule(l){7-10}
City & Train & Val. & Test & Held out & Built (\%) & Height tag & Storeys & Measured & Prior \\
\midrule
Beijing & 613 & 65 & 87 &  & 20 & 0 & 6 & 0 & 94 \\
Berlin & 2{,}122 & 294 & 241 &  & 28 & 6 & 78 & 0 & 16 \\
Boston & 840 & 114 & 124 &  & 28 & 8 & 30 & 61 & 0 \\
Boston suburbs & 1{,}213 & 182 & 181 &  & 19 & 0 & 12 & 87 & 0 \\
Chicago & 708 & 133 & 79 &  & 31 & 8 & 57 & 35 & 1 \\
London & 1{,}037 & 150 & 195 &  & 35 & 3 & 55 & 0 & 42 \\
Manhattan & 711 & 73 & 59 &  & 41 & 96 & 1 & 2 & 0 \\
New Jersey suburbs & 347 & 31 & 40 &  & 16 & 0 & 2 & 42 & 55 \\
San Francisco & 702 & 92 & 120 &  & 38 & 77 & 5 & 18 & 0 \\
Seattle & 705 & 106 & 108 &  & 27 & 7 & 28 & 65 & 0 \\
Shanghai & 165 & 21 & 11 &  & 21 & 0 & 5 & 0 & 95 \\
Singapore & 957 & 113 & 127 &  & 26 & 4 & 40 & 0 & 56 \\
Toronto & 910 & 79 & 134 &  & 29 & 8 & 39 & 52 & 2 \\
Toronto suburbs & 107 & 8 & 14 &  & 14 & 0 & 4 & 0 & 96 \\
\midrule
Paris &  &  &  & 567 & 39 & 2 & 52 & 44 & 2 \\
Philadelphia &  &  &  & 298 & 36 & 67 & 14 & 16 & 2 \\
Tokyo &  &  &  & 1{,}741 & 36 & 11 & 11 & 74 & 4 \\
\midrule
All (14 cities) & 11{,}137 & 1{,}461 & 1{,}520 & 2{,}606 & 29 & 19 & 34 & 32 & 16 \\
\bottomrule
\end{tabular}}
}
\end{table*}

\paragraph{Interfaces and entries.}
The standard interface is raw arrays, submitted as one file per test set and scored by the released evaluation code.
Any image encoding is allowed as long as the submission is in arrays, and each image-native entry reports its encoding and the round-trip error of the encoding alone.
Entries are grouped as in the leaderboards of the main text: image models without fine-tuning, task-specific models, diffusion models trained from scratch, fine-tuned image models, and entries given the transmitter's position. The last group is listed separately and not ranked.
To measure data efficiency, we train on nested subsets of 1\% and 10\% of the tiles, drawn with a fixed seed (1\% $\subset$ 10\%). On these tiles we also train the diffusion and rectified-flow models from scratch, so that every comparison is at matched data (\cref{tab:fewshot}). \method{} reaches \LbFsRmTenOod\,m and \LbFsRmOneOod\,m block CRPS on held-out cities with 10\% and 1\%, and the diffusion model trained from scratch reaches \LbFsDfTenOod\,m and \LbFsDfOneOod\,m (\LbFsDfFullOod\,m on all tiles).
\begin{table}[t]
\caption{\textbf{Few-shot track.} Block CRPS (m) on held-out cities when training on a share of the training tiles; one seed per cell, three for \method{} and diffusion from scratch at 1\% and 10\%.}
\label{tab:fewshot}
\centering
\footnotesize
\setlength{\tabcolsep}{3pt}
\begin{tabular}{@{}l ccc@{}}
\toprule
Training tiles & 1\% & 10\% & 100\% \\
\midrule
Rectified flow from scratch & \LbFsRfOneOod & \LbFsRfTenOod & \LbFsRfFullOod \\
Diffusion from scratch & \second{\LbFsDfOneOod} & \second{\LbFsDfTenOod} & \second{\LbFsDfFullOod} \\
\ourrow \method{} (ours) & \best{\LbFsRmOneOod} & \best{\LbFsRmTenOod} & \best{\LbFsRmFullOod} \\
\bottomrule
\end{tabular}
\end{table}

\paragraph{Scores.}
Blocks form a fixed $16\times16$-pixel grid; block CRPS is averaged over blocks and then over tiles with equal weight.
The energy score applies the same construction to the vector of all block means and therefore also rewards spatial coherence, though its sensitivity to wrongly specified correlations between blocks is limited~\cite{scheuerer2015variogram}.
The interval column is the share of blocks with buildings whose true mean lies in the 5--95\% range of the $K$ sampled block means (linear interpolation).
Because these blocks are selected by their true value, the column describes coverage on built blocks and is not compared with a calibration reference or ranked.
Further columns are the pixel MAE of the per-pixel sample median and the building IoU.
The median is the $L_1$-optimal point estimate, and 64--73\% of the test pixels are ground. A pixel is occupied if it is more than 0.5\,m high. The IoU is computed between the occupied pixels of each sample and of the truth (1 when both are empty) and averaged over the $K$ samples and then over test items. Its interval comes from the same bootstrap over test scenes as the other columns.
\begin{table*}[t]
\caption{\textbf{Inverse scores beyond Tab.~2.} Lower is better except AUC; the best value is bold and the second is underlined, and the two reference rows are not ranked; n/a: not applicable.}
\label{tab:rescore}
\centering
\footnotesize
\setlength{\tabcolsep}{3pt}
\begin{tabular}{@{}l cccc c c cc ccc@{}}
\toprule
 & \multicolumn{4}{c}{CRPS by block size (m)} & Fair & MAE (m) & \multicolumn{2}{c}{Occupancy} & \multicolumn{3}{c}{Pixel CRPS (m)} \\
\cmidrule(lr){2-5}\cmidrule(lr){7-7}\cmidrule(lr){8-9}\cmidrule(l){10-12}
Method & 4 & 8 & 16 & 32 & CRPS & median & Brier & AUC$\uparrow$ & near & LoS & rest \\
\midrule
\multicolumn{12}{@{}l}{\textit{In-distribution test}} \\
\ourrow \method{} (ours) & \best{2.71} & \best{2.58} & \best{2.34} & \best{2.01} & \best{2.20} & \best{3.74} & \best{0.13} & \best{0.85} & \best{1.93} & \best{3.53} & \best{3.96} \\
\midrule
Occupancy, then height & \second{3.13} & \second{3.00} & \second{2.77} & \second{2.43} & \second{2.63} & \second{4.20} & \second{0.16} & \second{0.78} & \second{2.36} & \second{3.99} & \second{4.23} \\
Rectified flow & 3.29 & 3.15 & 2.89 & 2.53 & 2.72 & 4.40 & 0.21 & 0.73 & 2.52 & 4.17 & 4.31 \\
Diffusion from scratch & 3.33 & 3.20 & 2.95 & 2.58 & 2.77 & 4.45 & 0.19 & 0.72 & 2.58 & 4.21 & 4.35 \\
Correlated residual & 4.14 & 3.97 & 3.66 & 3.22 & 3.54 & 5.99 & 0.41 & 0.66 & 3.25 & 4.79 & 5.56 \\
Heteroscedastic regression & 5.84 & 5.95 & 5.63 & 5.04 & 5.61 & 6.21 & 0.33 & 0.62 & 3.34 & 4.82 & 5.53 \\
Deep ensemble & 5.66 & 5.66 & 5.26 & 4.62 & 5.22 & 6.10 & 0.33 & 0.62 & 3.29 & 4.74 & 5.45 \\
\midrule
Empty tile & 4.30 & 4.30 & 4.30 & 4.30 & n/a & 4.30 & 0.27 & 0.50 & 3.38 & 6.06 & 4.57 \\
Another tile & 6.97 & 6.76 & 6.32 & 5.52 & n/a & 7.14 & 0.39 & 0.49 & 6.54 & 8.02 & 7.51 \\
\midrule
\multicolumn{12}{@{}l}{\textit{Held-out cities}} \\
\ourrow \method{} (ours) & \best{5.65} & \best{5.34} & \best{4.86} & \best{4.30} & \best{4.68} & \best{7.76} & \best{0.19} & \best{0.77} & \best{4.32} & \best{6.36} & \best{8.28} \\
\midrule
Occupancy, then height & \second{6.06} & \second{5.75} & \second{5.27} & \second{4.72} & \second{5.12} & \second{8.07} & \second{0.21} & \second{0.71} & \second{4.74} & 6.96 & \second{8.58} \\
Rectified flow & 6.16 & 5.84 & 5.35 & 4.76 & 5.16 & 8.21 & 0.24 & 0.68 & 4.87 & 7.03 & 8.61 \\
Diffusion from scratch & 6.18 & 5.87 & 5.38 & 4.77 & 5.19 & 8.25 & 0.22 & 0.67 & 4.92 & 7.05 & 8.60 \\
Correlated residual & 6.65 & 6.23 & 5.60 & 4.88 & 5.47 & 9.15 & 0.38 & 0.63 & 5.43 & 7.28 & 9.45 \\
Heteroscedastic regression & 8.03 & 7.83 & 7.12 & 6.15 & 7.10 & 9.34 & 0.31 & 0.59 & 5.26 & 6.94 & 9.07 \\
Deep ensemble & 7.87 & 7.57 & 6.78 & 5.76 & 6.74 & 9.27 & 0.31 & 0.60 & 5.20 & \second{6.88} & 9.01 \\
\midrule
Empty tile & 8.28 & 8.28 & 8.28 & 8.28 & n/a & 8.28 & 0.36 & 0.50 & 6.51 & 10.07 & 10.25 \\
Another tile & 12.81 & 12.26 & 11.29 & 9.95 & n/a & 13.32 & 0.46 & 0.50 & 12.09 & 13.48 & 15.09 \\
\bottomrule
\end{tabular}
\end{table*}
\begin{table*}[tb]
\caption{\textbf{FC on all held-out pixels.} FC over all held-out pixels and the FC skill on the same pixels, for the ranked methods of Tab.~2.}
\label{tab:fcall}
\centering
\footnotesize
\setlength{\tabcolsep}{3pt}
\begin{tabular}{@{}l cc cc cc@{}}
\toprule
 & \multicolumn{2}{c}{ID test} & \multicolumn{2}{c}{Held-out cities} & \multicolumn{2}{c}{New cities} \\
\cmidrule(lr){2-3}\cmidrule(lr){4-5}\cmidrule(l){6-7}
 & FC all (dB)$\downarrow$ & Skill (\%)$\uparrow$ & FC all (dB)$\downarrow$ & Skill (\%)$\uparrow$ & FC all (dB)$\downarrow$ & Skill (\%)$\uparrow$ \\
\midrule
Heteroscedastic regression & 18.22 & 3 & 9.70 & 64 & 16.69 & 18 \\
Deep ensemble & 18.21 & 3 & 9.70 & 64 & 16.68 & 18 \\
Correlated residual & 15.66 & 16 & 8.31 & 69 & 14.50 & 29 \\
Rectified flow & 8.36 & 56 & 6.36 & 76 & 8.63 & 58 \\
Occupancy, then height & 7.20 & 62 & 5.29 & 80 & 7.52 & 63 \\
Diffusion from scratch & 8.82 & 53 & 6.58 & 76 & 8.84 & 57 \\
Diffusion + PMNet guidance & 7.97 & 58 & 5.90 & 78 & 8.09 & 60 \\
RadioDiff-Inverse sampler~\cite{wang2025radiodiffinverse} & 7.47 & 60 & 5.50 & 80 & 7.79 & 62 \\
\midrule
\ourrow \method{} (ours) & 3.79 & 80 & 3.27 & 88 & 4.79 & 77 \\
\midrule
True city & 0.09 & 100 & 0.04 & 100 & 0.08 & 100 \\
Empty tile & 18.69 & 0 & 26.87 & 0 & 20.26 & 0 \\
Another tile & 14.13 & 25 & 9.16 & 66 & 13.75 & 32 \\
\bottomrule
\end{tabular}

\end{table*}

\paragraph{Forward consistency.}
The held-out streets of a scene are the road surface of the street segments that none of its four given drives touches, without building pixels and pixels within 10\,m of a given point.
FC excludes pixels where both the true and the simulated power are at the receiver floor.
It is averaged over the $K$ samples of a scene and then over scenes; FC is thus a posterior predictive check~\cite{gelman1996posterior}, a realized discrepancy between each posterior sample and data that it was not conditioned on.
A scene enters the held-out column if its held-out streets cover at least 328 pixels and at least 50 of them lie above the floor in the true radio map. The list of these scenes is fixed by the ground truth and is the same for every method (91.8\% of the ID test scenes and 90.9\% of those from held-out cities). The full-map column uses all scenes.
A sample is rounded to whole meters, extruded exactly like the data and traced with the settings of the radio maps, with ray seed 7 instead of 42; these settings give the same map for every seed.
Each submitted sample is traced once, and one trace serves every FC column. An entry with $K=16$ needs 107{,}488 traces over the three test sets (24{,}320 ID, 41{,}696 held-out cities, 41{,}472 new cities). At 1.7--2.1\,s per trace on 8 CPU threads, this takes about 410--500 core-hours.
The true city is traced the same way, so its FC, about 0.2\,dB, is the rounding of the stored radio maps to whole dB.
The transmitter keeps its true position and antenna height, even where the sample puts a building, and simulated powers are clipped but not rounded.
Empty and other-tile cities provide reference values for FC.
FC scores a re-simulated city; a constant power field is not a city.
Such a field keeps every pixel whose true power is at the floor, each off by a fixed offset, so it and a city are scored on different pixels.
\Cref{tab:fcall} gives FC over all held-out pixels, where every method is scored on the same pixels. The methods rank in the same order as in Tab.~2 on all three test sets. \method{} closes 80\%, 88\% and 77\% of the gap between an empty tile and the true city (ID, held-out, new cities), against 62\%, 80\% and 63\% for ``Occupancy, then height''.
Cross-transmitter FC traces each sample at other transmitters of the same tile, whose drives and held-out streets are the same, and scores it against their true powers.
The locations-only model keeps the mask $M$, the architecture, the data and the budget of the full model.

\paragraph{Test protocol.}
Every stochastic entry draws $K=16$ samples per test scene ($K=8$ for the models without fine-tuning, on the light subset) and submits all of them in sampling order, without sorting or selecting samples.
A stochastic sampler seeds sample $k$ of a scene from the CRC32 of the scene key and $k$ alone, so the samples do not depend on the order, sharding or batching of the test set. Model selection uses a disjoint range of seeds.
Checkpoints are selected on the validation split with its given drives 0--3: inverse models by block CRPS with $K=16$ on a fixed subset of 637 validation tiles (the selection subset).
Heights are clipped to $[0,255]$\,m before they are written.
Training, checkpoint, sampling and averaging choices are made on validation tiles, and each test readout follows rules fixed before it is read.

\subsection{New-city test set}
\label{supp:newcities}
The new cities check whether what a model learns in the \DCCities{} cities above carries over to other continents.
They are \DCNewCities{} further cities in \DCNewRegions{} regions on \DCNewContinents{} continents (\cref{tab:newcities}), never used for training, validation or model selection. Every trained entry is scored on them with the checkpoints and settings of its other test sets; rows of the light subset use 200 of their scenes (\cref{supp:impl}).
\begin{table*}[t]
\caption{\textbf{New-city test set by region} (test only; \DCNewPerCity{} tiles per city). Columns as in \cref{tab:data,tab:route-stats}; Est.\ is the share of tiles with mostly estimated heights.}
\label{tab:newcities}
\centering
\footnotesize
\setlength{\tabcolsep}{3.5pt}
\resizebox{\linewidth}{!}{%
\resizebox{\linewidth}{!}{\begin{tabular}{@{}l>{\raggedright\arraybackslash}p{0.38\linewidth} r r rrr r rr rr@{}}
\toprule
 & & & & \multicolumn{3}{c}{Height source (\%)} & & \multicolumn{2}{c}{Drives 0--3} & \multicolumn{2}{c}{Flags (\%)} \\
\cmidrule(lr){5-7}\cmidrule(lr){9-10}\cmidrule(l){11-12}
Region & Cities & Tiles & Built (\%) & Tag & Storeys & Prior & Est.\ (\%) & Len. & Cov. & S & F \\
\midrule
Europe & Amsterdam, Barcelona, Copenhagen, Hamburg, Madrid, Milan, Munich, Prague, Stockholm, Vienna, Warsaw, Zurich & 864 & 32 & 13 & 52 & 35 & 27 & 1.5 & 2.0 & 14 & 1 \\
Latin America & Bogot\'a, Buenos Aires, Mexico City, Santiago, S\~ao Paulo & 360 & 38 & 26 & 8 & 66 & 65 & 1.4 & 1.8 & 56 & 20 \\
Africa & Cairo, Johannesburg, Lagos, Nairobi & 288 & 30 & 6 & 3 & 91 & 93 & 1.4 & 1.8 & 58 & 26 \\
Southeast Asia & Bangkok, Jakarta, Kuala Lumpur, Manila & 288 & 39 & 2 & 13 & 85 & 86 & 1.5 & 1.9 & 28 & 5 \\
Middle East & Dubai, Istanbul, Tel Aviv & 216 & 30 & 6 & 11 & 83 & 86 & 1.4 & 1.9 & 46 & 8 \\
South Asia & Delhi, Dhaka, Mumbai & 216 & 30 & 1 & 8 & 91 & 90 & 1.5 & 1.9 & 38 & 25 \\
East Asia & Hong Kong, Seoul, Taipei & 216 & 28 & 13 & 39 & 48 & 41 & 1.5 & 2.0 & 23 & 4 \\
North America & Montreal, Vancouver & 144 & 29 & 6 & 28 & 66 & 63 & 1.6 & 2.2 & 4 & 1 \\
\midrule
All & 36 cities & 2{,}592 & 33 & 11 & 26 & 63 & 60 & 1.5 & 1.9 & 31 & 10 \\
\bottomrule
\end{tabular}}
}
\end{table*}

\paragraph{Tiles.}
Each city is tiled within at most 10\,km of its center with the rules above (at least 5\% built area, at most 10\% water, enough mapped roads for drives).
OpenStreetMap misses many buildings in some of these cities. In the \DCNewGHSLGateCities{} cities of Europe, North America and East Asia, a tile is therefore also discarded if its mapped buildings cover less than half of the GHSL built-up area~\cite{pesaresi2023ghsbuilts}. In the other cities, a tile is discarded if its mapped buildings cover less than 80\% of the building area of reference footprints, after aligning the two within $\pm5$\,m. These references are Google Open Buildings v3, and Microsoft's building footprints in the Middle East; they serve only this check and are not released.
The check keeps the better-mapped districts of a city.
Of the \DCNewCandidates{} tiles kept, \DCNewPerCity{} per city are drawn without replacement with seed \DCNewSeed{} from the tiles sorted by identifier, \DCNewTiles{} in all.

\paragraph{Heights, radio maps and drives.}
No measured source covers these cities, so a building takes its height tag or storey count, or a height from the prior of the same city. Here the prior also takes the GHSL built-up height as a feature. In the \DCNewOBCities{} cities of Latin America, Africa, South Asia and Southeast Asia, it also takes the 2023 Google Open Buildings 2.5D height map~\cite{sirko2023sentinel} as a feature.
The prior supplies \DCNewPriorPct\% of the building pixels, and \DCNewEstTiles{} tiles (\DCNewEstPct\%) are mostly estimated, which means that the prior supplies more than 60\% of their building pixels.
\Cref{tab:lb-newcities} reports block CRPS with $K=16$ samples on these tiles (Est.), on the other tiles (Mapped) and on all tiles, and FC on the held-out streets.
We generate transmitters, radio maps, the test transmitter of each tile and its 16 drives as for the other cities, and a test scene gives drives 0--3.
Flagged tiles are kept: \DCNewShortPct\% have a given drive shorter than 300\,m and \DCNewFewPct\% have held-out streets of fewer than 328 pixels, against \RSShortPct\% and \RSFewPct\% in the \DCCities{} cities. The held-out FC column uses the rule of the other test sets.

\section{Measurement drives}
\label{supp:routes}
\begin{figure*}[t]
\centering
\includegraphics[width=\linewidth]{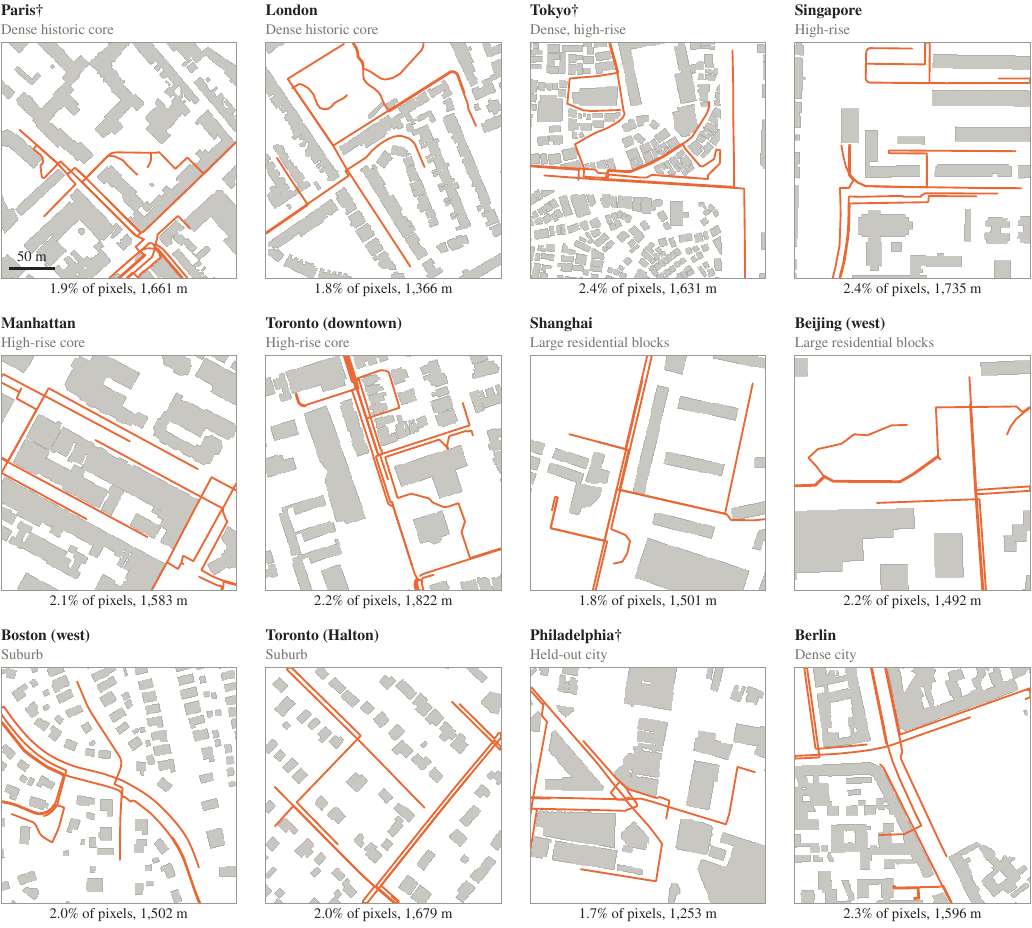}
\caption{\textbf{Measurement drives across cities.} The four given drives (orange) over building footprints (grey) in twelve tiles from eleven cities ($^\dagger$held-out city). Each tile is $256\times256$\,m with north up; below each tile, the fraction of pixels the drives visit and their total length.}
\label{fig:routes-gallery}
\end{figure*}

\begin{figure*}[t]
\centering
\includegraphics[width=\linewidth]{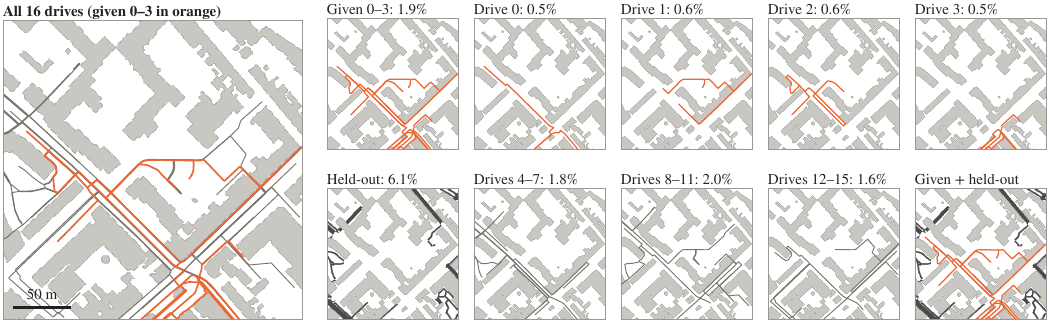}
\caption{\textbf{The 16 drives of one tile} (Paris). Drives 0--3 (orange) are given at test time; training scenes draw one to eight of all 16. The held-out streets of drives 0--3 are dark grey.}
\label{fig:routes-sets}
\end{figure*}

\begin{figure*}[t]
\centering
\includegraphics[width=\linewidth]{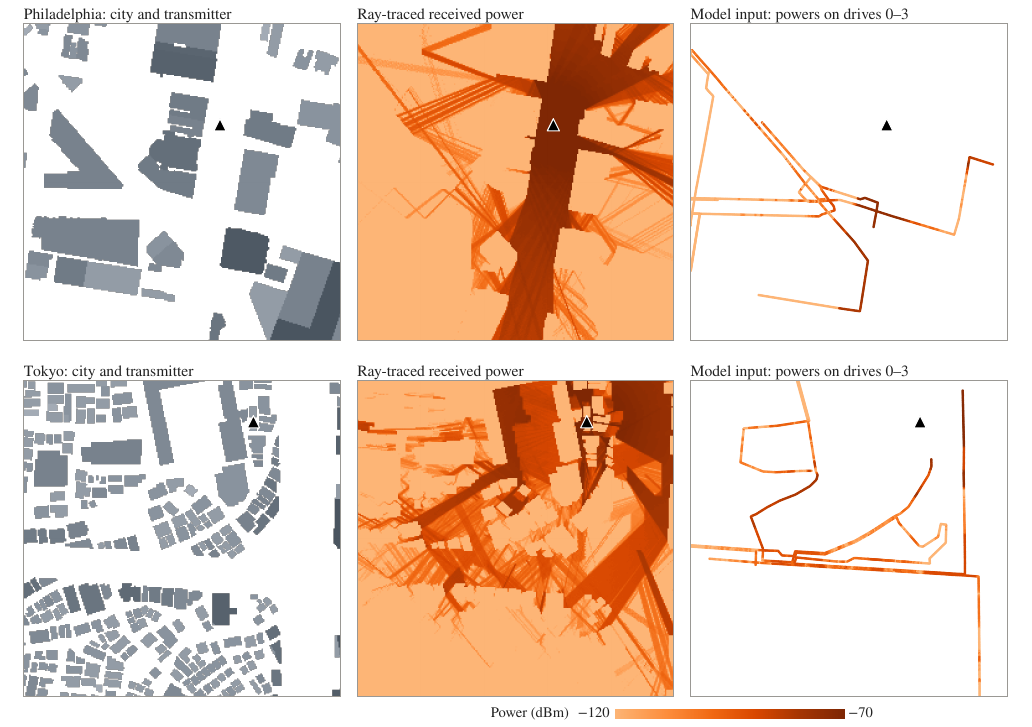}
\caption{\textbf{What the model receives.} For two held-out-city tiles (Philadelphia, Tokyo): building heights and the transmitter (left), the ray-traced received power of that transmitter (middle), and the powers recorded on the four given drives, which together with their mask form the inverse input (right; darker is stronger, clipped to $[-120,-70]$\,dBm). The transmitter is marked for the reader only; it is not part of the standard inverse input.}
\label{fig:routes-signal}
\end{figure*}

Drives follow the OpenStreetMap road graph of each tile (main text, Sec.~4.1).
A drive starts on a random street segment, preferring segments that the tile's earlier drives have not used. At each junction it makes a random choice that favors going straight; it takes minor roads less often and segments already driven by the tile's other drives much less often.
It reverses only where it cannot continue (a dead end, the tile boundary or no permitted turn), at most three times. It drives again over at most 30\% of its length, and its target length is drawn uniformly from 300--500\,m.
A drive ends early when it would need a fourth reversal or more repeated driving. It is redrawn up to 15 times until it reaches 300\,m, and otherwise the longest attempt is kept.
It keeps a lateral offset from the center line of the road, within the road width, respects one-way streets and is sampled every meter.
The first two drives of a tile share at most 15\% of their length where the roads allow, and otherwise as little as possible.
Points that fall on a mapped building footprint are kept and recorded at the receiver floor, so a missing reading and a blocked one stay distinct.
Every tile has 16 drives, generated with a seed per tile and shared by all its transmitters; drives 0--3 are the given drives of validation and test scenes.
\Cref{fig:routes-gallery} shows the given drives in twelve tiles from eleven cities, \cref{fig:routes-sets} the 16 drives of one tile, and \cref{fig:routes-signal} what an inverse model actually receives.
The road network of a tile sets how much of it four drives visit. Dense street grids such as Tokyo or Chicago leave held-out streets in almost every tile. In Beijing and Shanghai, where few small roads are mapped, the drives are shorter and many tiles keep few held-out streets.

\paragraph{Flags.}
Flagged tiles are kept.
A tile is flagged if one of its given drives is shorter than 300\,m (\RSShortPct\% of the tiles) or if their held-out streets cover fewer than 328 pixels, 0.5\% of the tile (\RSFewPct\%).
Tiles of the second kind never enter the held-out FC column (Sec.~\ref{supp:bench}); every tile has CRPS and full-map FC scores.
\Cref{tab:route-stats} lists the drives per city, with the percentages of flagged tiles of the first kind (S) and of the second kind (F); flagged tiles are kept, and \cref{tab:newcities} summarizes the new cities per region.

\paragraph{Measurement density.}
The density study gives one, two, four or eight of the 16 drives of each test scene (drives 0, 0--1, 0--3 and 0--7). For up to four drives, FC uses the held-out streets of drives 0--3, so the scored pixels are the same. FC is not reported for eight drives, because drives 4--7 cross some of these streets (\cref{tab:density}).
The table scores \method{} on the full test sets, with FC both on these held-out streets and on the full map.
Its power gain is the CRPS of the locations-only model minus that of the full model.
In held-out cities, one and eight drives yield \LbFigSixOneDriveOod\ and \LbFigSixEightDriveOod\,m (Fig.~7b), and $K=1$ and $K=16$ samples \LbFigSixOneKOod\ and \LbFigSixSixteenKOod\,m (Fig.~7a).
With more given drives \method{} reads more accurately, and its lead over the locations-only model grows (Fig.~7b, \cref{tab:density}).

\paragraph{Coverage strata.}
How much a model observes depends on the coverage of the given drives, so results are also reported in three strata of it (\cref{tab:cov-strata}): low (below \RSCovLo\% of the tile), middle, and high (at least \RSCovHi\%).
The boundaries are the 1/3 and 2/3 quantiles of the coverage of drives 0--3 over the training tiles, rounded to 0.01 percentage points and fixed when the release is frozen. The strata therefore hold \RSCovLoShare\%, \RSCovMidShare\% and \RSCovHiShare\% of the training tiles.

\begin{table*}[t]
\caption{\textbf{Measurement drives per city.} Tiles, and medians over tiles of the total length of the four given drives in km (Len.), the percentage of pixels they visit (Cov.) and the held-out street area in percent of the tile (Held). S and F are the percentages of flagged tiles (\cref{supp:routes}), and Paris, Philadelphia and Tokyo are held out.}
\label{tab:route-stats}
\centering
\footnotesize
\setlength{\tabcolsep}{2.1pt}
\resizebox{\linewidth}{!}{\begin{tabular}{@{}lrrrrrr@{\hspace{6pt}}lrrrrrr@{\hspace{6pt}}lrrrrrr@{}}
\toprule
City & Tiles & Len. & Cov. & Held & S & F & City & Tiles & Len. & Cov. & Held & S & F & City & Tiles & Len. & Cov. & Held & S & F \\
\midrule
Paris & 567 & 1.5 & 2.0 & 7.8 & 10 & 0 & Boston suburbs & 1,576 & 1.5 & 2.1 & 4.4 & 13 & 5 & Seattle & 919 & 1.6 & 2.2 & 8.4 & 5 & 0 \\
Philadelphia & 298 & 1.5 & 2.0 & 6.5 & 27 & 1 & Chicago & 920 & 1.6 & 2.2 & 10.1 & 5 & 0 & Shanghai & 197 & 1.3 & 1.7 & 0.2 & 72 & 55 \\
Tokyo & 1,741 & 1.5 & 2.1 & 6.4 & 12 & 1 & London & 1,382 & 1.5 & 2.0 & 6.6 & 13 & 1 & Singapore & 1,197 & 1.4 & 1.9 & 4.7 & 41 & 9 \\
Beijing & 765 & 1.3 & 1.8 & 0.3 & 69 & 53 & Manhattan & 843 & 1.5 & 2.0 & 7.2 & 12 & 0 & Toronto & 1,123 & 1.5 & 2.1 & 6.5 & 11 & 1 \\
Berlin & 2,657 & 1.5 & 2.0 & 7.2 & 6 & 0 & New Jersey suburbs & 418 & 1.5 & 1.9 & 2.2 & 38 & 25 & Toronto suburbs & 129 & 1.4 & 1.8 & 0.6 & 58 & 45 \\
Boston & 1,078 & 1.5 & 2.0 & 7.3 & 16 & 1 & San Francisco & 914 & 1.5 & 2.1 & 5.6 & 9 & 6 &  &  &  &  &  &  &  \\
\midrule
\multicolumn{21}{@{}l}{All cities: 16,724 tiles; medians 1.5\,km, 2.1\% covered, 6.3\% held-out streets; flagged 17\% (S) and 6\% (F)} \\
\bottomrule
\end{tabular}}
\end{table*}

\section{Reading the tables and figures of the main text}
\label{supp:captions}
\paragraph{Inverse leaderboard (Tab.~2).}
Each scene gets $K=16$ samples.
Rows are means over three seeds (\method{} at its final checkpoint), except one run each for the deep ensemble (five members) and the Qwen-Image 20B row; Known TX is scored on the full test sets.
CRPS and ES are in meters over $16\times16$\,m blocks and MAE is per pixel, of the sample median; IoU is the building-occupancy IoU.
Cov.\ is the share of built blocks inside the samples' 5--95\% range; these blocks are selected by their true value, so the column is descriptive and not ranked.
FC is the median absolute power error in dB on the held-out streets.
The three models without fine-tuning use the 200-scene light subset with $K=8$ and are not ranked.
Few of their output pixels lie on the color scale (Qwen-Image-2.1: 3.7\% within 0.05 of a legend color), hence their large errors.
\method{} is Qwen-Image-2.1, a 7B editor, with LoRA through its edit interface.
Qwen-Image 20B (T2I) is a larger text-to-image model that reads the conditions through a side encoder with the same LoRA budget.
It provides a larger-generator reference, and the side-encoder ablation on our base model tests the conditioning interface (Tab.~5).
Known TX: given the true transmitter. Another tile: a different tile's city.
Kendall's $\tau_b$ in Sec.~4.3 compares the CRPS and the FC of the ten Tab.~2 models that are scored on the full test sets, that is, all model rows except the three light-subset rows and Known TX.
This set includes the RadioDiff-Inverse row and the unranked Qwen-Image 20B row.
We compute $\tau_b$ separately for each test set using unrounded values.

\begin{figure*}[t]
\centering
\includegraphics[width=\linewidth]{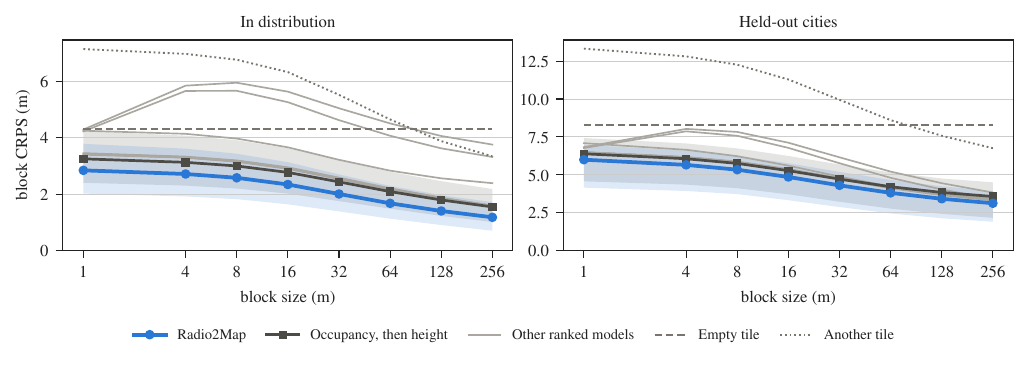}
\caption{Block CRPS against block size, from one pixel (1\,m) to the whole tile (256\,m); bands are 95\% intervals for Radio2Map and ``Occupancy, then height''. Radio2Map is lowest at every block size; at 256\,m in held-out cities three ranked models are statistically tied with it.}
\label{fig:blockscale}
\end{figure*}

\paragraph{Inverse scores beyond Tab.~2 (\cref{tab:rescore}).}
CRPS at four block sizes tests spatial resolution; fair (unbiased in $K$)~\cite{ferro2014fair} CRPS at 16\,m checks sample-count effects; pixel MAE scores sample medians. The lead of \method{} does not depend on the 16\,m block. \cref{fig:blockscale} repeats the comparison at eight block sizes.
At pixel scale, \method{} has building IoU \LbInvIdOursIoU{} and pixel MAE \LbInvIdOursMaeMed\,m for its sample median (\LbInvIdEmptyMae\,m for an empty tile).
The Occupancy columns evaluate the share of samples taller than 0.5\,m per pixel by its Brier score and by the AUC over all pixels.
Pixel CRPS is split into three groups: pixels within 20\,m of a given drive (near), other pixels in line of sight of the transmitter (LoS) and the rest.
Rows are means over three seeds except the deep ensemble; the empty and another-tile rows have one sample, so their fair CRPS is undefined.

\paragraph{Measurement swaps and consistency (Tab.~3), generalization (Tab.~4), analysis (Figs.~6 and 7), ablations and cost (Tab.~5).}
FC is reported on the ID test set and on the held-out cities; the power gain is the CRPS of the locations-only model minus that of the full model.
The voted city of Sec.~5.4 and Tab.~3(b) rounds each of the 16 samples to whole meters, as the ray tracer does, and marks a pixel as built where at least 9 samples are 1\,m or taller.
A built pixel takes the median height of those samples, rounded half up, and each voted city is ray-traced once, for \method{} and for diffusion from scratch alike.
The on/off control of Sec.~5.4 changes only the reading input of the joint model.
Each measured pixel above the receiver floor carries one constant value, that of $-95$\,dBm, instead of its power.
Floor pixels, the measurement mask and the instruction stay unchanged, in training and at test time.
The control trains with seeds 42 and 43 and stops at update 80{,}000 of the 160k schedule, and each seed is compared with \method{} of the same seed at the same update.
At another transmitter of a held-out-city tile, the full model's cities come \LbAtbPosGainC\,dB closer in FC than those of the locations-only model (95\% interval \LbAtbPosGainCLo\ to \LbAtbPosGainCHi\,dB).
Fig.~6(a) uses seed 42, except the 145M model and the 8k-update point of \method{}, which average seeds 42, 43 and 44; its labels give each diffusion model's parameter count. Both models in Fig.~6(b) average the three seeds. In Fig.~7, block CRPS is plotted against $K$ (seed 42, final checkpoint) and against the number of given drives, drawn from the tile's 16 (three seeds, 160k updates). Tab.~3 gives CRPS in m and FC in dB. Tab.~3(a) uses the 1{,}000 held-out-city tiles of \cref{supp:swap}, with FC at the tile's second transmitter. Tab.~4 groups the new cities by region (city counts in parentheses) and lists the best task-specific model of Tab.~2. Subscripts in the FC column of Tab.~4 give the number of scenes; the physics-shift rows use the 200-scene light subsets.
Ablations use seed 42 (the locations-only, side-encoder, 10\% and 1\% rows: seeds 42, 43 and 44) and 160k updates (joint, or read only for the read-only row), with matched \method{} reference runs.
The side encoder is compared, seed by seed, with an adapter trained to read only for 80k updates. The full-model budget is 240k; the row without fine-tuning uses the untuned model on the light subset with $K=8$. In Tab.~2, the rectified-flow and ``Occupancy, then height'' rows continue to 120k updates, which gives each network as many reading samples as the full model.

\paragraph{Figures and Tab.~1.}
Fig.~1 shows a held-out tile in Paris, picked by the rule for Figs.~3, \ref{fig:qual} and~\ref{fig:newcity} below; its FC is the ray-traced power error on the held-out streets, and FC and CRPS use all 16 samples.
In Fig.~2 the given drives are colored by the measured power; the raw arrays are the route mask and the encoded power.
The image enters the frozen editor with the instruction and as reference tokens, and the colored outputs are decoded to $K=16$ height samples before scoring.
The locations-only control draws the routes in one color.
In Fig.~3(c) $\Delta P$ is the re-simulated minus the true power, and none of the given drives touches the held-out streets. Fig.~5(a) marks the four tiles of Fig.~4, which have ranks $\lceil pn\rceil$, $p\in\{0.25,0.5,0.75,0.9\}$, in the per-tile block-CRPS difference between \method{} and the occupancy-then-height model (seed 42) over all $n=2{,}606$ held-out tiles.
Figs.~3, \ref{fig:qual} and~\ref{fig:newcity} pick their tiles by one rule (seed 42 of both models).
Tiles with mostly estimated heights or short drives are left out.
A tile qualifies if the block CRPS of \method{} is at most the pool median. Its built share must also reach the pool median.
Qualifying tiles are ranked by the mean percentile of three scores: the block-CRPS gain over ``Occupancy, then height'', the share of building pixels within 100\,m of a given drive, and the FC gain.
Each figure then takes top-ranked tiles in which the sample resembles the true city, the drives cross the main blocks and the contrast is clear.
The pool is the held-out cities for Figs.~3 and~\ref{fig:qual} (Fig.~3 needs a large FC gain) and each region of the new cities for \cref{fig:newcity}.
Each model's drawn sample is the one of its 16 whose FC is nearest their median.
In \cref{tab:strata} dense tiles have a built fraction above the city median, and high-rise tiles have a building over 100\,m.
Suburbs lie outside city cores, new cities are split by the share of estimated heights, and the physics shift adds diffraction and transmission.
In Tab.~1 heights are fixed, random storeys, a narrow range (``varying'', 6.6--19.8\,m) or mapped per building; RM3DSeer is RadioMap3DSeer, routes are drive-like rather than random pixels, and ours adds \DCNewCities{} new cities.

\section{Additional results}
\label{supp:results}
\begin{table}[t]
\caption{\textbf{Round-trip floor of the color interface.} True heights and powers pass as images through each image autoencoder and back, without generation; the first row skips it.}
\label{tab:adapter}
\centering
\footnotesize
\setlength{\tabcolsep}{3pt}
\begin{tabular}{@{}ll ccc@{}}
\toprule
Autoencoder & Res. & MAE (m)$\downarrow$ & IoU$\uparrow$ & RMSE (dB)$\downarrow$ \\
\midrule
None (colors only) & $256^2$ & 0.009 & 1.000 & 0.01 \\
\midrule
Qwen-Image & $256^2$ & 0.119 & 0.993 & 2.90 \\
Qwen-Image & $512^2$ & 0.054 & \best{1.000} & 1.54 \\
Qwen-Image-2.1 & $256^2$ & 0.078 & \second{0.997} & 2.34 \\
Qwen-Image-2.1 & $512^2$ & \second{0.032} & \best{1.000} & \second{1.15} \\
Qwen-Image-2.1 & $1024^2$ & \best{0.021} & \best{1.000} & \best{0.46} \\
GPT Image 2 & API & 0.160 & 0.991 & 1.42 \\
\bottomrule
\end{tabular}
\end{table}

\begin{table}[t]
\caption{\textbf{Results by tile type} (block CRPS in m / FC in dB) for the best task-specific model, the best other image model and \method{}.}
\label{tab:strata}
\centering
\footnotesize
\setlength{\tabcolsep}{1.7pt}   %
\begin{tabular}{@{}l cc cc >{\columncolor{ourrow}}c>{\columncolor{ourrow}}c@{}}
\toprule
 & \multicolumn{2}{c}{Best task-specific} & \multicolumn{2}{c}{Best image model} & \multicolumn{2}{c}{\method{}} \\
\cmidrule(lr){2-3}\cmidrule(lr){4-5}\cmidrule(l){6-7}
Tiles & CRPS$\downarrow$ & FC$\downarrow$ & CRPS$\downarrow$ & FC$\downarrow$ & CRPS$\downarrow$ & FC$\downarrow$ \\   %
\midrule
ID, dense & 3.79 & 17.65 & 3.69 & 16.51 & 3.29 & 13.17 \\
ID, sparse & 2.06 & 15.83 & 1.97 & 14.21 & 1.68 & 9.78 \\
ID, high-rise & 7.63 & 17.32 & 7.34 & 16.51 & 6.69 & 11.80 \\
ID, suburbs & 1.39 & 17.28 & 1.29 & 14.99 & 1.10 & 11.36 \\
ID, mostly est. & 2.33 & 16.96 & 2.31 & 15.39 & 1.99 & 10.81 \\
\midrule
Held-out cities & 5.27 & 18.07 & 5.23 & 17.51 & 4.86 & 14.49 \\
New, mostly mapped & 4.01 & 17.29 & 3.97 & 16.16 & 3.63 & 12.43 \\
New, mostly est. & 2.44 & 17.56 & 2.40 & 16.52 & 2.15 & 13.79 \\
\midrule
Physics shift & 4.10 & 13.18 & 3.94 & 11.74 & 3.67 & 10.01 \\
\bottomrule
\end{tabular}
\end{table}

\begin{table}[t]
\caption{\textbf{Block CRPS (m) by quintile of built pixels}, \method{} / diffusion from scratch (three seeds).}
\label{tab:bdensity}
\centering
\footnotesize
\setlength{\tabcolsep}{2.5pt}
\begin{tabular}{@{}l ccccc@{}}
\toprule
Quintile & 1 (fewest) & 2 & 3 & 4 & 5 (most) \\
\midrule
ID & 1.17\,/\,1.68 & 1.86\,/\,2.44 & 2.21\,/\,2.78 & 2.49\,/\,3.16 & 3.99\,/\,4.69 \\
Held-out & 3.91\,/\,4.53 & 4.78\,/\,5.26 & 4.43\,/\,4.84 & 5.09\,/\,5.56 & 6.06\,/\,6.72 \\
\bottomrule
\end{tabular}
\end{table}

\begin{table}[t]
\caption{\textbf{Pretrained editor and a transformer from scratch.} Block CRPS in m; the first two rows share the interface, data and number of updates, and their gap has a 95\% interval. ID uses all 1{,}520 tiles (Tab.~2); the prespecified test drops the \PtwoNDropped{} that overlap a validation tile and gives the same gap and interval.}
\label{tab:p2m}
\centering
\footnotesize
\setlength{\tabcolsep}{3pt}
\begin{tabular}{@{}lcc@{}}
\toprule
Model (three seeds each) & ID & Held-out \\
\midrule
\PtwoParams{} transformer from scratch & \PtwoIdCrps & \PtwoOodCrps \\
Read only (no write edit), \LbComputeOursBackbone{} & \InvBIdCrps & \InvBOodCrps \\
\rowcolor{ourrow}\method{}, \LbComputeOursBackbone{} & \LbInvIdOurs & \LbInvOodOurs \\
\midrule
Gap, from scratch $-$ read only & \PtwoGapId{} {\scriptsize[\PtwoGapIdLo, \PtwoGapIdHi]} & \PtwoGapOod{} {\scriptsize[\PtwoGapOodLo, \PtwoGapOodHi]} \\
\bottomrule
\end{tabular}
\end{table}

\begin{table}[t]
\caption{\textbf{Measurement density} of \method{}: block CRPS of the full and the locations-only model, their difference (power gain) and FC, for one, two, four or eight given drives; --: not reported (\cref{supp:routes}). $^\ddag$One held-out scene lacks FC on the full map and is left out.}
\label{tab:density}
\centering
\footnotesize
\setlength{\tabcolsep}{3pt}
\begin{tabular}{@{}l ccc cc@{}}
\toprule
 & \multicolumn{2}{c}{CRPS (m)$\downarrow$} & Power & \multicolumn{2}{c}{FC (dB)$\downarrow$} \\   %
\cmidrule(lr){2-3}\cmidrule(l){5-6}
Given drives & Full & Loc.\ only & gain (m)$\uparrow$ & Held out & Full map \\
\midrule
\multicolumn{6}{@{}l}{\emph{ID test set}} \\
Drive 0 & 2.94 & 3.24 & 0.29 & 17.68 & 14.50 \\
Drives 0--1 & 2.64 & 3.06 & 0.42 & 14.37 & 10.40 \\
Drives 0--3 & 2.37 & 2.86 & 0.50 & 11.40 & 7.58 \\
Drives 0--7 & 2.13 & 2.67 & 0.53 & -- & -- \\
\multicolumn{6}{@{}l}{\emph{Held-out cities}} \\
Drive 0 & 5.57 & 6.06 & 0.49 & 19.96 & 18.50$^\ddag$ \\
Drives 0--1 & 5.20 & 5.85 & 0.65 & 17.18 & 14.87 \\
Drives 0--3 & 4.88 & 5.64 & 0.76 & 14.72 & 12.08$^\ddag$ \\
Drives 0--7 & 4.59 & 5.44 & 0.85 & -- & -- \\
\bottomrule
\end{tabular}
\end{table}

\begin{table}[t]
\caption{\textbf{Results by coverage of the given drives} (block CRPS in m / FC in dB), for the models of \cref{tab:strata}. Low: drives 0--3 visit less than \RSCovLo\% of the tile; high: at least \RSCovHi\%.}
\label{tab:cov-strata}
\centering
\footnotesize
\setlength{\tabcolsep}{2pt}
\begin{tabular}{@{}l cc cc >{\columncolor{ourrow}}c>{\columncolor{ourrow}}c@{}}
\toprule
 & \multicolumn{2}{c}{Best task-specific} & \multicolumn{2}{c}{Best image model} & \multicolumn{2}{c}{\method{}} \\
\cmidrule(lr){2-3}\cmidrule(lr){4-5}\cmidrule(l){6-7}
Coverage & CRPS$\downarrow$ & FC$\downarrow$ & CRPS$\downarrow$ & FC$\downarrow$ & CRPS$\downarrow$ & FC$\downarrow$ \\   %
\midrule
ID, low & 2.92 & 16.67 & 2.85 & 15.25 & 2.48 & 11.26 \\
ID, middle & 2.86 & 16.67 & 2.78 & 15.44 & 2.49 & 11.78 \\
ID, high & 2.55 & 16.42 & 2.42 & 14.80 & 2.07 & 10.53 \\
\midrule
Held out, low & 5.22 & 17.96 & 5.19 & 17.40 & 4.86 & 14.79 \\
Held out, middle & 5.67 & 18.18 & 5.58 & 17.52 & 5.20 & 14.22 \\
Held out, high & 4.85 & 18.05 & 4.85 & 17.59 & 4.43 & 14.50 \\
\bottomrule
\end{tabular}
\end{table}

\begin{table}[t]
\caption{\textbf{Light-subset comparison.} Every entry on the 200 ID and 200 held-out-city (H.o.) scenes of the light subset, scored with the first eight samples of each scene in sampling order. The grey row searches over block heights with the ray tracer in the loop, without gradients, given the true transmitter (one city per scene, ID only).}
\label{tab:light}
\centering
\footnotesize
\setlength{\tabcolsep}{3pt}
\begin{tabular}{@{}l cccc@{}}
\toprule
 & \multicolumn{2}{c}{CRPS (m)$\downarrow$} & \multicolumn{2}{c}{FC (dB)$\downarrow$} \\
Method & ID & H.o. & ID & H.o. \\
\midrule
GPT Image 2 & 11.33 & 13.08 & 23.28 & 24.61 \\
GPT Image 2, 3-shot & 7.16 & 8.45 & 26.84 & 24.03 \\
Qwen-Image-2.1 & 78.21 & 76.25 & 18.95 & 24.96 \\
\midrule
Heteroscedastic regression & 5.96 & 7.18 & 34.76 & 30.55 \\
Deep ensemble & 5.58 & 6.84 & 34.75 & 30.55 \\
Correlated residual & 3.92 & 5.75 & 31.53 & 27.53 \\
Rectified flow & 3.13 & 5.61 & 18.04 & 20.37 \\
Occupancy, then height & 2.97 & 5.50 & 16.59 & 18.92 \\
Diffusion from scratch & 3.21 & 5.66 & 19.06 & 20.88 \\
Diffusion + PMNet guidance & 3.17 & 5.61 & 18.02 & 19.95 \\
{\notranked Ray-traced search, known TX} & {\notranked 7.71} & -- & {\notranked 21.33} & -- \\
\midrule
Qwen-Image 20B (T2I) + LoRA & 2.81 & 5.39 & 14.89 & 18.18 \\
\ourrow \method{} (ours) & 2.53 & 5.11 & 10.73 & 15.90 \\
\bottomrule
\end{tabular}
\end{table}

\begin{table}[tb]
\caption{\textbf{Field completion.} FC of powers interpolated at the measured transmitter and of read cities re-simulated there (\method{}, three seeds); the last row is given the true transmitter.}
\label{tab:fillbase}
\centering
\footnotesize
\setlength{\tabcolsep}{3pt}
\begin{tabular}{@{}l cc@{}}
\toprule
 & ID test & Held-out cities \\
\cmidrule(lr){2-2}\cmidrule(l){3-3}
 & FC all (dB)$\downarrow$ & FC all (dB)$\downarrow$ \\
\midrule
\ourrow \method{} (ours) & 3.79 & 3.27 \\
Ordinary kriging & 6.99 & 5.91 \\
IDW ($k{=}32$, $p{=}2$) & 7.08 & 5.99 \\
Path-loss + IDW & 6.64 & 5.40 \\
Trend + IDW & 8.22 & 7.19 \\
Nearest neighbor & 6.39 & 5.32 \\
Mean & 14.80 & 13.99 \\
\midrule
Path-loss + IDW, known TX & 5.87 & 4.98 \\
\bottomrule
\end{tabular}
\end{table}

\begin{table*}[tb]
\caption{\textbf{FC under controlled edits of the true city.} Increase in FC (dB, 95\% CI adjusted within each family) over the unedited city on the light subsets; Det.\ marks a lower bound above 0 and $>\rho$ one above the FC $\rho$ of the unedited city.}
\label{tab:ruler}
\centering
\footnotesize
\setlength{\tabcolsep}{3pt}
\begin{tabular}{@{}l ccc ccc@{}}
\toprule
 & \multicolumn{3}{c}{ID light subset} & \multicolumn{3}{c}{Held-out light subset} \\
\cmidrule(lr){2-4}\cmidrule(l){5-7}
 & $\Delta$FC [CI] & Det. & $>\rho$ & $\Delta$FC [CI] & Det. & $>\rho$ \\
\midrule
\multicolumn{7}{@{}l}{Shift (m, $+x$)} \\
\hspace{1em}2 & 1.34 [0.66, 2.16] & $\checkmark$ & $\checkmark$ & 3.73 [2.63, 4.98] & $\checkmark$ & $\checkmark$ \\
\hspace{1em}4 & 2.29 [1.28, 3.38] & $\checkmark$ & $\checkmark$ & 6.46 [4.96, 8.04] & $\checkmark$ & $\checkmark$ \\
\hspace{1em}8 & 4.65 [2.82, 6.43] & $\checkmark$ & $\checkmark$ & 10.19 [8.38, 12.03] & $\checkmark$ & $\checkmark$ \\
\hspace{1em}16 & 9.14 [6.08, 12.36] & $\checkmark$ & $\checkmark$ & 13.63 [11.70, 15.60] & $\checkmark$ & $\checkmark$ \\
\midrule
\multicolumn{7}{@{}l}{Scale heights} \\
\hspace{1em}$\times 0.5$ & 4.91 [3.05, 6.76] & $\checkmark$ & $\checkmark$ & 8.08 [6.61, 9.68] & $\checkmark$ & $\checkmark$ \\
\hspace{1em}$\times 0.75$ & 2.02 [1.05, 2.89] & $\checkmark$ & $\checkmark$ & 3.57 [2.59, 4.65] & $\checkmark$ & $\checkmark$ \\
\hspace{1em}$\times 1.25$ & 1.72 [1.04, 2.50] & $\checkmark$ & $\checkmark$ & 2.17 [1.42, 3.22] & $\checkmark$ & $\checkmark$ \\
\hspace{1em}$\times 1.5$ & 2.94 [1.82, 4.31] & $\checkmark$ & $\checkmark$ & 3.84 [2.70, 5.27] & $\checkmark$ & $\checkmark$ \\
\midrule
\multicolumn{7}{@{}l}{Add to heights (m)} \\
\hspace{1em}$-5$ & 4.52 [2.74, 6.51] & $\checkmark$ & $\checkmark$ & 7.21 [5.17, 9.45] & $\checkmark$ & $\checkmark$ \\
\hspace{1em}$-2$ & 1.53 [0.85, 2.25] & $\checkmark$ & $\checkmark$ & 2.84 [1.90, 3.90] & $\checkmark$ & $\checkmark$ \\
\hspace{1em}$+2$ & 1.55 [0.85, 2.40] & $\checkmark$ & $\checkmark$ & 1.86 [1.20, 2.71] & $\checkmark$ & $\checkmark$ \\
\hspace{1em}$+5$ & 3.21 [1.97, 4.72] & $\checkmark$ & $\checkmark$ & 3.99 [2.70, 5.60] & $\checkmark$ & $\checkmark$ \\
\hspace{1em}$+10$ & 4.92 [3.40, 6.73] & $\checkmark$ & $\checkmark$ & 5.67 [3.97, 7.61] & $\checkmark$ & $\checkmark$ \\
\midrule
\multicolumn{7}{@{}l}{Delete buildings (\%)} \\
\hspace{1em}10 & 0.69 [0.17, 1.26] & $\checkmark$ & -- & 2.09 [1.15, 3.27] & $\checkmark$ & $\checkmark$ \\
\hspace{1em}25 & 2.52 [1.39, 3.62] & $\checkmark$ & $\checkmark$ & 5.76 [4.18, 7.49] & $\checkmark$ & $\checkmark$ \\
\hspace{1em}50 & 6.94 [4.42, 9.73] & $\checkmark$ & $\checkmark$ & 12.79 [10.75, 14.95] & $\checkmark$ & $\checkmark$ \\
\midrule
\multicolumn{7}{@{}l}{Other inputs} \\
\hspace{1em}Flat 15\,m & 4.20 [2.97, 5.56] & $\checkmark$ & $\checkmark$ & 6.29 [5.01, 7.68] & $\checkmark$ & $\checkmark$ \\
\hspace{1em}Per-building median & 0.21 [0.03, 0.46] & $\checkmark$ & -- & 0.42 [0.17, 0.74] & $\checkmark$ & -- \\
\hspace{1em}Heights shuffled across buildings & 3.14 [2.31, 4.08] & $\checkmark$ & $\checkmark$ & 5.46 [4.33, 6.68] & $\checkmark$ & $\checkmark$ \\
\hspace{1em}Empty & 17.30 [13.10, 21.69] & $\checkmark$ & $\checkmark$ & 27.73 [25.20, 29.83] & $\checkmark$ & $\checkmark$ \\
\hspace{1em}Another tile & 22.72 [20.48, 25.10] & $\checkmark$ & $\checkmark$ & 25.14 [23.80, 26.52] & $\checkmark$ & $\checkmark$ \\
\bottomrule
\end{tabular}

\end{table*}

\begin{table}[t]
\caption{\textbf{Leaderboard on the new cities} (test only). Block CRPS on all tiles and on tiles with mostly mapped or mostly estimated (Est.) heights; rows and shading as in Tab.~2 (RadioDiff-Inverse: all tiles).}
\label{tab:lb-newcities}
\centering
\footnotesize
\setlength{\tabcolsep}{4pt}
\begin{tabular}{@{}l cccc@{}}
\toprule
 & \multicolumn{3}{c}{CRPS (m)$\downarrow$} & \\
\cmidrule(lr){2-4}
Reading & All & Mapped & Est. & FC (dB)$\downarrow$ \\
\midrule
{\notranked GPT Image 2} & {\notranked 11.26} & {\notranked 12.34} & {\notranked 10.56} & {\notranked 24.02} \\
{\notranked GPT Image 2, 3-shot} & {\notranked 7.21} & {\notranked 7.85} & {\notranked 6.80} & {\notranked 25.83} \\
{\notranked Qwen-Image-2.1} & {\notranked 77.81} & {\notranked 76.03} & {\notranked 78.97} & {\notranked 21.33} \\
\midrule
Heteroscedastic regression & 5.28 & 6.43 & 4.50 & 33.02 \\
Deep ensemble & 4.93 & 6.05 & 4.17 & 33.01 \\
Correlated residual & 3.65 & 4.66 & 2.96 & 29.97 \\
Rectified flow & 3.18 & 4.12 & 2.54 & 18.90 \\
Occupancy, then height & \second{3.08} & \second{4.01} & \second{2.44} & \second{17.44} \\
Diffusion from scratch & 3.21 & 4.14 & 2.57 & 19.47 \\
Diffusion + PMNet guidance & 3.17 & 4.10 & 2.53 & 18.63 \\
\midrule
{\notranked Qwen-Image 20B (T2I) + LoRA} & {\notranked 3.03} & {\notranked 3.97} & {\notranked 2.40} & {\notranked 16.36} \\
\ourrow \method{} (ours) & \best{2.75} & \best{3.63} & \best{2.15} & \best{13.19} \\
\midrule
{\notranked Diffusion + PMNet guidance} & {\notranked 3.10} & {\notranked 4.03} & {\notranked 2.46} & {\notranked 17.28} \\
\bottomrule
\end{tabular}

\end{table}

\Cref{tab:adapter} gives the round-trip floor of the color interface for each image autoencoder.
Each output is decoded as in the benchmark, and GPT Image 2 receives every image with the instruction ``Reproduce the attached image exactly. It is a false-colour data map: a 256 x 256 grid drawn at 1024 x 1024 pixels, each grid cell a 4 x 4 block of one flat colour from the turbo colormap. Return the same image unchanged: identical colours, identical layout, every cell in the same place, no smoothing, no shading, no added or removed shapes, no text, no border, no resizing.''
Heights use the square-root colormap.
The table reports the height MAE over $16\times16$\,m blocks, the occupancy IoU (height above 0.5\,m) and the RMSE of the decoded outdoor powers (RMSE$_\text{out}$) on 500 validation tiles.
The 8-bit height lookup table has 852 distinct colors; maximum decoding errors are 0.51\,m on test tiles and 0.63\,m over all heights.
\begin{figure*}[t]
\centering
\includegraphics[width=\linewidth]{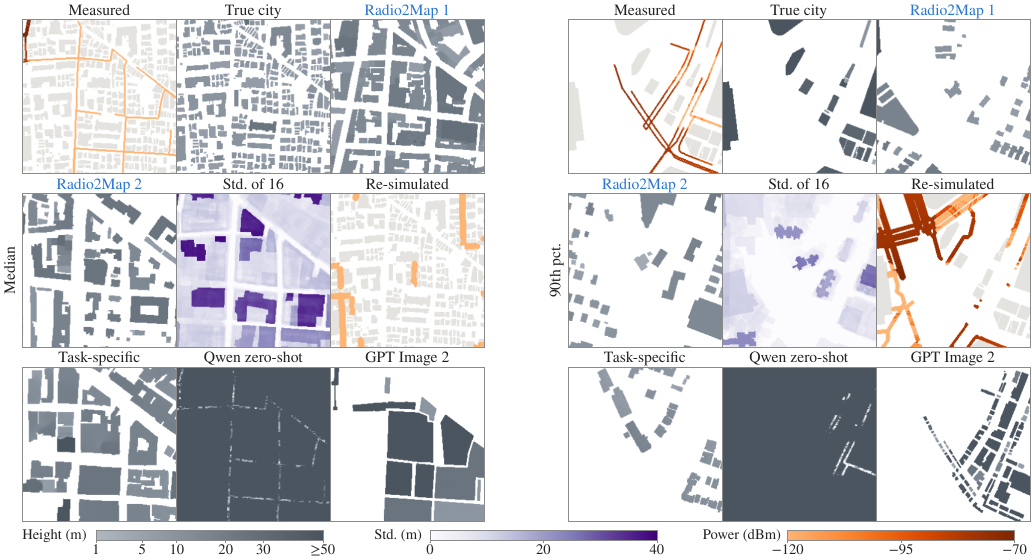}
\caption{\textbf{Samples and uncertainty on held-out cities.} Held-out-city tiles at the median and 90th percentile of the block CRPS of Radio2Map (200-tile subset that all models were run on). The Re-simulated panel is sample 1 re-simulated by the ray tracer on the held-out streets.}
\label{fig:qual-samples}
\end{figure*}
\begin{figure*}[t]
\centering
\includegraphics[width=\linewidth]{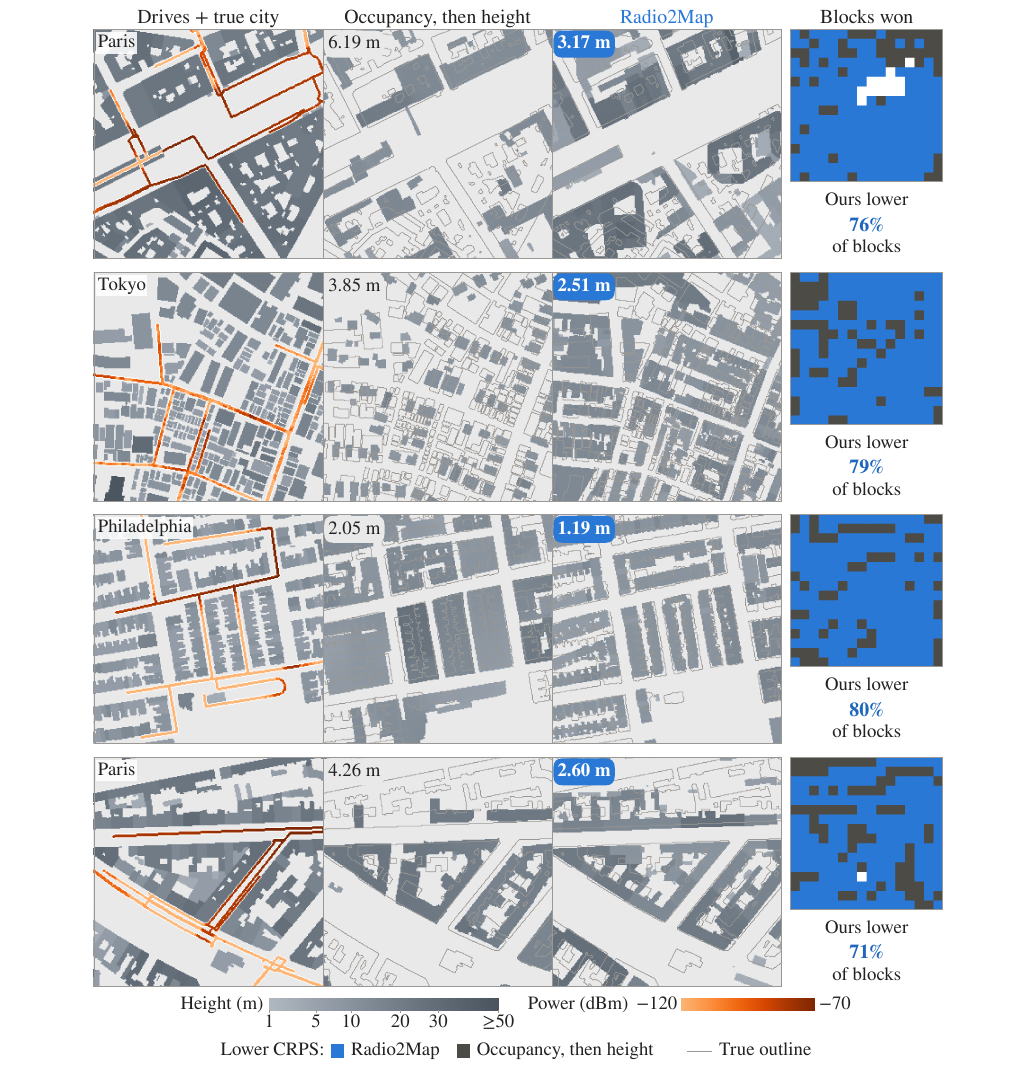}
\caption{\textbf{Reading held-out cities.} Tiles from among those where \method{} gains most over Occupancy, then height; grey lines: true buildings; numbers: block CRPS (lower in bold). Right: the better model per 16\,m block (blue: \method{}; grey: Occupancy, then height; white: tie).}
\label{fig:qual}
\end{figure*}
\begin{figure*}[t]
\centering
\includegraphics[width=\linewidth]{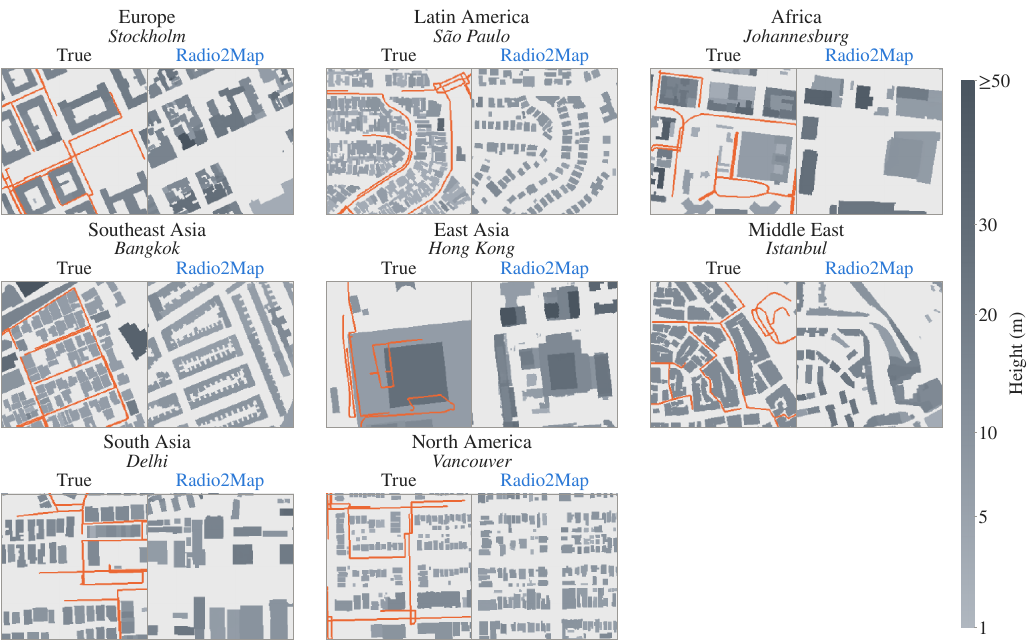}
\caption{\textbf{Reading cities in new regions.} One tile per region of the \DCNewCities{} test-only cities, picked by the rule in \cref{supp:captions}: the true city with the given drives (left) and a sample of \method{} (right).}
\label{fig:newcity}
\end{figure*}
\begin{figure*}[t]
\centering
\includegraphics[width=\linewidth]{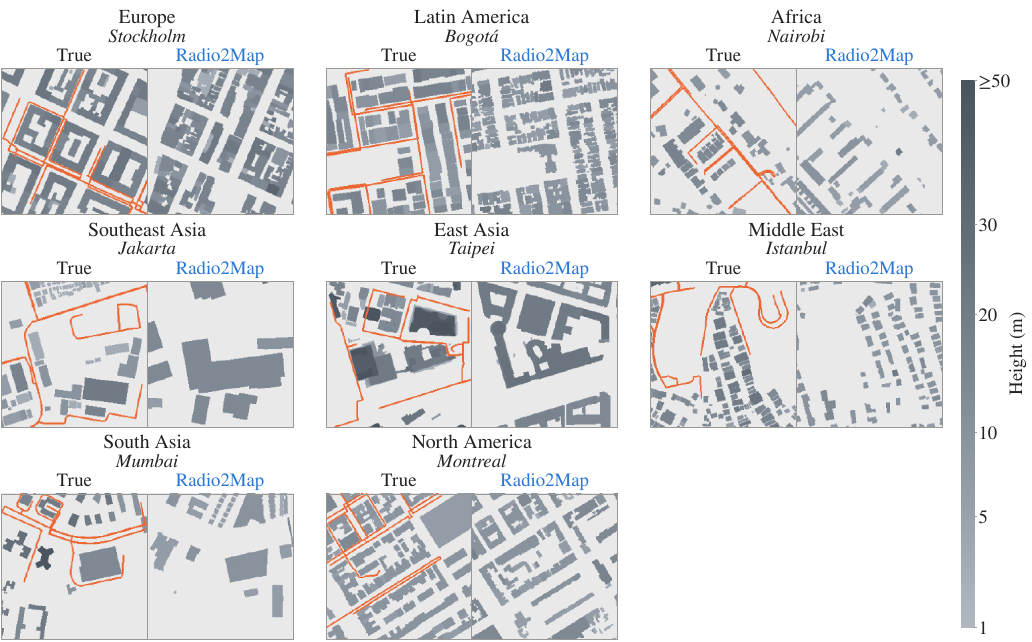}
\caption{\textbf{New-city tiles at the median.} In each region, the tile with the median block CRPS of \method{}; panels as in \cref{fig:newcity}.}
\label{fig:newcity-med}
\end{figure*}
\Cref{tab:strata} breaks the scores down by tile type (Sec.~5.3), with FC next to CRPS.
Sec.~5.3 also scores the blocks whose true heights are measured.
A block counts when it has a building pixel and at least 90\% of its building pixels take their height from LiDAR or an official city model.
These blocks exist only in six North American ID cities and in the three held-out cities; the new cities have none.
On them \method{} (three seeds) has a block CRPS of \MeasBlkOursId\ and \MeasBlkOursOod\,m against \MeasBlkOccId\ and \MeasBlkOccOod\,m for ``Occupancy, then height'', gaps of \MeasBlkGapId\,m (95\% interval \MeasBlkGapLoId\ to \MeasBlkGapHiId, over cities and 2\,km squares) and \MeasBlkGapOod\,m (\MeasBlkGapLoOod\ to \MeasBlkGapHiOod).
Over whole tiles where at least 90\% of the building pixels are measured, including blocks without buildings, the gaps are \MeasTileGapId\,m (\MeasTileGapLoId\ to \MeasTileGapHiId; five ID cities) and \MeasTileGapOod\,m (\MeasTileGapLoOod\ to \MeasTileGapHiOod; three cities, so this interval is coarse).
In its mostly estimated (est.) rows the prior supplies more than 60\% of the building pixels.
The physics shift re-traces the tiles of the ID test set and the held-out cities (Paris, Tokyo and Philadelphia) with diffraction and transmission.
In every quintile of the share of built pixels, \method{} has a lower block CRPS than diffusion from scratch (\cref{tab:bdensity}), by \BdLeadIdLo\ to \BdLeadIdHi\,m in distribution and by \BdLeadOodLo\ to \BdLeadOodHi\,m in held-out cities.
\Cref{fig:qual-samples} shows samples and their spread on two held-out tiles.
\Cref{fig:qual} shows held-out tiles from among those where \method{} gains most, \cref{fig:newcity} one qualifying tile in each new-city region and \cref{fig:newcity-med} the median tile of each region.
\Cref{tab:density,tab:cov-strata,tab:light} hold the density study, the coverage strata and the light-subset comparison, and \cref{tab:lb-newcities} the leaderboard on the new cities, overall and by the share of estimated heights.
The light-subset comparison gives block CRPS in meters and FC on the held-out streets in dB.
The main text uses its scores to compare the other entries with the models without fine-tuning.

\paragraph{A diffusion transformer trained from scratch.}
We train a transformer of the editor's class from random initialization, with all parameters trainable: \PtwoLayers{} layers as in the editor, width \PtwoWidth{} instead of \PtwoEditorWidth{} and \PtwoHeads{} heads (\PtwoParams{} parameters).
It reads the condition images through the same frozen vision--language encoder and autoencoder as \method{}, so only the generator starts from scratch.
Its training differs from the read-only row of Tab.~5a only in the model, the missing adapters, gradient checkpointing and the learning rate: \PtwoLr{} after \PtwoWarmup{} warm-up updates, against \InvBLr{} without warm-up.
This learning rate is the best of \PtwoLrPilotN{} learning rates in a pilot on the selection subset.
Both train on the same tiles with batch size 48 for 160k updates. Each keeps the checkpoint with the lowest block CRPS on the selection subset, evaluated every \PtwoSelEvery{} updates; for the transformer from scratch this is update \PtwoStepSFortyTwo{} with seed 42 and the last update otherwise.
The prespecified test takes the gap in block CRPS between the two, from scratch minus read only, after averaging the three seeds of each model per scene (\cref{tab:p2m}). It uses the held-out cities and the ID test set without the \PtwoNDropped{} tiles that overlap a validation tile (\PtwoNDedup{} tiles).
Its threshold of \PtwoDelta\,m was set in the design, before training.
The gap is \PtwoVerdictGapDedup{} and \PtwoVerdictGapOod\,m, and the lower bounds of its 95\% intervals, \PtwoVerdictGapDedupLo{} and \PtwoVerdictGapOodLo\,m, are both above the threshold.
The intervals resample cities and then 2\,km squares and do not include training seeds. The three pairs of runs with the same seed give gaps of \PtwoPairMinDedup{} to \PtwoPairMaxDedup\,m in distribution and \PtwoPairMinOod{} to \PtwoPairMaxOod\,m in held-out cities.
Fair CRPS gives gaps of \PtwoFairGapDedup{} and \PtwoFairGapOod\,m.
The held-out set has three cities, and the gap is positive in each: \PtwoCityParis\,m in Paris, \PtwoCityPhiladelphia\,m in Philadelphia and \PtwoCityTokyo\,m in Tokyo.
It is also positive in each of the \PtwoNCitiesDedup{} ID cities, from \PtwoCityMinDedup{} to \PtwoCityMaxDedup\,m.
The read-only row of Tab.~5a is its seed-42 run, and \cref{tab:p2m} gives the mean of three seeds.

\paragraph{Synthetic tiles with urban and non-urban layouts.}
\label{supp:layouts}
This control compares \method{} and diffusion from scratch on two sets of synthetic tiles, one with urban and one with non-urban building layouts.
Both sets are built from the same source tiles by one pipeline.
An urban tile keeps the buildings of its source tile.
A non-urban tile replaces them with randomly oriented polygons, which are placed until the built fraction reaches that of the source tile.
Their heights are drawn from the heights of the source tile's buildings.
Drives and transmitters follow the same rules in both sets, and the powers come from the same ray tracer.
The source tiles have at most 46\% built area, which holds for about 91\% of the tiles, so the densest tiles are not covered.
Each set has 1{,}111 training tiles with 20 transmitters each, 110 validation tiles and \JiaTiles{} test tiles from \JiaCities{} ID cities; no source tile is shared between the three.
On each set we train \method{} and the diffusion model from scratch with the recipes of the 10\% rows of \cref{tab:fewshot}, two seeds each.
The diffusion model is trained for 80{,}000 updates, as in that table.
\method{} stops early instead: it is scored on the validation tiles every 8{,}000 updates and stops once three scores in a row bring no new best, but not before 32{,}000 updates and not after 96{,}000.
Each model keeps the checkpoint with the lowest block CRPS on the validation tiles.
Averaged over the two seeds, \method{} leads diffusion from scratch by \JiaLeadC\,m block CRPS with urban layouts and by \JiaLeadN\,m with non-urban ones.

\paragraph{Paired comparisons and robustness of the inverse leaderboard.}
\label{supp:pairs}
Against the strongest task-specific model, occupancy then height, \method{} has the lower block CRPS on \PairThreeIdOccWin\% of the ID test tiles.
The paired difference (ours minus theirs) is $\PairThreeIdOcc$\,m (95\% interval $\PairThreeIdOccLo$ to $\PairThreeIdOccHi$, bootstrap over 2\,km squares).
\method{} also has the lower block CRPS on \PairThreeOodOccWin\% of the held-out-city tiles ($\PairThreeOodOcc$\,m, $\PairThreeOodOccLo$ to $\PairThreeOodOccHi$).
Weighting every city equally rather than every tile, \method{} reaches \LbCityEqIdOurs, \LbCityEqOodOurs{} and \LbCityEqNewOurs\,m block CRPS on the ID, held-out-city and new-city test sets, against \LbCityEqIdBest, \LbCityEqOodBest{} and \LbCityEqNewBest\,m for the strongest task-specific model.
It has the lower CRPS in \LbCityWinId{} of \LbCityNId{} ID cities, \LbCityWinOod{} of \LbCityNOod{} held-out cities and \LbCityWinNew{} of \LbCityNNew{} new cities.
In the city where its CRPS is highest in each set (\LbCityWorstIdName, \LbCityWorstOodName, \LbCityWorstNewName), \method{} reaches \LbCityWorstIdOurs, \LbCityWorstOodOurs{} and \LbCityWorstNewOurs\,m, against \LbCityWorstIdBest, \LbCityWorstOodBest{} and \LbCityWorstNewBest\,m there.
Without Beijing and Shanghai, whose heights are mostly estimated, the two reach \RobThreeExclOurs\ and \RobThreeExclOcc\,m ($\PairThreeExclOcc$\,m, $\PairThreeExclOccLo$ to $\PairThreeExclOccHi$; \PairThreeExclOccWin\% of the tiles), and without the 43 test tiles that overlap a validation tile \RobThreeDedupOurs\ and \RobThreeDedupOcc\,m ($\PairThreeDedupOcc$\,m, $\PairThreeDedupOccLo$ to $\PairThreeDedupOccHi$; \PairThreeDedupOccWin\%).
At the same 160k-update budget, the measured powers improve the block CRPS of \method{} in held-out cities by \LbPowGainCrpsOod\,m.
Its block CRPS is \LbInvIdOurs\,m on the ID test set, \LbInvOodOurs\,m in the held-out cities and \LbInvNewOurs\,m in the new cities across \DCNewContinents{} continents (\cref{tab:lb-newcities}).
Its FC is \LbInvFcOursId\,dB on the ID test set and \LbInvFcOursOod\,dB in the held-out cities.
The powers lower block CRPS on \LbFigSixGainShareId\% of the ID test tiles and on \LbFigSixGainShareOod\% of the held-out-city tiles (Fig.~6(b)).

\paragraph{Swapped measurements.}
\label{supp:swap}
On 1{,}000 held-out-city tiles, \method{} also reads two inputs with the same routes as the test scene: the drives of a second transmitter of the same tile, and powers taken from another tile.
Changing the transmitter tests sensitivity to source location: block CRPS differences fall within their 95\% intervals at 4--32\,m; IoU drops by about \SwapTxIouDrop\ in all three seeds, with one interval excluding zero.
At either transmitter, FC is \CrossFcGapLo\ to \CrossFcGapHi\,dB lower when \method{} reads that transmitter's own powers.
Scored at the test transmitter, FC is \CrossFcOwnA\,dB with the test scene's powers and \CrossFcOtherA\,dB with the second transmitter's, on the \CrossFcNA\ tiles with enough held-out streets.
Scored at the second transmitter, FC is \LbSwapFcTxb\,dB with that transmitter's powers and \LbSwapFcTest\,dB with the test scene's (Tab.~3(a)).
FC there is defined on \CrossFcNBLo\ to \CrossFcNBHi\ of the \CrossFcNA\ tiles, and each comparison is made within one scoring transmitter.
With another tile's powers, CRPS rises by \SwapTileCrpsLo--\SwapTileCrpsHi\,m at every block size and IoU drops by \SwapTileIouDrop, with intervals excluding zero for every seed and in each held-out city (\cref{tab:swap-city}).
The locations-only model receives the same input in all three cases by construction.
\begin{table}[t]
\caption{\textbf{Swapped measurements by held-out city and seed.} Change against the scene's own input for the final model (block CRPS at 16\,m in m, IoU); gray: the 95\% interval over 2\,km squares contains zero.}
\label{tab:swap-city}
\centering
\footnotesize
\setlength{\tabcolsep}{3pt}
\begin{tabular}{@{}l c rr rr@{}}
\toprule
 & & \multicolumn{2}{c}{Second transmitter} & \multicolumn{2}{c}{Another tile} \\
\cmidrule(lr){3-4}\cmidrule(l){5-6}
City & Seed & $\Delta$CRPS & $\Delta$IoU & $\Delta$CRPS & $\Delta$IoU \\
\midrule
Paris & 42 & \textcolor{gray}{$-$0.004} & \textcolor{gray}{$-$0.002} & 1.534 & $-$0.124 \\
 & 43 & \textcolor{gray}{$-$0.010} & \textcolor{gray}{$-$0.001} & 1.453 & $-$0.123 \\
 & 44 & \textcolor{gray}{$-$0.018} & \textcolor{gray}{$-$0.002} & 1.494 & $-$0.124 \\
\midrule
Tokyo & 42 & \textcolor{gray}{0.007} & $-$0.004 & 1.247 & $-$0.104 \\
 & 43 & \textcolor{gray}{0.016} & $-$0.005 & 1.245 & $-$0.104 \\
 & 44 & \textcolor{gray}{0.004} & $-$0.005 & 1.210 & $-$0.103 \\
\midrule
Philadelphia & 42 & \textcolor{gray}{$-$0.027} & \textcolor{gray}{0.006} & 0.995 & $-$0.125 \\
 & 43 & \textcolor{gray}{$-$0.026} & \textcolor{gray}{0.007} & 0.986 & $-$0.123 \\
 & 44 & $-$0.039 & \textcolor{gray}{0.006} & 0.995 & $-$0.123 \\
\midrule
All 1{,}000 tiles & 42 & \textcolor{gray}{0.001} & \textcolor{gray}{$-$0.003} & 1.281 & $-$0.111 \\
 & 43 & \textcolor{gray}{0.005} & \textcolor{gray}{$-$0.003} & 1.261 & $-$0.110 \\
 & 44 & \textcolor{gray}{$-$0.005} & $-$0.003 & 1.247 & $-$0.110 \\
\bottomrule
\end{tabular}
\end{table}

\paragraph{Imperfect measurements.}
\label{supp:stress}
We perturb the test inputs of \method{} at 160k updates and of the locations-only model on the 200 held-out-city tiles of the light subset, with three seeds per model.
GPS noise moves every reported position by an independent zero-mean Gaussian draw with a standard deviation of 2\,m per axis.
Each power stays the one measured at the true position, and both models receive the same noisy positions.
A calibration offset adds one value ($-10$, $-6$, $+6$ or $+10$\,dB) to every measured power of a tile above the receiver floor and clips the result to $[-120,-70]$\,dBm.
Readings at the floor and the measured positions stay unchanged.
Under each of the five perturbations, the model that reads the powers keeps a lower block CRPS and a lower FC than the locations-only model, and every 95\% interval excludes zero (\cref{tab:stress}).
The gain is smallest at the $+10$\,dB offset.
We average each tile's scores over the three seeds of a model before taking the paired difference; these intervals use 10{,}000 bootstrap resamples of 2\,km squares (seed 20261112).
\begin{table}[t]
\caption{\textbf{Power gain under imperfect measurements.} Locations-only minus \method{} at 160k updates, three seeds each, on 200 held-out-city tiles (175 for FC); 95\% intervals over 2\,km squares.}
\label{tab:stress}
\centering
\footnotesize
\setlength{\tabcolsep}{4pt}
\begin{tabular}{@{}l cc cc@{}}
\toprule
 & \multicolumn{2}{c}{Block CRPS (m)} & \multicolumn{2}{c}{FC (dB)} \\
\cmidrule(lr){2-3}\cmidrule(l){4-5}
Test input & Gain & 95\% interval & Gain & 95\% interval \\
\midrule
Clean inputs & 0.67 & 0.52 to 0.83 & 5.45 & 4.45 to 6.55 \\
\midrule
GPS noise, 2\,m & 0.82 & 0.58 to 1.08 & 4.59 & 3.47 to 5.70 \\
Offset $-$10\,dB & 0.51 & 0.30 to 0.71 & 2.68 & 1.79 to 3.56 \\
Offset $-$6\,dB & 0.59 & 0.39 to 0.77 & 3.73 & 2.85 to 4.61 \\
Offset $+$6\,dB & 0.41 & 0.28 to 0.54 & 1.68 & 0.78 to 2.43 \\
Offset $+$10\,dB & 0.23 & 0.11 to 0.35 & 1.10 & 0.29 to 1.82 \\
\bottomrule
\end{tabular}
\end{table}

\paragraph{Direct field prediction by completion.}
\label{supp:fillbase}
Interpolating the measured powers gives a different output: a power field rather than a city.
\Cref{tab:fillbase} compares such completers, with parameters chosen on validation tiles that share no area with the test sets, against the read cities re-simulated at the measured transmitter, on the items of Tab.~3(b).
A completer predicts the receiver floor on only about half as many pixels as the true city has.
Over all held-out pixels, where shadowed streets count, the read cities are therefore closer, \LbFillFcOursAllId\ and \LbFillFcOursAllOod\,dB against \LbFillFcKrigAllId\ and \LbFillFcKrigAllOod\,dB.
The same pattern holds at a transmitter that was never measured.
A completer is moved there by refitting the path-loss trend at the new transmitter's position and carrying over the interpolated residuals of the measured one, or by a ridge regression on the same quantities.
The measured powers are its only input, and the new transmitter's position and height are given to every method.
On \LbXtxN\ held-out-city scenes, the read cities re-simulated at the new transmitter are closer over all held-out pixels, \LbXtxOursAll\,dB against \LbXtxXTwoAll\ and \LbXtxRidgeAll\,dB.
For the voted city reported in the main text, the same score is \LbXtxVoteAll\,dB.
Over all held-out pixels it is closer than the path-loss and ridge completers, by \LbXtxVoteGainXTwoAll\,dB (\LbXtxVoteGainXTwoAllLo\ to \LbXtxVoteGainXTwoAllHi) and \LbXtxVoteGainRidgeAll\,dB (\LbXtxVoteGainRidgeAllLo\ to \LbXtxVoteGainRidgeAllHi).
The voted city predicts the floor on \LbXtxVoteFloorShare\% of these pixels, close to the true \LbXtxTrueFloorShare\%, against \LbXtxXTwoFloorShare\% and \LbXtxRidgeFloorShare\% for the completers.

\paragraph{What FC resolves.}
\label{supp:ruler}
To measure what FC can resolve, the true city of each light-subset scene is edited in controlled ways, re-simulated at the measured transmitter and scored like a read city (\cref{tab:ruler}).
The unedited city sets the floor of the metric, $\rho=\LbRulerRhoId$ and \LbRulerRhoOod\,dB on the \LbRulerNListedId\ and \LbRulerNListedOod\ scored scenes.
Each edit is compared with it scene by scene, with 95\% intervals from 2\,km blocks, Bonferroni-adjusted within each family of levels.
With every footprint kept, FC rises by \LbRulerAddDownDiffId--\LbRulerScaleDownDiffId\,dB in distribution and \LbRulerAddUpDiffOod--\LbRulerScaleDownDiffOod\,dB in held-out cities when heights are scaled by 0.75 or 1.25 or raised or lowered by 2\,m, with every lower bound above $\rho$.
Exchanging heights between buildings, again with every footprint kept, raises FC by \LbRulerShufDiffId\ and \LbRulerShufDiffOod\,dB.
FC tests a city at the scale it is read: flattening each roof to its building's median height moves FC by \LbRulerBMedDiffId\ and \LbRulerBMedDiffOod\,dB, with lower bounds below $\rho$, so FC resolves heights building by building rather than the shape of a single roof.
Read cities can also take one of the edits in \cref{tab:ruler}: heights shuffled across buildings.
We keep the footprints that a method predicts, then shuffle heights between its buildings, re-simulate at the measured transmitter and score the city on the held-out streets.
The scenes are the light-subset scenes with a valid FC score, 178 in distribution and 175 in held-out cities, and each method has one seed (42).
Applied to read cities, shuffling heights between buildings makes FC worse on \method{}'s predictions in distribution and in held-out cities (\cref{tab:predpert}).
It makes no detectable difference for ``Occupancy, then height''.
Shuffling shrinks the FC gap between the two methods in both splits, so heights contribute to it.
\begin{table}[t]
\caption{\textbf{FC after editing the heights of read cities.} Change in FC (dB, Bonferroni-adjusted CI) when the predicted heights are shuffled across buildings; lower is better, and the gap is \method{} minus ``Occupancy, then height''.}
\label{tab:predpert}
\centering
\footnotesize
\setlength{\tabcolsep}{3pt}
\begin{tabular}{@{}>{\raggedright\arraybackslash\hangindent=1em\hangafter=1}p{2.45cm} cc@{}}
\toprule
 & ID (178 scenes) & Held-out (175 scenes) \\
\midrule
\multicolumn{3}{@{}l}{\method{}} \\
\hspace{1em}Heights shuffled across buildings & 1.29 [0.72, 1.99] & 1.21 [0.68, 1.83] \\
\multicolumn{3}{@{}l}{Occupancy, then height} \\
\hspace{1em}Heights shuffled across buildings & $-0.22$ [$-0.59$, 0.13] & 0.24 [$-0.10$, 0.56] \\
\midrule
\multicolumn{3}{@{}l}{Gap, \method{} minus Occupancy, then height} \\
\hspace{1em}Unedited & $-5.72$ [$-7.29$, $-4.09$] & $-2.72$ [$-3.94$, $-1.69$] \\
\hspace{1em}Both shuffled & $-4.20$ [$-5.45$, $-2.89$] & $-1.75$ [$-2.90$, $-0.76$] \\
\multicolumn{3}{@{}l}{Change in gap} \\
\hspace{1em}Heights shuffled across buildings & 1.52 [0.96, 2.23] & 0.97 [0.43, 1.61] \\
\bottomrule
\end{tabular}
\end{table}

\paragraph{Interventions on test cities.}
\label{supp:cfr}
Two interventions edit the true city of test tiles, ray-trace the edited city again and give the new powers to the models; routes and observation mask stay the same.
In the first, a building is raised or inserted, and we keep the \CfrbN\ edits that change the powers on the given drives detectably and lower them overall.
\method{} (three seeds) then adds height inside the occluding cone, the region between the transmitter and the pixels that lost power.
Per unit of added volume, it adds \CfrbRaiseOurs\ for raised and \CfrbInsertOurs\ for inserted buildings, against \CfrbRaiseOcc\ and \CfrbInsertOcc\ for ``Occupancy, then height'' (three seeds; occupancy model at 120k updates, height model selected at 24k, 48k and 32k).
Pooled over both edit types, its mean response is \CfrbRatio\ times as large (difference \CfrbComp; 95\% interval \CfrbCompLo\ to \CfrbCompHi\ when scenes are resampled, and \CfrbCompBlkLo\ to \CfrbCompBlkHi\ when the \CfrbBlocks\ squares of 2\,km are resampled).
Including the dose subsets, the response grows with the loss of signal (Spearman \CfrbRho), and \CfrbPlaceboN\ placebo edits produce no response; they raise buildings that already stand above the transmitter.
The cone receives \CfrbE\ times its area share of the absolute height change (95\% interval \CfrbELo\ to \CfrbEHi).

The second test is a pre-registered follow-up on the scenes of the first.
On each of \CfrHTiles\ tiles, up to three buildings are raised or lowered by 3\,m on their own footprint, one at a time (\CfrHUnits\ buildings in \CfrHBlocks\ squares of 2\,km).
We score an edit when it changes the power by 3\,dB or more on at least 20 pixels of the given drives.
This holds for \CfrHUpN\ raised and \CfrHDnN\ lowered buildings on \CfrHUpTiles\ and \CfrHDnTiles\ tiles, above the pre-registered floor of \CfrHFloor.
For each building, we average the height that \method{} reads on its footprint over $K=16$ samples and three seeds.
\Cref{fig:cfr-example} shows an example building and the response of every scored building.
This height follows the edit: $+$\CfrHUpDh\,m for raising and $-$\CfrHDnDh\,m for lowering, that is \CfrHUpR\ and \CfrHDnR\ of the edit (95\% intervals \CfrHUpRLo\ to \CfrHUpRHi\ and \CfrHDnRLo\ to \CfrHDnRHi).
The mean absolute change per pixel is larger on the footprint than in the rest of the tile, by \CfrHUpD\ and \CfrHDnD\,m (95\% intervals \CfrHUpDLo\ to \CfrHUpDHi\ and \CfrHDnDLo\ to \CfrHDnDHi).
By the pre-registered rules, direction and locality hold in both directions.
These intervals are the outer envelope of two cluster bootstraps, over tiles and over 2\,km squares (2{,}000 draws each; \CfrHUpBlocks\ and \CfrHDnBlocks\ independent squares).
Weighting tiles equally gives \CfrHTwUpR\ and \CfrHTwDnR.
Restricted to the first building of each tile (\CfrHAoneUpN\ and \CfrHAoneDnN\ scored edits), the estimates are \CfrHAoneUpR\ and \CfrHAoneDnR.

\section{Implementation details}
\label{supp:impl}
\paragraph{\method{}.}
The base model is Qwen-Image-2.1 (a diffusion transformer with 7.1B parameters and a Qwen3-VL encoder for text and images), kept frozen in bfloat16.
Adapters of rank 64 (scale 1, Gaussian initialization with the up-projection at zero) act on the query, key, value and output projections of attention and on the image feed-forward layers.
The reference image is encoded by the model's autoencoder (posterior mean) and placed before the generated tokens; the instruction is encoded together with the reference image by the vision--language encoder.
We keep the flow-matching objective of the base model, $x_\sigma=(1-\sigma)x_0+\sigma\epsilon$ with target $\epsilon-x_0$ and squared error on the generated tokens only, and $\sigma$ is drawn through the resolution-dependent shift of the base scheduler.
The auxiliary write edit predicts the received power from the heights and the transmitter. In its input image, the heights are drawn with the transmitter as a magenta square outline at its position, and the instruction states the antenna height and type.
We train with AdamW (learning rate $10^{-4}$ with cosine decay to $10^{-6}$) and an exponential moving average of the adapter weights for 160{,}000 updates at batch size 96. Half of the scenes are for reading and half for writing, so each edit sees 7.68M samples for training, as many as a task-specific model.
Training then continues from the moving average for 80{,}000 updates with a new optimizer, warming up to $3\times10^{-5}$ over 2{,}000 updates and decaying to $10^{-6}$ (3.84M further samples per edit).
Checkpoints are scored every 8{,}000 updates: reading by block CRPS on the selection subset, and writing by the RMSE in dB on outdoor pixels of all 1{,}461 validation tiles. The RMSE excludes pixels where truth and prediction are both at the floor.
A prespecified rule selects one checkpoint for both edits: minimize the sum of validation scores normalized at 160{,}000 updates, over that checkpoint and continuation checkpoints.
At test time we sample with 50 Euler steps of the base scheduler, without classifier-free guidance.
One inverse scene with $K=16$ samples takes about \LbComputeOursSScene\,s on one GPU (Tab.~5b).
With 20 steps, block CRPS stays within \StepsTwentyWithin\,m of the 50-step value in ID and held-out scenes, and sampling takes \StepsTwentyTimePct\% of the time (\cref{tab:steps}).
\begin{table}[t]
\caption{\textbf{Fewer sampling steps.} Block CRPS in m on the light subset (seed 42) and sampling time relative to 50 steps. Redrawing at 50 steps changes block CRPS by 0.0003 and 0.0054\,m (prespecified limit 0.02\,m).}
\label{tab:steps}
\centering
\footnotesize
\setlength{\tabcolsep}{5pt}
\begin{tabular}{@{}lccc@{}}
\toprule
Steps & ID & H.o. & Time \\
\midrule
50 (default) & 2.366 & 4.905 & 1.00 \\
20 & 2.351 & 4.950 & 0.43 \\
10 & 2.366 & 5.071 & 0.24 \\
5 & 2.538 & 5.471 & 0.15 \\
\bottomrule
\end{tabular}
\end{table}

\paragraph{Task-specific inverse models and diffusion from scratch.}
All task-specific inverse models and the diffusion model trained from scratch use the same conditional U-Net (64.3M parameters). It has channel multipliers $(1,2,4,8)$, two residual blocks per resolution, self-attention at the coarsest ($32\times32$) resolution and in the bottleneck, dropout $0.1$ and base width 64. Occupancy-then-height uses two such networks and the deep ensemble five.
The U-Net receives the measured powers and their mask, $Y$ and $M$ of Eq.~(1) of the main text, as two channels and predicts heights divided by 255\,m.
Training samples are drawn as for \method{}.
Each sample takes one of transmitters 1--20 of a training tile, draws the number of drives uniformly from one to eight and then takes that many of the tile's 16 drives at random. Every model first trains for 80{,}000 updates at batch size 96 with AdamW (learning rate $2\times10^{-4}$ with cosine decay to $10^{-6}$, weight decay $10^{-4}$), gradient clipping at~1, bfloat16, an exponential moving average with decay $0.9999$ (warmed up as $(1+t)/(10+t)$) and $D_4$ augmentation. Checkpoints are scored every 8{,}000 updates on the selection subset.
For Tab.~2 and the other tables that list them, rectified flow and both networks of ``Occupancy, then height'' continue to 120{,}000 updates. They use a new optimizer, warming up to $6\times10^{-5}$ over 1{,}000 updates and decaying to $10^{-6}$, and the checkpoint is selected over the whole run. The few-shot track keeps 80{,}000.
Each model trains with three seeds; the deep ensemble is one ensemble of five members.
\emph{Heteroscedastic regression} predicts a mean and a log variance per pixel (clamped to $[-8,4]$) under a Gaussian likelihood, and its samples add independent Gaussian noise to every pixel.
The \emph{deep ensemble} combines five such models trained with different seeds, each at its own selected checkpoint, and draws sample $k$ from member $k \bmod 5$.
The \emph{correlated residual} model keeps the mean and scale of a heteroscedastic model but draws the standardized residual as a stationary Gaussian field.
Its autocorrelation is cross-fitted: a second heteroscedastic model is trained without a fixed 10\% of the training scenes, and the autocorrelation is measured on its standardized residuals on those scenes only. Fields are sampled by circulant embedding on a $512\times512$ torus cropped to $256\times256$, and one scale factor per seed is chosen from $\{0.5,0.75,1,1.25,1.5,2\}$ on the selection subset.
\emph{Rectified flow} trains the same U-Net on the straight path between noise and heights and samples with 50 steps.
\emph{Occupancy, then height} first samples building occupancy with a diffusion model and then heights with a second one. The height model is trained with the true occupancy as an additional condition and sampled with the generated one. The occupancy model is selected by the block CRPS of its own samples, and the checkpoint of the height model by the block CRPS of the heights that the whole pipeline produces with sampled occupancy.
The \emph{diffusion model trained from scratch} corrupts the heights with a cosine schedule over 1000 steps. It predicts the clean field with a squared error, whose minimizer is the conditional mean assumed by deterministic DDIM sampling. It samples with 50 DDIM steps and clips the predicted clean field to the valid range at every step.
The three larger diffusion models of Fig.~6(a) use the same U-Net with base width 96 (\LbLadderParamsSmall M parameters), 160 (\LbLadderParamsLarge M) and 256 (\LbLadderParamsHuge).
They train at batch size 96 with a learning rate of $5\times10^{-5}$ under cosine decay over 268{,}000, 698{,}000 and 2{,}404{,}000 updates, which takes \LbLadderGpuhSmall, \LbLadderGpuhLarge\ and \LbLadderGpuhHuge\ GPU-hours, and checkpoints are selected on the selection subset every 12{,}000, 34{,}000 and 120{,}000 updates.
Paired with \method{} (three-seed mean) on the same test scenes, the \LbLadderParamsHuge{} U-Net has a higher block CRPS. It is higher by 0.32\,m on the ID test set, by 0.36\,m in the held-out cities and by 0.26\,m in the new cities. The 95\% intervals over 2\,km squares are 0.27 to 0.40, 0.28 to 0.44 and 0.24 to 0.29\,m.
\Cref{tab:fccompute} lists FC next to block CRPS and training GPU-hours; the differences we discuss are detectable with paired 2\,km intervals that are Bonferroni-adjusted over four comparisons and conditional on the trained runs.
For \cref{tab:occ240k}, the occupancy model of seed 42 continues from 120{,}000 to 240{,}000 updates in the same way as from 80{,}000 to 120{,}000 and is used at its last checkpoint.
The height checkpoint is selected again by the rule above and stays at 24{,}000 updates.
The block CRPS of the pipeline drops by at most 0.07\,m and stays above that of \method{} on all three test sets.
Its FC on the in-distribution test also stays above that of \method{} in all four regions of the table.
These are the held-out streets, the full map, the street pixels more than 10\,m from every given drive, and the given drives.
\begin{table}[t]
\caption{\textbf{FC against training compute.} FC in dB and block CRPS in m, lower is better; $^\dagger$one seed, the other rows three; --: both trained for 160k updates at batch size 48.}
\label{tab:fccompute}
\centering
\footnotesize
\setlength{\tabcolsep}{3pt}
\begin{tabular}{@{}lccccc@{}}
\toprule
Method & GPU-h & \multicolumn{2}{c}{FC} & \multicolumn{2}{c}{Block CRPS} \\
\cmidrule(lr){3-4}\cmidrule(l){5-6}
 & & ID & H.o. & ID & H.o. \\
\midrule
\method{}, 8{,}000 updates & \LbEightKGpuh & 14.61 & 16.87 & 2.660 & 5.151 \\
\method{} (ours) & 1{,}725 & 11.17 & 14.49 & 2.342 & 4.855 \\
U-Net from scratch$^\dagger$ & \LbLadderGpuhHuge & 15.06 & 17.34 & 2.665 & 5.212 \\
Occupancy, then height & 22.3 & 16.58 & 18.07 & 2.769 & 5.272 \\
\PtwoParams{} transformer from scratch & -- & 13.34 & 16.30 & 2.555 & 5.190 \\
Read-only adapter$^\dagger$ & -- & 11.39 & 14.71 & 2.365 & 4.892 \\
\bottomrule
\end{tabular}
\end{table}

\begin{table}[t]
\caption{\textbf{Training length of ``Occupancy, then height''.} Rows use seed 42 and one sample set ($K=16$) per scene, without intervals; the row at 240k is not a same-budget baseline.}
\label{tab:occ240k}
\centering
\footnotesize
\setlength{\tabcolsep}{2pt}
\begin{tabular}{@{}l ccccc c c@{}}
\toprule
 & \multicolumn{5}{c}{In-distribution test} & H.o. & New \\
\cmidrule(lr){2-6}\cmidrule(lr){7-7}\cmidrule(l){8-8}
Method & CRPS$\downarrow$ & ES$\downarrow$ & MAE$\downarrow$ & IoU$\uparrow$ & Cov$_{90}$ & CRPS$\downarrow$ & CRPS$\downarrow$ \\
\midrule
\multicolumn{8}{@{}l}{Occupancy, then height} \\
\quad 120k updates & 2.78 & 4.63 & 4.23 & 0.25 & 0.79 & 5.25 & 3.08 \\
\quad 240k updates & 2.72 & 4.56 & 4.17 & 0.27 & 0.80 & 5.18 & 3.02 \\
\midrule
\ourrow \method{} (ours) & 2.34 & 4.09 & 3.74 & 0.34 & 0.81 & 4.84 & 2.75 \\
\bottomrule
\end{tabular}

\vspace{4pt}
\setlength{\tabcolsep}{4pt}
\begin{tabular}{@{}l cccc@{}}
\toprule
 & \multicolumn{4}{c}{FC (dB)$\downarrow$ on the in-distribution test} \\
\cmidrule(l){2-5}
 & Held-out & Full & Streets & Given \\
Method & streets & map & $>$10\,m & drives \\
\midrule
\multicolumn{5}{@{}l}{Occupancy, then height} \\
\quad 120k updates & 16.76 & 13.13 & 15.52 & 9.44 \\
\quad 240k updates & 16.03 & 12.25 & 14.74 & 8.59 \\
\midrule
\ourrow \method{} (ours) & 11.17 & 7.33 & 9.68 & 4.35 \\
\bottomrule
\end{tabular}
\end{table}

\paragraph{Diffusion with PMNet guidance.}
This entry samples the inverse diffusion model above and guides it with the gradient of the squared error between the given drives and a radio map. A trained PMNet predicts this map from the current estimate and the true transmitter, so PMNet serves as a differentiable learned surrogate of the ray tracer~\cite{orekondy2023winert}.
The guidance weight is chosen by block CRPS on the selection subset from $\{0, 0.001, 0.003, 0.01, 0.03, 0.1, 0.3, 1, 3, 10, 30, 100\}$; weight 0 reproduces the unguided model.
Weight 0.003 is best (3.81\,m against 3.88\,m unguided), and weights of 0.03 or more are worse than no guidance; the entry is run with three seeds on the full test sets.
It is the only inverse entry that is given the transmitter and is therefore listed separately and not ranked.

\paragraph{PMNet guidance with an estimated transmitter.}
A second entry runs the same guidance without the true transmitter and estimates it during sampling.
At every step it scores 32 transmitter hypotheses on a coarse grid ($4\times4$ positions at heights of 10 and 25\,m) by the same squared error and follows the gradient of the best one.
From step 25 of 50 it also scores the neighbors of the four best hypotheses, with a spacing that shrinks from 16 to 2 pixels.
Its guidance weight is chosen from the grid above, up to 10, on the 619 selection scenes whose tiles do not overlap test tiles; weight 0.003 is again best (3.90\,m against 3.92\,m unguided).
The entry is run with three seeds on the full test sets and is ranked, since it uses the same inputs as the other entries.

\paragraph{Published methods.}
\begin{table*}[t]
\caption{\textbf{Closest published methods.} What each method takes and returns, as described by its authors.}
\label{tab:published}
\centering
\footnotesize
\setlength{\tabcolsep}{4pt}
\begin{tabular}{@{}>{\raggedright\arraybackslash}p{2.6cm} >{\raggedright\arraybackslash}p{4.3cm} >{\raggedright\arraybackslash}p{3.8cm} >{\raggedright\arraybackslash}p{2.5cm} l@{}}
\toprule
Method & Input & Output & Scenes & Code \\
\midrule
RadioDiff-Inverse~\cite{wang2025radiodiffinverse} & Sparse path-loss samples of a radio map, with or without a building mask & Radio map; building outlines & Tiles with all heights 25\,m & Public \\
Chen and Chen~\cite{chen2024diffraction} & Power with TX and RX positions, about 600k measurements per area & Radio map; virtual obstacle heights, fitted to the measurements & Two city areas & Not found \\
Bit to Brick~\cite{wang2025bittobrick} & Phone-app power; 2-D building footprints & One height per building & Six buildings & Data and app \\
Wi-GATr~\cite{hehn2025wigatr} & Power with TX, RX positions; floor, ceiling & Walls and doors & Indoor floor plans & Public \\
\midrule
\ourrow \method{} (ours) & Power along roads; no transmitter position, no footprints & Sampled height fields & Held-out and new cities & Will be released \\
\bottomrule
\end{tabular}
\end{table*}

\Cref{tab:published} lists the published methods closest to this task. None of them maps power along roads to city heights without the transmitter position, so none of them runs here unchanged.
RadioDiff-Inverse~\cite{wang2025radiodiffinverse} is the closest in method. It samples a diffusion prior under a measurement term, as our two PMNet entries do. Its prior is an ImageNet model and its measurement keeps pixels of the radio map, so it returns a radio map and no heights in meters.
Our two PMNet entries replace that prior with the height model and that measurement with PMNet, and they use gradient guidance in place of its particle sampler.
The RadioDiff-Inverse row of Tab.~2 instead keeps that particle sampler and runs it with this task's prior and likelihood.

\paragraph{PMNet for guidance.}
The PMNet that guides our two PMNet entries receives four condition channels: heights clipped at 255\,m and divided by 100\,m, a $2\times2$ marker at the transmitter, the antenna height divided by 100\,m and a flag for macro cells.
It trains for 80{,}000 updates at batch size 96 (7.68M samples) in bfloat16 with $D_4$ augmentation, a linear warm-up over 2{,}000 updates, learning rate $10^{-4}$ with cosine decay to $10^{-6}$ and an exponential moving average with decay $0.9999$. Checkpoints are scored every 4{,}000 updates by the RMSE in dB on outdoor pixels of the validation split, without pixels where truth and prediction are both at the floor.
The network has 33.3M parameters, output stride 16 and atrous rates 6, 12 and 18. It follows the authors' code, except for a batch-norm momentum of 0.1 instead of 0.001, and regresses the power map clipped to $[-120,-70]$\,dBm with a squared error.

\paragraph{Image models.}
The outputs of fine-tuned image models pass through the color interface at $512^2$ (drawn at $256^2$ and enlarged by repeating pixels), and so do the inputs of \method{}. The fine-tuned Qwen-Image instead receives the raw powers and mask through its side encoder.
Each $2\times2$-pixel cell of a generated image is averaged in color space, and the average is mapped to the nearest color of the lookup table and from there to meters. Painter~\cite{wang2023painter} likewise draws dense outputs such as depth as pixel-aligned images and decodes them pixel by pixel.
For \method{}, the fine-tuned Qwen-Image and the models without fine-tuning, heights are drawn with the turbo map of $v=\sqrt{\min(h,255\,\mathrm{m})/255\,\mathrm{m}}$, whose quarter points fall at 15.9, 63.8 and 143.4\,m.
Powers map linearly over $[-120,-70]$\,dBm.
Qwen-Image is fine-tuned for reading only, with adapters of the same rank and scale on the corresponding layers of its two-stream transformer. It trains for 80{,}000 updates at batch size 96, which gives it as many reading samples as the first training stage of \method{}. It also has a strided convolutional encoder whose output is added to the image tokens with zero initialization, and it uses no reference tokens.
GPT Image 2~\cite{openai2026gptimage2} (model \texttt{gpt-image-2}) and Qwen-Image-2.1 without fine-tuning are evaluated on a light subset of 200 ID, 200 held-out-city and 200 new-city test scenes, drawn once with a fixed seed, with $K=8$ samples.
They receive the same encoding at $1024^2$, a legend of the color map as a second reference image, and an instruction that describes the encoding and the task; the inverse input shows the powers on drives 0--3.
Each output pixel is mapped to the nearest color of the lookup table and to meters, and the map is reduced to $256^2$ by the median of each $4\times4$ block.
In the few-shot setting GPT Image 2 also receives three solved examples as a visual prompt~\cite{bar2022visual,wang2023painter}. They come from random training tiles and transmitters and are drawn per scene with a seed from the scene key, skipping examples whose radio map is more than 80\% at the floor.
Qwen-Image-2.1 samples at $1024^2$ with 40 steps and the pipeline defaults (no classifier-free guidance); the pipeline also resizes the legend to about $1024^2$ pixels.
It seeds every sample as in the test protocol; the GPT Image 2 interface takes no seed.
All GPT Image 2 results come from queries to its official API (model \texttt{gpt-image-2}) in three batches, dated in UTC.
The round trip of \cref{tab:adapter} was queried on 15 October 2026.
The in-distribution and held-out-city scenes of the light subset were queried from 17 to 23 October 2026; they give the in-distribution and held-out-city columns of Tab.~2 of the main text, \cref{tab:light} and \cref{fig:qual-samples}.
Its new-city scenes were queried from 2 to 5 November 2026; they give the new-city column of Tab.~2 and \cref{tab:lb-newcities}.
CRPS estimates depend on $K$~\cite{ferro2014fair}, so rows with $K=8$ are compared with the other methods on the same subset and with their first eight samples in sampling order (\cref{tab:light}). The comparisons with these rows in the main text use these matched scores.
In the leaderboards and result tables of the main text, rows scored on the light subset are not ranked. The grey row of \cref{tab:light} searches over heights without gradients, because the ray tracer returned zero height gradients on validation tiles.

\paragraph{Intervals, seeds and compute.}
All entries are scored on their raw samples, without recalibration.
For a row with several training seeds, we report the mean of its per-seed scores.
Unless stated otherwise, 95\% intervals are percentile intervals of 2{,}000 bootstrap resamples (seed 20260918) of 2\,km squares of test tiles, since tiles of one split overlap (\cref{supp:bench}). For a difference between two methods, the same squares are resampled for both.
Task-specific models and the diffusion models trained from scratch are trained on one GPU each. \method{} and its ablations that train both edits use 16 GPUs (two nodes of eight). Image models fine-tuned for one edit use eight; Qwen-Image is among them.
Training GPU-hours (Tab.~5b, Fig.~6a and Sec.~5.5) add up the time of the training steps over all GPUs of a run, for \method{} over both stages (240k updates).
Steps repeated after a restart count once, and checkpoint selection and idle time are not included.

\section{Real drive tests in Vienna}
\label{supp:vienna}
This section answers one question: does \method{} read the measured powers on real drive tests?

\paragraph{Data and scores.}
We use the LTE measurements of the public drive tests of Vienna~\cite{wiedner2026vienna} (Zenodo release 1.0.5): the received reference-signal power of the scanner, strongest over a station's sectors, and of phones on their serving cell.
A scene is one base station and carrier in a $256\times256$\,m tile at 1\,m per pixel, centered within 64\,m of the station.
Measurements are snapped to OpenStreetMap roads, shifted by one offset per operator, layer and source, and clipped to $[-120,-70]$\,dBm. We fill gaps of up to 15\,m along a road linearly and do not give the station position to the models.
Reference heights come from the city's building model (Baukörpermodell LOD1.4): each OpenStreetMap footprint takes the 90th percentile of its pixels, quantized to 3.5\,m as in the benchmark.
Stations are split by a hash into calibration and test stations.
Each offset is the median, over the calibration scenes, of the gap between measured power and ray tracing on the true city.
The test stations give \VieNScenes{} scenes at \VieNSites{} stations.
No model weights are trained, tuned or selected on Vienna.
Scores use $K=16$ samples; we average seeds per scene, then scenes per station, and weight stations equally, with 95\% intervals from 2{,}000 bootstrap draws over stations.
Block CRPS is scored as in the benchmark, on the 256 blocks of $16\times16$\,m in a scene, with the reference heights as truth.
To test whether the model reads the measurements, we shuffle the powers within each scene among the same locations, which keeps their distribution and changes only which location has which power.

\paragraph{Results.}
\begin{table}[t]
\caption{\textbf{Real drive tests in Vienna} (\VieNScenes{} scenes, \VieNSites{} stations). Block CRPS in m; the gap is shuffled minus \method{}, with its 95\% interval over stations.}
\label{tab:vienna}
\centering
\footnotesize
\setlength{\tabcolsep}{3pt}
\begin{tabular}{@{}lc@{}}
\toprule
Model & Block CRPS$\downarrow$ \\
\midrule
\rowcolor{ourrow}\method{} (three seeds) & \VieCrpsOurs \\
\method{}, shuffled powers (three seeds) & \VieCrpsShuf \\
Empty city (all heights 0\,m) & \VieCrpsEmpty \\
\midrule
Gap to shuffled powers & \VieCrpsGapShuf{} {\scriptsize[\VieCrpsGapLoShuf, \VieCrpsGapHiShuf]} \\
\bottomrule
\end{tabular}
\end{table}

\Cref{tab:vienna} compares \method{} with the same model given shuffled powers.
Its block CRPS is \VieCrpsOurs\,m with the measured powers and \VieCrpsShuf\,m with shuffled powers, a gap of \VieCrpsGapShuf\,m.
The 95\% interval of this gap excludes zero.
As a reference, an empty city with all heights at 0\,m scores \VieCrpsEmpty\,m.

\section{Release}
\label{supp:zip}
We will release the model, the benchmark, the simulator settings and the evaluation code, together with a three-minute video that walks through the paper.

\end{document}